\documentclass{article}

\PassOptionsToPackage{numbers, compress}{natbib}

\usepackage{microtype}
\usepackage{graphicx}
\usepackage{subcaption}
\usepackage{wrapfig}
\usepackage{multirow}
\usepackage{booktabs}
\usepackage{amsmath}
\usepackage{titletoc}
 \usepackage[preprint]{neurips_2026}
\usepackage[utf8]{inputenc} 
\usepackage[T1]{fontenc}    
\usepackage{hyperref}       
\usepackage{url}            
\usepackage{booktabs}       
\usepackage{amsfonts}       
\usepackage{nicefrac}       
\usepackage{microtype}      
\usepackage{xcolor}         

\title{NERVE: Noise-Variability-Robust EEG Foundation Model with Soft Electrode-Cortical Interactions}

\author{%
  \textbf{Hyunwoo Seo}\textsuperscript{1},
  \textbf{Byeongyeon So}\textsuperscript{2},
  \textbf{Jiwon Kim}\textsuperscript{2},
  \textbf{Seoyoung Jin}\textsuperscript{3} \\
  \textbf{Minseong Kim}\textsuperscript{3},
  \textbf{Youngjun Song}\textsuperscript{1},
  \textbf{Woon-Hong Yeo}\textsuperscript{4},
  \textbf{Chiehyeon Lim}\textsuperscript{5}%
  \thanks{Corresponding author: \texttt{chiehyeon.lim@postech.ac.kr}} \\[6pt]
  \textsuperscript{1}Department of Industrial Engineering, Ulsan National Institute of Science and Technology (UNIST) \\
  \textsuperscript{2}Graduate School of Artificial Intelligence, UNIST \\
  \textsuperscript{3}Department of Industrial Data Science, Pohang University of Science and Technology (POSTECH) \\
  \textsuperscript{4}George W. Woodruff School of Mechanical Engineering, Georgia Institute of Technology \\
  \textsuperscript{5}Department of Industrial and Management Engineering, POSTECH
}

\begin{document}

\maketitle

\begin{abstract}
Electroencephalography (EEG) is central to brain–computer interfaces (BCIs) and many clinical applications, measuring electrical brain activity. Recently, EEG foundation models have gained attention as task-agnostic, universal representation learners, addressing heterogeneity across tasks and datasets. However, prior work largely focuses on handling signals with diverse formats and often overlooks signal acquisition challenges, including low signal-to-noise ratios (SNR), high variability across samples, and spatial dependencies arising from electrode placement and latent cortical interactions, which can degrade generalization in real-world setting. To address these challenges, we propose NERVE, a novel noise-variability-robust EEG foundation model with soft electrode-cortical interactions. Specifically, a noise-robust neural tokenizer is trained through temporal-spectral reconstruction from noise-augmented inputs, learning discrete EEG tokens that are resilient to noise with high-level semantic information. Then, NERVE is pretrained to predict the neural codes of masked EEG patches, integrated with a variability-robust objective that promotes uniform EEG representations. To capture acquisition-induced electrode-cortical spatial dependencies, we introduce an electrode-cortical-routing transformer that models electrode interactions through latent cortical groups. NERVE achieves competitive performance across diverse BCI tasks, improves robustness to noise and variability, and shows measurable gains on a real-world consumer-grade EEG benchmark compared with existing EEG foundation models. Our code is available at \url{https://github.com/NERVE-2026/NERVE}.
\end{abstract}

\section{Introduction}
\vspace{-1mm}

Electroencephalography (EEG) records the electrical activity of the brain and provides high-temporal-resolution signals for assessing its dynamic functional state \citep{MULLERPUTZ2020249}. Owing to its non-invasive and portable nature, EEG has been widely used in brain-computer interface (BCI) and healthcare applications, such as seizure detection \citep{seizure} and sleep stage detection \citep{sleep}. Although advances in deep learning have led to various neural architectures for EEG feature encoding, most approaches remain supervised and task-specific, limiting their generalizability \citep{cnn, transformer}. In addition, the high cost of collecting and annotating EEG signals makes it difficult to build large-scale datasets. Moreover, EEG datasets often exhibit substantial heterogeneity, such as varying channel configurations and signal lengths caused by differences in sampling protocols, posing major challenges to developing a universal EEG model.

\begin{figure}[t]
  \centering
  \begin{minipage}[b]{0.38\textwidth}
    \captionsetup{type=table}  
    \centering
    \resizebox{0.98\textwidth}{!}{

      \begin{tabular}{lcc}
        \toprule
        \multirow{2}{*}{\textbf{Noise type}} & \multicolumn{2}{c}{\textbf{Balanced Accuracy}} \\
        \cmidrule(lr){2-3}
        & \textbf{CBraMod} & \textbf{NERVE} \\
        \midrule
        -   & 0.9189 & \textbf{0.9906} \\
        EMG         & 0.8668 (-5.7\%) & \textbf{0.9905} (\textbf{-0.0\%}) \\
        EOG         & 0.9075 (-1.2\%) & \textbf{0.9887} (\textbf{-0.2\%}) \\
        Gaussian    & 0.6057 (-34.1\%) & \textbf{0.8330} (\textbf{-15.9\%}) \\
        SNR 10dB & 0.8079 (-12.1\%) & \textbf{0.9576} (\textbf{-4.2\%}) \\
        Pink & 0.8922 (-2.9\%) & \textbf{0.9886} (\textbf{-0.2\%}) \\
        \bottomrule
      \end{tabular}%
    }
    \vspace{2pt}
    \caption{Accuracy degradation of EEG foundation model on High-Gamma with noise-augmented inputs.}
    \label{tab:noise_comparison}
  \end{minipage}
  \hfill
  \begin{minipage}[b]{0.6\textwidth}
    \centering
    \includegraphics[width=\linewidth]{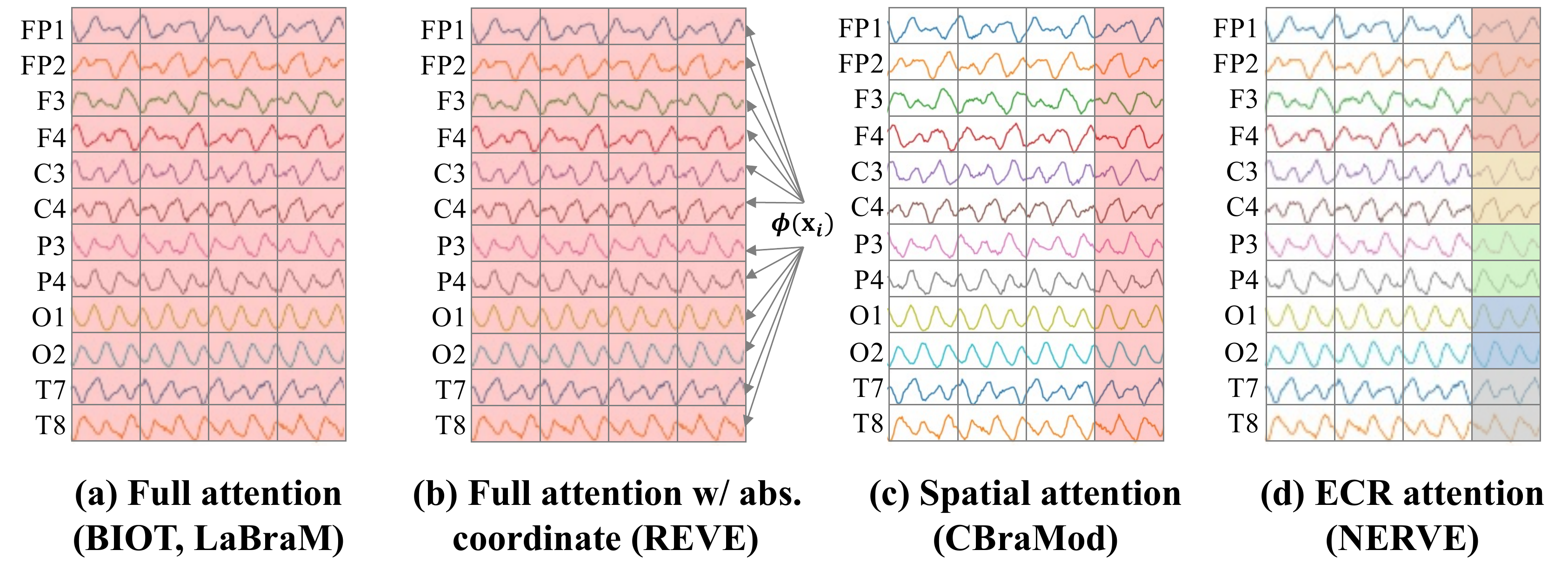}
    \caption{Different spatial dependency modeling strategies.}
    \label{fig:right}
  \end{minipage}
\end{figure}

Recently, inspired by the success of foundation models in natural language processing and computer vision, several studies \citep{yang2023biot, jiang2024large, wang2025cbramod} have explored EEG foundation models. These models are typically pre-trained on large-scale EEG datasets using self-supervised learning and fine-tuned for downstream tasks. While existing EEG foundation models mainly address variability in channel configurations and signal lengths, they often overlook acquisition characteristics that affect signal fidelity and representation quality. This is particularly important because EEG signals are recorded through sensor hardware and are influenced by sensor- and subject-induced noise, recording environments, and hardware composition. We hypothesize that explicitly modeling these acquisition characteristics during pre-training can yield more stable and transferable EEG representations, which we summarize as follows:

\textbf{1) Low signal-to-noise ratio.} 
EEG signals are collected under diverse noise conditions, including physiological, environmental, and scarcely detectable artifacts, and therefore exhibit inherently low signal-to-noise ratio (SNR). BIOT \citep{yang2023biot} and CBraMod \citep{wang2025cbramod} are pre-trained through masked patch reconstruction, but the low SNR of EEG makes it difficult to reconstruct the original signals accurately. LaBraM \citep{jiang2024large} introduces masked codebook prediction, but the quantized embeddings do not necessarily ensure robustness to noise \citep{vq-noise}. As shown in Table~\ref{tab:noise_comparison}, we observed that foundation model performance degrades sharply under noise-injected inputs, highlighting the need for noise-robust architectures to improve generalization.

\textbf{2) High variability between EEG samples.} 
EEG signals are recorded via scalp-mounted electrodes and exhibit high inter-subject variability driven by differences in functional and anatomical connectivity, head geometry, electrode placement, and mental states. Intra-subject variability further arises from time-varying neural dynamics and changing recording environments. Since these factors are only indirectly reflected in EEG signals, they are difficult to model and can undermine generalization.

\textbf{3) Acquisition-induced electrode-cortical spatial dependency.} 
Electrodes are positioned on the scalp, providing indirect observations of neural activity from underlying cortical regions. Accordingly, channel-wise dependencies in EEG may reflect not only signal content but also electrode placement, montage configuration, and latent electrode-cortical associations. While prior BCI studies highlight the importance of electrode spatial structure \citep{electrode-gnn, electrode-spatial-revision}, existing EEG foundation models incorporate it only partially. BIOT \citep{yang2023biot}, LaBraM \citep{jiang2024large}, and NeuroLM \citep{jiang2025neurolm} flatten EEG patches and treat patch dependencies uniformly. REVE \citep{reve} injects electrode geometry through coordinate-based positional encoding, but does not model adaptive interactions with latent cortical groups. CBraMod \citep{wang2025cbramod} models channel dependencies with criss-cross attention, yet does not explicitly account for the latent cortical organization that may mediate inter-channel interactions. Because scalp EEG channels provide mixed observations of cortical activity, their functional dependencies may not be fully explained by absolute electrode positions and can exhibit subject-specific spatial patterns \citep{nentwich2020functional}. This suggests modeling spatial dependencies as adaptive electrode-cortical interactions mediated by latent cortical groups.

To address these challenges, we propose \textbf{NERVE} (\textbf{N}oise, \textbf{E}lectrode, \textbf{R}obust, \textbf{V}ariability, \textbf{E}EG), a noise- and variability-robust EEG foundation model with soft electrode-cortical interactions. We first train a noise-robust neural tokenizer to generate a discrete EEG codebook. Inspired by the denoising autoencoder \citep{dae}, the tokenizer is optimized to reconstruct the temporal and spectral information of the original signal from noise-augmented inputs. NERVE is then pre-trained to predict the neural codes of masked EEG patches from the visible patches, with a variability-robust regularization that balances alignment and uniformity in the representation space, which is crucial for robustness to inter- and intra-subject variability. To capture acquisition-induced electrode-cortical spatial dependency, we introduce an electrode-cortical-routing (ECR) transformer as the shared backbone for the tokenizer and foundation model, modeling channel interactions through learnable latent cortical groups. The main contributions of this work are summarized as follows:

\begin{figure*}[t]
    \centering
    \includegraphics[width=0.95\linewidth]{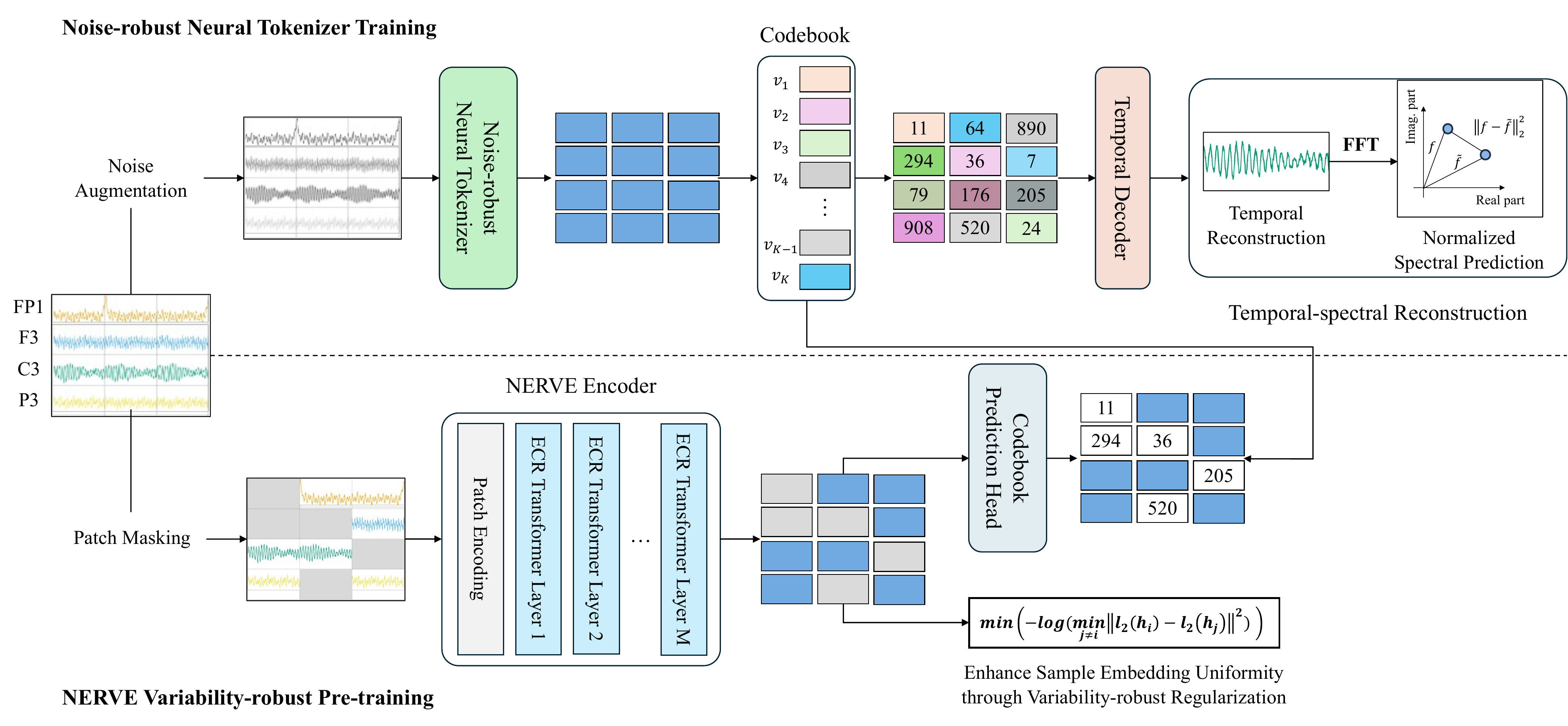}
    \caption{Pre-training architecture of NERVE}
    \label{fig:architecture}
\end{figure*}

\begin{itemize}
\item We propose a noise- and variability-robust EEG foundation model with soft electrode-cortical interactions, called \textbf{NERVE}. This work presents the first foundation model that systematically tackles acquisition-driven challenges during pre-training, including noise, variability, and latent spatial dependencies across electrodes. NERVE is pre-trained on a large-scale EEG corpus comprising 27 datasets with 10,956 hours of diverse recordings. 
\item 
To address these challenges, NERVE proposes three technical contributions: a noise-robust neural tokenizer to construct a discrete codebook resilient to noise, variability-robust NERVE pre-training for generalizable EEG embeddings, and an electrode-cortical-routing (ECR) transformer that captures spatial relationship of electrodes across cortical regions.
\item We evaluate the performance of NERVE on five downstream BCI tasks using eight public datasets. NERVE achieves competitive performance across all tasks, underscoring its strong generalizability and modeling capacity. Furthermore, NERVE demonstrates improved robustness over existing foundation models across diverse noise scenarios and sample variability, as well as measurable positive gains on a noisy real-world benchmark, suggesting its potential for practical application.
\end{itemize}
\section{Method}
\vspace{-1mm}

The pre-training framework of NERVE is illustrated in Figure \ref{fig:architecture}. It addresses three acquisition-related characteristics, including low SNR, high variability across EEG samples, and electrode-cortical spatial dependency through three components: (i) an electrode-cortical-routing (ECR) transformer as a backbone encoder, (ii) noise-robust neural tokenizer trained via temporal-spectral reconstruction, (iii) pre-training of NERVE with variability-robust regularization.

Prior to a detailed description of NERVE, we first formulate the EEG signals as the multivariate time series $X\in\mathbb{R}^{C \times T}$, where $C$ denotes the number of channels (electrodes) and $T$ represents the signal length. We define the electrode set for $X$ as $\mathbf{C}_X = \{c_{x_1}, c_{x_2}, ...c_{x_C}\}$, where $\mathbf{C}_X \subseteq \mathbf{C}=\{c_{1}, c_{2}, ...c_{|\mathbf{C}|}\}$, and $\mathbf{C}$ denotes the universal set of electrodes defined by the international 10–20 system. Note that $\mathbf{C}_X$ may vary across EEG signals $X$, but all follow the 10-20 system convention.

\subsection{Electrode-cortical-routing Transformer}

Since ECR transformer serves as the backbone for both the neural tokenizer and NERVE model, we introduce it first, followed by the noise-robust neural tokenizer and variability-robust NERVE pre-training. We propose the ECR transformer to capture the spatial dependencies of the electrodes and brain regions. To process EEG signals of varying channel numbers and temporal lengths, the ECR transformer first divides each EEG sample into non-overlapping patches with fixed length:  $\textit{\textbf{x}}=\{x_{ij}\in\mathbb{R}^P | i=1,...,C, j=1,...,N\}$, where $P$ is the patch length and $N=\lfloor\frac{T}{P}\rfloor$ is the total number of patches in each channel. 

\paragraph{Patch Encoding.} Our patch encoder employs several temporal convolution blocks designed to extract local temporal features from EEG signals acquired at high sampling frequencies, which consist of a 1D convolution, a group normalization, and a GELU activation function. Each EEG patch $x_{i,j}$ is fed to the patch encoder to obtain the patch embedding $e_{i,j}\in\mathbb{R}^d$, where $d$ is the embedding dimension. To encode temporal and spatial information, we add time and channel embeddings to each patch embedding. The time embeddings are defined as $\{e^t_1,...,e^t_{t_{\max}}\}$, while the channel embeddings $\{e^c_1,...,e^c_{|\mathbf{C}|}\}$ correspond to the electrodes in the 10–20 system. Both are $d$-dimensional learnable vectors. $t_{max}$ is the hyperparameter for maximum number of patches. For $i$'th channel $c_i$, the corresponding channel embedding is selected from the channel embedding set. Then, the final patch embedding of $x_{i,j}$ is formulated as $h_{i,j}=e_{i,j}+e^t_j+e^c_{c_i}$, where $h_{i,j}$ represents the patch embedding. We denote the set of patch embeddings as $H=\{h_{i,j}|i=1,...,C, j=1,...,N\}$.

\paragraph{Electrode-cortical-routing Transformer.} An ECR Transformer layer consists of a temporal block and a channel block, each using a pre-norm structure of layer normalization with attention, residual connections, and a feed-forward network. The temporal block applies temporal attention, while the channel block applies ECR attention. We denote the normalized patch embeddings after normalization in each block as $\tilde{H}\in\mathbb{R}^{C\times N \times d}$.

\textit{Temporal Attention.} Temporal attention is used to capture temporal dependencies between EEG patches within each channel. We split $\tilde{H}$ into each channel $\tilde{H}=\{\tilde{H}_{1,:},...,\tilde{H}_{C,:}\}$, where $\tilde{H}_{i,:}\in\mathbb{R}^{N\times d}$ is the embeddings of channel $i$ and apply the dot-product attention mechanism:
\begin{gather}
    \text{T-Attention}(Q, K, V)=softmax(\frac{QK^T}{\sqrt{d_{head}}})V \\
    F_i=\text{T-Attention}(\tilde{H}_{i,:} W^Q, \tilde{H}_{i,:} W^K, \tilde{H}_{i,:} W^V)
\end{gather}

where $W^Q, W^K, W^V \in\mathbb{R}^{d\times d_{head}}$ are the projection matrices of queries, keys, and values for the each head respectively and $d_{head}$ is the dimension of one head in the multi-head attention.

\begin{wrapfigure}{r}{0.42\textwidth}
    \centering
    \includegraphics[width=0.42\textwidth]{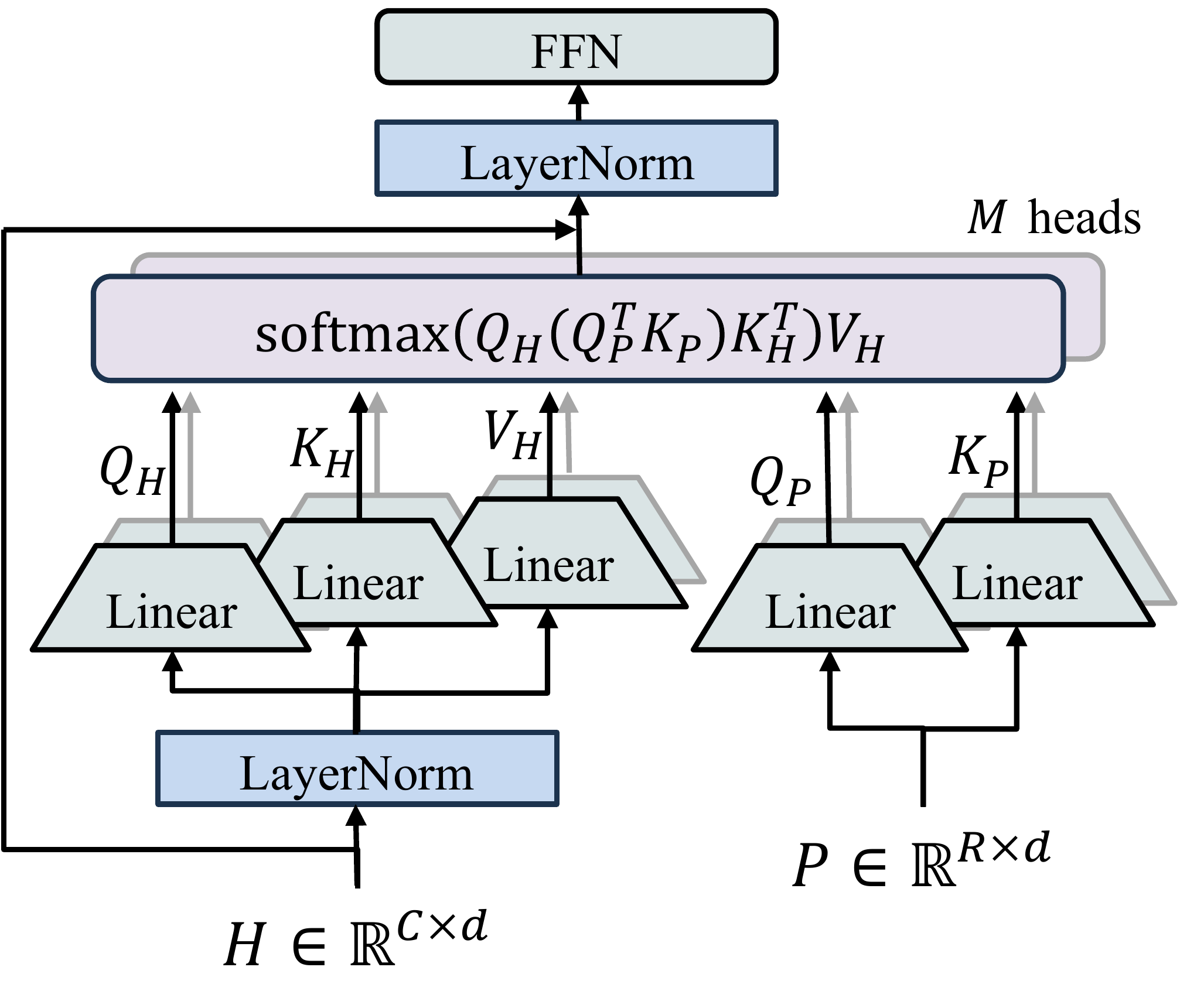}
    \caption{Electrode-cortical-routing attention}
    \label{fig:ECR}
\end{wrapfigure}

\textit{Electrode-cortical-routing Attention.} ECR attention is proposed to model the spatial dependencies between EEG channels through latent cortical groups. We first split $\tilde{H}$ along the temporal axis as $\tilde{H}=\{\tilde{H}_{:,1}, ...,\tilde{H}_{:,N}\}$, where $\tilde{H}_{:, j}\in\mathbb{R}^{C\times d}$ represents the spatial segments at position $j$. Then, we define a learnable latent cortical router $P \in \mathbb{R}^{R\times N\times d}$, which parameterizes $R$ latent cortical groups that mediate channel-wise interactions through soft electrode-cortical associations. These groups do not represent predefined anatomical regions, but learnable latent routing factors that softly organize electrode interactions. The latent cortical router is also divided along the temporal axis as $P=\{P_{:,1}, ...,P_{:,N} \}$, where $P_{:,j}\in \mathbb{R}^{R\times d}$. Then, ECR attention calculates attention score through the relationship between the electrodes and cortical regions:

\begin{equation}
\begin{aligned}
\text{ECR-Attention}(Q_H, K_H, V_H, Q_P, K_P)
= \textit{softmax}(\frac{Q_H (Q_P^T K_P) K_H^T}{\sqrt{d_{head}}})V_H
\end{aligned}
\label{eq:ECR-attention-formulation}
\end{equation}

where $Q_H=\tilde{H}_{:, j}W^Q_H, K_H=\tilde{H}_{:, j}W^K_H, V_H=\tilde{H}_{:, j}W^V_H$ denote the query, key, and value representations of the spatial segments and $Q_P=P_{:, j}W^Q_P, K_P=P_{:, j}W^K_P$ denote the query and key representations of the latent cortical router. ECR attention score is decomposable into two components, electrode-to-cortical and cortical-to-electrode interactions as 
$
    Q_H (Q_P^T K_P) K_H^T =(\tilde{H}_{:, j} W^Q P_{:, j}^T)(P_{:, j} {W^K}^T\tilde{H}_{:, j}^T) 
$, where $W^Q=W^Q_H {W^Q_P}^T, W^K=W^K_H {W^K_P}^T$. ECR attention incorporates signal-driven soft cortical groupings, obtaining the flexibility to learn latent spatial patterns that are optimal for the input signal (see Appendix \ref{appendix_channel_embedding_topography}). Also, ECR attention can be formulated as a low-rank sequential generalization of the attention mechanism in CBraMod, encouraging robust electrode-cortical-electrode dependencies (see Appendix \ref{appendix_ECR_attention}).

\subsection{Noise-robust Neural Tokenizer Training}
Brain activity emerges as continuous signals over time, providing measurable patterns of underlying neuronal processes. Although neural signals are continuous in form, the internal representation in the brain is inherently discrete \citep{discrete1}. This motivates the need to transform continuous neural recordings into discrete embeddings. VQ-VAE \citep{vq-vae} provides a framework for encoding continuous signals into discrete tokens while preserving essential signal information. To achieve strong generalizability, a foundation model should be robust to the diverse sources of noise inherent in signal acquisition. Thus, we train a noise-robust neural tokenizer using temporal-spectral reconstruction.

\paragraph{Noise Augmentation.} Motivated by the denoising autoencoder \citep{dae}, we augment the EEG signals by injecting noise and feed them to our neural tokenizer. The EEG foundation model should robustly capture intrinsic signal semantics while remaining unbiased to particular artifact types. Thus, we adopt Gaussian noise for augmentation. Under a fixed noise-power constraint, Gaussian noise is the maximum-entropy distribution, providing a minimally structured perturbation for noise-robust pretraining \citep{gaussian_entropy}. This choice is also well-motivated in practice: in BCI pipelines, even after filtering prominent artifacts, residual noise inevitably persists in EEG recordings \citep{tanner2015inappropriate}. Moreover, additive Gaussian noise perturbs all frequency bands, exposing the model to broadband corruptions and improving generalization to diverse and unseen noise conditions. VQ-VAE is prone to codebook degeneration when trained solely on noisy data \citep{vqvae-degeneration}. To capture key information in EEG while enhancing robustness to noise, we randomly augment half of the samples in each batch. We denote noise-augmented sample as $\tilde{\textbf{x}}=\{\tilde{\textit{\textbf{x}}}_{ij}=x_{ij} + \sigma\in\mathbb{R}^P | i=1,...,C, j=1,...,N, \sigma \sim \textbf{N}(0, \delta^2) \}$.

\paragraph{Neural Tokenizer.} The neural tokenizer consists of the VQ encoder, the codebook, and the temporal decoder. The codebook $V=\{ v_i | i=1, ..., K \} \in \mathbb{R}^{K\times D}$ contains $K$ discrete tokens of dimension $D$. Given a noise-augmented EEG sample $\tilde{\textbf{x}}$ (or $\textbf{x}$), the VQ encoder encodes it to patch representations $h_{i,j}$. Then, we select the nearest codes of $h_{i,j}$ from codebook embeddings by $z_{i,j}=argmin_k||l_2(h_{i,j})-l_2(v_k)||_2$, where $k\in\{1,...,K\}$ and $l_2$ indicates $l_2$ normalization. Consequently, an EEG sample is tokenized to $\textbf{z}=\{z_{i,j} | i=1,...,C, j=1,...,N \}$.

\paragraph{Temporal-spectral Reconstruction.} Gaussian noise affects the entire spectrum, with weaker effect on low frequencies and stronger effect on high frequencies. Tokenizer–based EEG foundation models struggle to learn frequency-domain information. LaBraM predicts amplitude and phase separately but its phase prediction loss fails to converge, while NeuroLM predicts temporal and amplitude signals but lacks accurate phase modeling, limiting its ability to represent full spectral content. Thus, we propose predicting the original signals in both real and complex domains to capture full frequency information. Specifically, we apply the Discrete Fourier Transform (DFT) to an EEG patch $x_{i,j}=[x[1],x[2],...,x[P]]$ of channel $i$ and time $j$ as $\bar{f}^m_{i,j}=\sum_{t=1}^P x[t]\text{exp}(-\frac{2\pi\textbf{\textit{j}}}{P}mt)$, where $m \in [1, P]$ and $\textbf{\textit{j}}$ is the imaginary unit. We calculate the real and imaginary parts of $x^m_{i,j}$ as $A^m=\sqrt{Re(f^m_{i,j})+Im(f^m_{i,j})}$ and $\phi^m=\arctan(\frac{Im(f^m_{i,j})}{Re(f^m_{i,j})})$. To emphasize learning phase information, we construct a normalized spectral representation in which the amplitudes are normalized to sum to one, $f^m_{i,j}=norm(\bar{f}^m_{i,j})=\frac{A^m}{\sum_{m'=1}^M A^{m'}}e^{-\textbf{\textit{j}}\phi}$.

The normalized codebook embeddings are fed into the temporal decoder, which reconstructs the EEG patches in the temporal domain, denoted by $o^t_{i,j}$. Rather than building a decoder for frequency reconstruction, we derive the normalized spectral representation by applying the DFT to the reconstructed EEG patch, denoted by $o_{i,j}^f=norm(DFT(o_{i,j}^t))$. The total loss for training noise-robust neural tokenizer is defined as:
\begin{equation}
\begin{gathered}
    L_{NT}=\sum_{x\in \mathcal{D}}\sum_{i, j} \Big(||o^t_{i,j}-x_{i,j}||_2^2 + ||o^f_{i,j}-f_{i,j}||^2_2 + \\ 
    ||\textit{\textbf{sg}}((l_2(h_{i,j}))-l_2({v_{z_{i,j}})}||^2_2 + ||(l_2(h_{i,j})-\textit{\textbf{sg}}(l_2({v_{z_{i,j}})})||^2_2 \Big)
\end{gathered}
\end{equation}
where $\mathcal{D}$ is the EEG dataset and $\textit{\textbf{sg}}$ denotes the stop-gradient operation that is an identity during forward and has zero gradients. Since the DFT is differentiable, $L_{NT}$ can be optimized using standard stochastic gradient descent methods \citep{wang2025fredf}.

\subsection{Variability-robust NERVE Pre-training}

\paragraph{Masked EEG Modeling.} We pre-train NERVE following the masked EEG modeling strategy of LaBraM. After patch embeddings $e_{i,j}$, we randomly mask a ratio $r$ of patch embeddings and replace them with a learnable mask token $e_M \in \mathbb{R}^d$. We have EEG patches $e^{\mathcal{M}}=\{e_{i,j}| (i,j)\notin \mathcal{M}\} \cup \{e_M|(i,j)\in\mathcal{M}\}$, where $\mathcal{M}$ is the set of indices of masked patches. The masked EEG signal augmented with time and channel embeddings is fed into the ECR transformer encoder, producing the output $h_{i,j}$. Then, a linear classifier predicts the neural codes of the masked patches. The objective for masked EEG modeling is:
\begin{equation}
L_{MEM}=-\sum_{x\in B}\sum_{(i,j)\in\mathcal{M}}z_{i,j}\cdot\text{log}(\textit{softmax}(\text{Linear}(h_{i,j})))
\end{equation}

\paragraph{Variability-robust Regularization.}
EEG signals exhibit substantial intra- and inter-subject variability, which can lead to unstable predictions and crowded representations in a shared embedding space. To mitigate this issue, we encourage the pre-trained representations to balance alignment and uniformity. Masked EEG modeling promotes alignment by learning context-consistent representations from corrupted inputs \citep{alignment}, while uniformity regularization complements it by preventing local collapse. We therefore employ Kozachenko--Leonenko (KoLeo) regularization \citep{kozachenko}. For each sample, an embedding $h$ is computed by average pooling the output of the NERVE encoder, and the KoLeo loss is formulated as:
\begin{equation}
    L_{KoLeo}=-\frac{1}{|B|}\sum_{i=1}^{|B|} \log\left(\min_{j\neq i} \|l_2(h_i)-l_2(h_j)\|^2\right),
\end{equation}
where $B$ denotes the mini-batch. Importantly, KoLeo does not directly optimize subject separation; rather, jointly with masked EEG modeling, it helps maintain a well-spread embedding space that preserves class-relevant structure across heterogeneous subjects. Thus, we use KoLeo as a variability-robust regularizer, particularly useful for classification tasks with separable decision regions. The overall pre-training objective is $L=L_{MEM}+\alpha L_{KoLeo}$, where $\alpha$ is the regularization coefficient.

\begin{table*}[t]
    \centering
    \tiny
    \caption{Overview of downstream BCI tasks and datasets.}
    \vspace{-2mm}
    \resizebox{\linewidth}{!}{
    \begin{tabular}{cccccccc}
        \toprule
        \textbf{Tasks} & \textbf{Datasets} & \textbf{\# Channels} & \textbf{\# Recordings} & \textbf{\# Subjects} & \textbf{Sampling Rate} & \textbf{Duration} & \textbf{Label} \\
        \midrule
        Seizure Detection
        & TUSL & 20 & 20,750 & 38 & 256 Hz & 3.91 ms & 3-class \\
        \midrule
        \multirow{3}{*}{Emotion Recognition}
        & SEED-V & 62 & 32,706 & 16 & 1000 Hz & 1 ms & 5-class \\
        & DEAP & 32 & 30,745 & 32 & 512 Hz & 1.95 ms & 2-class \\
        & HCI-Tagging Emotion & 32 & 36,435 & 27 & 256 Hz & 3.91 ms & 2-class \\
        \midrule
        Motor Imagery Classification
        & High-Gamma & 73 & 3,076,357 & 14 & 500 Hz & 180–240 ms & 4-class \\
        \midrule
        \multirow{2}{*}{Event Type Classification}
        & TUEV & 23 & 112,464 & - & 256 Hz & 30 ms & 6-class \\
        & BCI-NER Challenge & 56 & 158,264 & 26 & 200 Hz & 5 ms & 2-class \\
        \midrule
        Vigilance Prediction 
        & SEED-VIG & 17 & 1,600 & 23 & 200 Hz & 5 ms & Regression \\
        \midrule
        Semantic Decoding
        & Alljoined-1.6M & 32 & 396,630 & 20 & 256 Hz & 3.91 ms & 3-class (orig. 7-class)\\
        \bottomrule
    \end{tabular}
    }
    \label{tab:eeg-datasets}
\end{table*}

\section{Experiments}
\vspace{-1mm}

\subsection{Pre-training}

\paragraph{Pre-training Dataset.} We collected 27 publicly available EEG datasets with a total of 16,595 hours of recordings. To enhance NERVE’s generalization capability, we curated the pre-training corpus to cover a broad spectrum of BCI tasks, encompassing 10 distinct use cases, such as seizure detection, gait recognition and emotion recognition. Detailed descriptions of all pre-training datasets and tasks are provided in Table \ref{tab:pretraining_datasets_statistics} and Appendix \ref{appendix_a1}. 

\paragraph{Preprocessing.} To preserve the noisy characteristics of real-world EEG recordings, we apply only standard preprocessing procedures commonly used in EEG acquisition pipelines \citep{kim2021influence, temko2011instantaneous, kostas2021bendr, wang2025cbramod}. The detailed preprocessing steps and the underlying rationale are provided in Appendix \ref{appendix_dataprep_and_split_method}. After preprocessing, we obtain 213,784 EEG samples retained for pre-training and 10,956 hours in total, which is a longer duration than the pre-training datasets from LaBraM (2,534.78 hours) and CBraMod (9,000 hours).

\paragraph{Pre-training Settings.} We define the NERVE backbone as a 12-layer ECR Transformer with 200 hidden dimensions, a feed-forward network of 800 dimensions, 10-head ECR attention, and a latent cortical router with 6 cortical groups. The patch size $P$ was set to 200 (1 second), and the number of total patches in the EEG sample was limited to 256 to stabilize resource usage. The stride was fixed at 1 second for noise-robust neural tokenizer and 4 seconds for NERVE model. The noise-robust neural tokenizer and NERVE is pre-trained sequentially on four NVIDIA A100-80G GPUs for about 5 days. More details of the architecture settings can be found in Appendix \ref{appendix:pre-training hyperparameters}.

\begin{table*}[t!]
    \centering
    \tiny
    \caption{The evaluation results on TUSL and High-Gamma (multi-class classification)}
    \vspace{-2mm}
    \begin{tabular}{lcccccc} 
        \toprule
        &\multicolumn{3}{c}{\textbf{TUSL, 3-class}}&\multicolumn{3}{c}{\textbf{High-Gamma, 4-class}}\\
        \cmidrule(lr){2-4}\cmidrule(lr){5-7}
        \textbf{Methods}&\textbf{Balanced Accuracy}&\textbf{Cohen's Kappa}&\textbf{Weighted F1}&\textbf{Balanced Accuracy}&\textbf{Cohen's Kappa}&\textbf{Weighted F1}\\
        \midrule
        EEGNet&0.4167 $\pm$ 0.0934 &0.1265 $\pm$ 0.1365 &0.4040 $\pm$ 0.0813 &0.8231 $\pm$ 0.1077 &0.7641 $\pm$ 0.1437 &0.8255 $\pm$ 0.1059 \\
        EEGConformer&0.4933 $\pm$ 0.0733 &0.2501 $\pm$ 0.1133 &0.4458 $\pm$ 0.0970 &0.5776 $\pm$ 0.1584 &0.4368 $\pm$ 0.2111 &0.5451 $\pm$ 0.1807 \\
        ContraWR&0.4533 $\pm$ 0.0499 &0.1672 $\pm$ 0.0779 &0.3941 $\pm$ 0.0625 &0.9474 $\pm$ 0.0257 &0.9298 $\pm$ 0.0343 &0.9486 $\pm$ 0.0246 \\
        CNN-Transformer&0.4783 $\pm$ 0.0676 &0.1902 $\pm$ 0.1039 &0.3794 $\pm$ 0.0591 &0.8996 $\pm$ 0.0139 &0.8662 $\pm$ 0.0185 &0.9021 $\pm$ 0.0137 \\
        FFCL&0.4500 $\pm$ 0.1217 &0.1790 $\pm$ 0.1895 &0.4112 $\pm$ 0.1694 &0.9528 $\pm$ 0.0177 &0.9371 $\pm$ 0.0236 &0.9537 $\pm$ 0.0170 \\
        ST-Transformer&0.3400 $\pm$ 0.0134 &0.0079 $\pm$ 0.0159 &0.1525 $\pm$ 0.0313 &0.5017 $\pm$ 0.1678 &0.3356 $\pm$ 0.2238 &0.4562 $\pm$ 0.1909 \\
        \midrule
        BIOT&0.5150 $\pm$ 0.0883 &0.2562 $\pm$ 0.1385 &0.4531 $\pm$ 0.0912 &0.4918 $\pm$ 0.0234 &0.3224 $\pm$ 0.0312 &0.4638 $\pm$ 0.0313 \\
        LaBraM&\underline{0.6806} $\pm$ 0.0515 &\underline{0.5020} $\pm$ 0.0800 &0.6386 $\pm$ 0.0490 &0.9855 $\pm$ 0.0037 &0.9807 $\pm$ 0.0049 &0.9856 $\pm$ 0.0037 \\
        CBraMod &0.4467 $\pm$ 0.0598 &0.1420 $\pm$ 0.0939 &0.4103 $\pm$ 0.0641 &0.9189 $\pm$ 0.0097 &0.8919 $\pm$ 0.0130 &0.9190 $\pm$ 0.0102 \\
        NeuroLM&0.4867 $\pm$ 0.0908 &0.2140 $\pm$ 0.1383 &0.4780 $\pm$ 0.0920 &0.9590 $\pm$ 0.0054 &0.9454 $\pm$ 0.0072 &0.9597 $\pm$ 0.0052 \\
        REVE&0.6695 $\pm$ 0.0411 &0.4965 $\pm$ 0.0659 &\textbf{0.6607} $\pm$ 0.0392 &\underline{0.9893} $\pm$ 0.0032 &\underline{0.9857} $\pm$ 0.0042 &\underline{0.9893} $\pm$ 0.0032 \\
        \midrule
        NERVE& \textbf{0.7000} $\pm$ 0.0282 &\textbf{0.5327} $\pm$ 0.0411 &\underline{0.6507} $\pm$ 0.0329 &\textbf{0.9906} $\pm$ 0.0011 &\textbf{0.9875} $\pm$ 0.0015 &\textbf{0.9906} $\pm$ 0.0011 \\
        \bottomrule
    \end{tabular}
    \label{tab:tusl and high-gamma}
\end{table*}
\vspace{-2pt}

\begin{table*}[t!]
    \centering
    \tiny
    \caption{The evaluation results on DEAP and BCI-NER Challenge (binary classification)}
    \vspace{-2mm}
    \begin{tabular}{lcccccc} 
        \toprule
        &\multicolumn{3}{c}{\textbf{DEAP, 2-class}}&\multicolumn{3}{c}{\textbf{BCI-NER Challenge, 2-class}}\\
        \cmidrule(lr){2-4}\cmidrule(lr){5-7}
        \textbf{Methods}&\textbf{Balanced Accuracy}&\textbf{AUC-PR}&\textbf{AUROC}&\textbf{Balanced Accuracy}&\textbf{AUC-PR}&\textbf{AUROC}\\
        \midrule
        EEGNet&0.4758 $\pm$ 0.0242 &0.5511 $\pm$ 0.0161 &0.4190 $\pm$ 0.0387 &0.5045 $\pm$ 0.0025 &0.2874 $\pm$ 0.0094 &0.5188 $\pm$ 0.0098 \\
        EEGConformer&0.5001 $\pm$ 0.0121 &0.5688 $\pm$ 0.0256 &0.4400 $\pm$ 0.0252 &0.4998 $\pm$ 0.0003 &0.2736 $\pm$ 0.0105 &0.5058 $\pm$ 0.0117 \\
        ContraWR&0.4581 $\pm$ 0.0203 &0.6242 $\pm$ 0.0534 &0.4491 $\pm$ 0.0445 &0.4995 $\pm$ 0.0007 &0.2873 $\pm$ 0.0121 &0.5371 $\pm$ 0.0134 \\
        CNN-Transformer&0.4663 $\pm$ 0.0176 &\underline{0.6305} $\pm$ 0.0218 &0.4681 $\pm$ 0.0143 &0.4999 $\pm$ 0.0001 &0.2748 $\pm$ 0.0176 &0.5108 $\pm$ 0.0248 \\
        FFCL&0.4598 $\pm$ 0.0198 &0.6101 $\pm$ 0.0226 &0.4490 $\pm$ 0.0146 &0.4995 $\pm$ 0.0023 &0.2762 $\pm$ 0.0079 &0.5164 $\pm$ 0.0113 \\
        ST-Transformer&0.4338 $\pm$ 0.0266 &0.5523 $\pm$ 0.0199 &0.3997 $\pm$ 0.0273 &0.5009 $\pm$ 0.0008 &0.2935 $\pm$ 0.0131 &0.5290 $\pm$ 0.0078 \\
        \midrule
        BIOT&0.4889 $\pm$ 0.0118 &0.5190 $\pm$ 0.0086 &0.3552 $\pm$ 0.0138 &0.4990 $\pm$ 0.0010 &0.2905 $\pm$ 0.0200 &0.5329 $\pm$ 0.0308 \\
        LaBraM&\underline{0.5002} $\pm$ 0.0003 &0.5824 $\pm$ 0.0155 &0.4152 $\pm$ 0.0161 &0.5000 $\pm$ 0.0001 &0.2671 $\pm$ 0.0149 &0.4883 $\pm$ 0.0306 \\
        CBraMod &0.4511 $\pm$ 0.0268 &0.5666 $\pm$ 0.0517 &0.4068 $\pm$ 0.0617 &0.5115 $\pm$ 0.0133 &0.3004 $\pm$ 0.0144 &0.5305 $\pm$ 0.0067 \\
        NeuroLM&0.4734 $\pm$ 0.0051 &0.6129 $\pm$ 0.0023 &\underline{0.4734} $\pm$ 0.0051 &0.5000 $\pm$ 0.0000 &0.2729 $\pm$ 0.0000 &0.5000 $\pm$ 0.0000 \\
        REVE&0.4882 $\pm$ 0.0125 &0.5808 $\pm$ 0.0247 &0.4382 $\pm$ 0.0359 &\underline{0.5219} $\pm$ 0.0144 &\underline{0.3123} $\pm$ 0.0183 &\textbf{0.5586} $\pm$ 0.0127 \\
        \midrule
        NERVE& \textbf{0.5167} $\pm$ 0.0131 &\textbf{0.6533} $\pm$ 0.0156 &\textbf{0.5406} $\pm$ 0.0267 &\textbf{0.5245} $\pm$ 0.0189 &\textbf{0.3181} $\pm$ 0.0159 &\underline{0.5504} $\pm$ 0.0181 \\
        \bottomrule
    \end{tabular}
    \label{tab:deap and bci}
\end{table*}

\subsection{Experiment Setup of Downstream BCI Tasks}
\paragraph{Downstream BCI Tasks and Datasets.} 
To evaluate the performance of NERVE, we conduct downstream experiments on six BCI tasks across eight public datasets and one real-world dataset, Alljoined-1.6M \citep{alljoined}. These evaluation datasets are widely recognized for their substantial noise levels and variability \citep{obeid2016temple, al2025emotion, schirrmeister2017deep}. Especially, Alljoined-1.6M is collected using an affordable consumer-grade EEG device and contains over 1.6 million visual stimulus trials from 20 participants, serving as a practical benchmark for robustness under naturally noisy acquisition conditions. Due to its large scale, we conduct the evaluation on a stratified 25\% subset while preserving the original dataset-level distributions. A summary of all downstream tasks and their corresponding datasets is provided in Table \ref{tab:eeg-datasets}. Note that all downstream datasets are not included in the pre-training datasets, so we can evaluate the generalization performance of NERVE. We resampled the EEG signals in the downstream datasets into 200 Hz and set the patch length as 200 (1 second) for the consistency with the pre-training dataset. A detailed description of each dataset is provided in Appendix \ref{appendix_a2}.

\textbf{Baselines \& Metrics}. We compare NERVE with both non-foundation and foundation model baselines to ensure rigorous evaluation: EEGNet \citep{eegnet}, EEGConformer \citep{eegconformer}, ContraWR \citep{contrawr}, CNN-Transformer \citep{cnntransformer}, FFCL \citep{ffcl}, and ST-Transformer \citep{sttransformer} for non-foundation model, BIOT \citep{yang2023biot}, LaBraM \citep{jiang2024large}, and CBraMod \citep{wang2025cbramod}, NeuroLM \citep{jiang2025neurolm}, REVE \citep{reve} for foundation model. We re-implemented all baselines using the public code and pre-trained weights in our evaluation setting, as they were reported to be difficult to reproduce. For LaBraM, we fine-tune LaBraM-base, for which pre-trained weights are publicly available. The evaluation metrics are chosen following CBraMod \citep{wang2025cbramod}: balanced accuracy, AUC-PR, and AUROC for binary classification, and balanced accuracy, Cohen's Kappa, and weighted F1 for multi-class classification, and Pearson's correlation, R2 score, and RMSE for regression. We obtain all the results with five different random seeds.

\subsection{Benchmark Evaluation}
We evaluate NERVE and baselines on eight public datasets using a consistent evaluation protocol across all methods (Table \ref{tab:eeg-datasets}). We present results on TUSL, High-Gamma, DEAP, and BCI-NER Challenge, and provide additional results in Appendix \ref{more experimental results}. Table \ref{tab:tusl and high-gamma} presents the evaluation results on TUSL (seizure detection) and High-Gamma (motor imagery classification). NERVE consistently matches or outperforms all baselines on both datasets. On High-Gamma, NERVE achieves the best performance with a small absolute margin over the strongest baseline, while capturing class-wise topographic patterns (see Section \ref{class topography visualiztion} and Figure \ref{fig:class activation topography}). Despite the performance instability caused by TUSL's small sample size, NERVE still yields improved results. Furthermore, the consistent and higher performance observed on DEAP and BCI-NER Challenge (Table \ref{tab:deap and bci}) strongly highlights NERVE's capacity and generalizability across diverse BCI tasks. 

\begin{figure*}[t]
    \centering
    \includegraphics[width=0.98\textwidth]{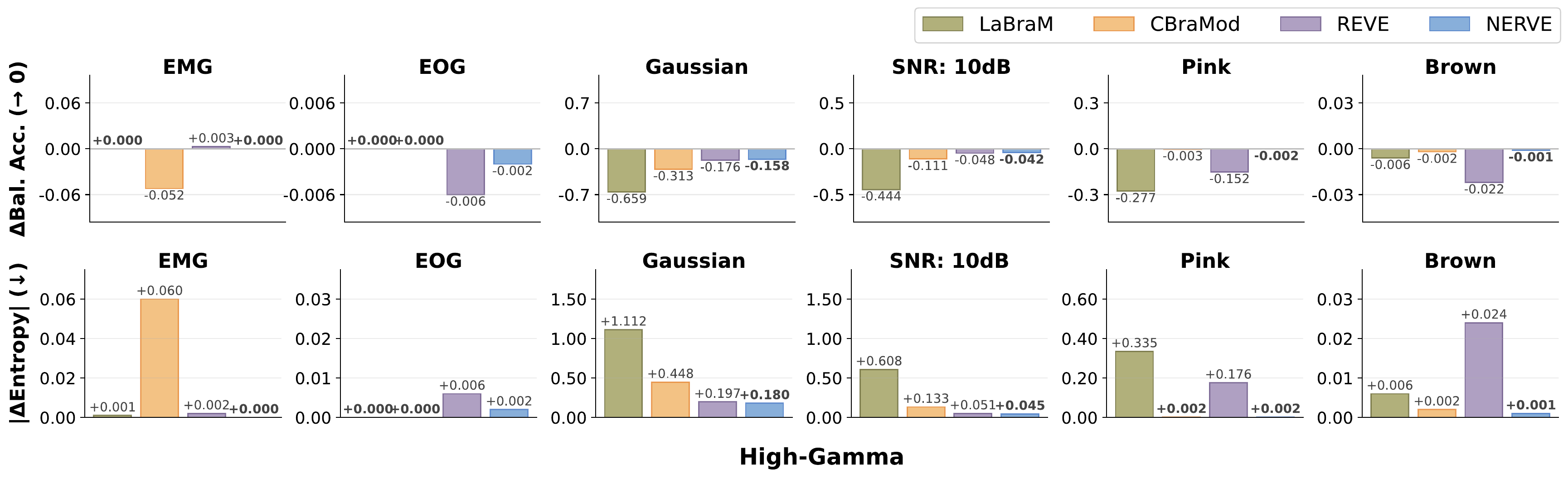}
    \caption{Noise robustness analysis. NERVE maintained stable predictions under diverse synthetic noise conditions. Arrows in the y-label point toward higher robustness.}
    \label{fig:noise robustness analysis high gamma}
\end{figure*}

\section{Analysis \& Real-world Validation}
\label{analysis and ablation}

\paragraph{Robustness to Noise.} We evaluate the noise robustness of EEG foundation models under diverse noise scenarios, comparing NERVE with three strong baselines: LaBraM, CBraMod, and REVE. Models are fine-tuned on clean training sets and evaluated on test sets injected with synthetic noise. We evaluate robustness under common EEG noise scenarios, including physiological artifacts (EMG and EOG), time-domain Gaussian noise, low-SNR inputs at 10 dB, and colored noises (pink and brown). EMG and EOG capture biological acquisition artifacts, whereas Gaussian noise introduces unstructured broadband perturbations. Colored noise further tests robustness to spectrally structured distortions whose power varies across frequencies. We evaluate the performance degradation of foundation models, where smaller degradation indicates greater noise robustness. We also measure the predictive entropy since a noise-robust model is expected to maintain a stable predictive distribution, where smaller changes indicate greater robustness to noise. Although synthetic noise cannot cover all real-world artifacts, our protocol includes physiological, broadband, low-SNR, and spectral perturbations to systematically evaluate robustness under diverse acquisition-related noise conditions.

Figure \ref{fig:noise robustness analysis high gamma} shows the robustness analysis on High-Gamma. NERVE exhibits the smallest or comparable accuracy degradation and predictive entropy change across most noise conditions. In particular, NERVE remains robust not only under Gaussian noise and low-SNR perturbations, where other EEG foundation models show substantial performance drops, but also under colored noise such as pink and brown noise. Since colored noise has frequency-dependent spectral structure, this result suggests that Gaussian noise augmentation during pre-training can improve robustness beyond unstructured broadband perturbations and generalize to spectrally structured signal degradation. These trends are consistent across other datasets, with additional results provided in Appendix \ref{robustness analysis appendix}.

\begin{figure*}[t]
    \centering
    \includegraphics[width=\textwidth]{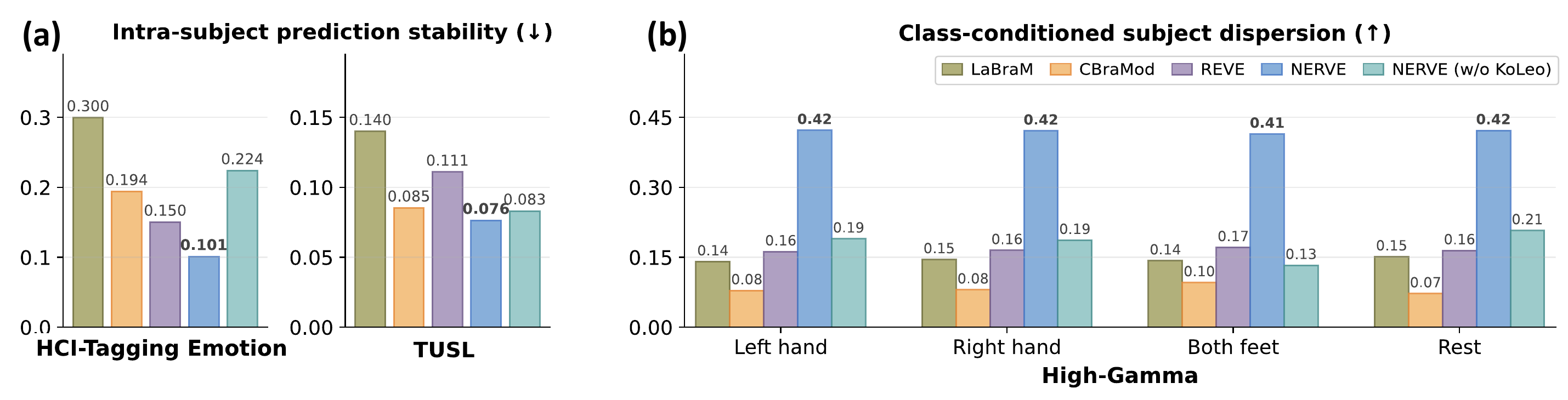}
    \caption{Variability robustness analysis. (a) NERVE achieves the strongest intra-subject prediction stability, indicating superior robustness to intra-subject variability. (b) NERVE yields the largest subject dispersion, suggesting that NERVE preserves subject-dependent heterogeneity.}
    \label{fig:variability analysis}
\end{figure*}

\paragraph{Robustness to Variability.}
EEG signals exhibit high intra- and inter-subject variability, leading to unstable predictions and crowded representations. We first assess intra-subject prediction stability by measuring the standard deviation of predicted logits across samples of the same class within each subject; lower values indicate more consistent predictions under within-subject variations. In Figure \ref{fig:variability analysis} (a), NERVE achieves lower intra-subject distances than existing foundation models on HCI-Tagging Emotion and TUSL, suggesting improved prediction stability under intra-subject variability. 

We further analyze class-conditioned subject dispersion by computing the average pairwise distance between $l_2$-normalized subject embeddings within each class. A larger value indicates that heterogeneous subject-specific patterns are less collapsed in the embedding space on the same class. Figure \ref{fig:variability analysis} (b) shows that NERVE yields the largest subject dispersion on High-Gamma, suggesting that its representations preserve subject-dependent heterogeneity. This behavior is attributed to the joint effect of masked EEG modeling and KoLeo regularization: masked modeling promotes context-consistent alignment, while KoLeo encourages uniformity and mitigates local collapse (see Appendix \ref{appendix_pretrained_embedding}). The variant without KoLeo shows reduced prediction stability and weaker subject dispersion, supporting the role of variability-robust regularization in heterogeneous EEG classification tasks. However, it may hurt regression when smooth target variations should be preserved (see Appendix \ref{ablation-variability-robust-pretraining}).

\begin{wraptable}{r}{0.55\textwidth}
    \centering
    \vspace{-10pt}
    \tiny
    \caption{The evaluation results on Alljoined-1.6M}
    \vspace{-4pt}
    \resizebox{0.55\textwidth}{!}{
    \begin{tabular}{lccc}
        \toprule
        &\multicolumn{3}{c}{\textbf{Alljoined-1.6M, 3-class}}\\
        \cmidrule(lr){2-4}
        \textbf{Methods}&\textbf{Balanced Accuracy}&\textbf{Cohen's Kappa}&\textbf{Weighted F1}\\
        \midrule
        BIOT& 0.3337 $\pm$ 0.0014 & 0.0004 $\pm$ 0.0025 & 0.2990 $\pm$ 0.1121\\
        LaBraM& 0.3333 $\pm$ 0.0000 & 0.0000 $\pm$ 0.0000 & 0.0952 $\pm$ 0.0000 \\
        CBraMod&0.3325 $\pm$ 0.0020 & - 0.0017 $\pm$ 0.0028 & 0.3291 $\pm$ 0.0415 \\
        NeuroLM& 0.3336 $\pm$ 0.0006 & 0.0004 $\pm$ 0.0008 & 0.1299 $\pm$ 0.0989\\
        REVE& 0.3337 $\pm$ 0.0020 & 0.0005 $\pm$ 0.0030 & 0.3285 $\pm$ 0.0361\\
        \midrule
        NERVE& \textbf{0.3349} $\pm$ 0.0022 & \textbf{0.0024} $\pm$ 0.0035 &\textbf{0.3670} $\pm$ 0.0295 \\
        \bottomrule
    \end{tabular}
    }
    \vspace{-10pt}
    \label{tab:alljoined}
\end{wraptable}

\paragraph{Real-world Validation.}

To assess generalization to the real-world EEG data, we evaluate NERVE against EEG foundation model baselines on Alljoined-1.6M, which was collected using consumer-grade EEG hardware. Since this dataset originally contains seven classes with severe class imbalance, we construct a 3-class benchmark by selecting the three most frequent classes and conduct evaluation on this subset. As shown in Table \ref{tab:alljoined}, Alljoined-1.6M is an extremely challenging consumer-grade EEG benchmark, where all foundation models perform close to chance-level accuracy. Nevertheless, NERVE achieves modest but consistent gains in weighted F1 and balanced accuracy, suggesting that acquisition-aware pre-training provides measurable positive transfer under highly noisy real-world conditions.

\section{Conclusion}
\vspace{-1mm}
In this paper, we proposed NERVE, the first EEG foundation model explicitly designed to address signal acquisition challenges that often limit real-world generalization: low SNR, high variability, and latent electrode-cortical spatial dependency. Through noise-robust neural tokenizer training, variability-robust pre-training, and electrode-cortical-routing attention, NERVE achieves competitive performance on benchmark datasets, measurable positive gain on the real-world dataset, and improved robustness to noise and variability compared with existing foundation models. Overall, these findings support that explicitly modeling acquisition-specific characteristics during pre-training can yield more stable and transferable EEG representations, making NERVE a practical foundation for future EEG research and BCI applications. Although NERVE shows modest gains on consumer-grade EEG signals, robust decoding under highly noisy acquisition conditions remains challenging. Future work should investigate scaling behavior with larger and more diverse pre-training corpora and validate NERVE on real-world clinical EEG recordings.

\bibliography{references}

@incollection{MULLERPUTZ2020249,
title = {Chapter 18 - Electroencephalography},
editor = {Nick F. Ramsey and José del R. Millán},
series = {Handbook of Clinical Neurology},
publisher = {Elsevier},
volume = {168},
pages = {249-262},
year = {2020},
booktitle = {Brain-Computer Interfaces},
issn = {0072-9752},
doi = {https://doi.org/10.1016/B978-0-444-63934-9.00018-4},
url = {https://www.sciencedirect.com/science/article/pii/B9780444639349000184},
author = {Gernot R. Müller-Putz},
}

@article{electrode-spatial-revision,
  title={A Topology-Aware Multiscale Feature Fusion Network for EEG-Based Motor Imagery Decoding},
  author={Shen, Chaowen and Namiki, Akio},
  journal={Knowledge-Based Systems},
  pages={114540},
  year={2025},
  publisher={Elsevier}
}

@article{seizure,
  title={A robust methodology for classification of epileptic seizures in EEG signals},
  author={Tzimourta, Katerina D and Tzallas, Alexandros T and Giannakeas, Nikolaos and Astrakas, Loukas G and Tsalikakis, Dimitrios G and Angelidis, Pantelis and Tsipouras, Markos G},
  journal={Health and Technology},
  volume={9},
  number={2},
  pages={135--142},
  year={2019},
  publisher={Springer}
}

@article{sleep,
  title={A novel multi-class EEG-based sleep stage classification system},
  author={Memar, Pejman and Faradji, Farhad},
  journal={IEEE Transactions on Neural Systems and Rehabilitation Engineering},
  volume={26},
  number={1},
  pages={84--95},
  year={2017},
  publisher={IEEE}
}

@article{cnn,
  title={Epileptic seizure detection based on EEG signals and CNN},
  author={Zhou, Mengni and Tian, Cheng and Cao, Rui and Wang, Bin and Niu, Yan and Hu, Ting and Guo, Hao and Xiang, Jie},
  journal={Frontiers in neuroinformatics},
  volume={12},
  pages={95},
  year={2018},
  publisher={Frontiers Media SA}
}

@inproceedings{rnn,
  title={ChronoNet: A deep recurrent neural network for abnormal EEG identification},
  author={Roy, Subhrajit and Kiral-Kornek, Isabell and Harrer, Stefan},
  booktitle={Conference on artificial intelligence in medicine in Europe},
  pages={47--56},
  year={2019},
  organization={Springer}
}

@article{wang2024eegpt,
  title={Eegpt: Pretrained transformer for universal and reliable representation of eeg signals},
  author={Wang, Guangyu and Liu, Wenchao and He, Yuhong and Xu, Cong and Ma, Lin and Li, Haifeng},
  journal={Advances in Neural Information Processing Systems},
  volume={37},
  pages={39249--39280},
  year={2024}
}

@article{denoising-dualpathway,
  title={A general dual-pathway network for EEG denoising},
  author={Xiong, Wenjing and Ma, Lin and Li, Haifeng},
  journal={Frontiers in Neuroscience},
  volume={17},
  pages={1258024},
  year={2024},
  publisher={Frontiers Media SA}
}

@article{denoising-attention,
  title={A novel EEG artifact removal algorithm based on an advanced attention mechanism},
  author={Jiang, Rui and Tong, Shen and Wu, Jiawei and Hu, Haowei and Zhang, Ran and Wang, Heng and Zhao, Yan and Zhu, Weixin and Li, Shuyan and Zhang, Xiao},
  journal={Scientific Reports},
  volume={15},
  number={1},
  pages={19419},
  year={2025},
  publisher={Nature Publishing Group UK London}
}

@INPROCEEDINGS{eeg-gmacn,
  author={Ye, Haili and Goerttler, Stephan and He, Fei},
  booktitle={2024 46th Annual International Conference of the IEEE Engineering in Medicine and Biology Society (EMBC)}, 
  title={EEG-GMACN: Interpretable EEG Graph Mutual Attention Convolutional Network}, 
  year={2024},
  volume={},
  number={},
  pages={1-4},
  doi={10.1109/EMBC53108.2024.10782694}}

@article{li2023stgate,
  title={STGATE: Spatial-temporal graph attention network with a transformer encoder for EEG-based emotion recognition},
  author={Li, Jingcong and Pan, Weijian and Huang, Haiyun and Pan, Jiahui and Wang, Fei},
  journal={Frontiers in Human Neuroscience},
  volume={17},
  pages={1169949},
  year={2023},
  publisher={Frontiers Media SA}
}

@article{contrawr,
  title={Self-supervised EEG representation learning for automatic sleep staging},
  author={Yang, Chaoqi and Xiao, Danica and Westover, M Brandon and Sun, Jimeng},
  journal={arXiv preprint arXiv:2110.15278},
  year={2021}
}

@inproceedings{cnntransformer,
  title={Transformer convolutional neural networks for automated artifact detection in scalp EEG},
  author={Peh, Wei Yan and Yao, Yuanyuan and Dauwels, Justin},
  booktitle={2022 44th Annual International Conference of the IEEE Engineering in Medicine \& Biology Society (EMBC)},
  pages={3599--3602},
  year={2022},
  organization={IEEE}
}

@article{ffcl,
  title={Motor imagery EEG classification algorithm based on CNN-LSTM feature fusion network},
  author={Li, Hongli and Ding, Man and Zhang, Ronghua and Xiu, Chunbo},
  journal={Biomedical signal processing and control},
  volume={72},
  pages={103342},
  year={2022},
  publisher={Elsevier}
}

@article{sttransformer,
  title={Transformer-based spatial-temporal feature learning for EEG decoding},
  author={Song, Yonghao and Jia, Xueyu and Yang, Lie and Xie, Longhan},
  journal={arXiv preprint arXiv:2106.11170},
  year={2021}
}

@article{variability,
  title={A large EEG dataset for studying cross-session variability in motor imagery brain-computer interface},
  author={Ma, Jun and Yang, Banghua and Qiu, Wenzheng and Li, Yunzhe and Gao, Shouwei and Xia, Xinxing},
  journal={Scientific Data},
  volume={9},
  number={1},
  pages={531},
  year={2022},
  publisher={Nature Publishing Group UK London}
}

@article{transformer,
  title={EEGformer: A transformer--based brain activity classification method using EEG signal},
  author={Wan, Zhijiang and Li, Manyu and Liu, Shichang and Huang, Jiajin and Tan, Hai and Duan, Wenfeng},
  journal={Frontiers in neuroscience},
  volume={17},
  pages={1148855},
  year={2023},
  publisher={Frontiers Media SA}
}

@article{gnn,
  title={ACM-GNN: Adaptive Cluster-Oriented Modularity Graph Neural Network for EEG Depression Detection},
  author={Zhang, Tong and Hu, Tingting and Wu, Mengqi and Xu, Zihua and Chen, CL Philip},
  journal={IEEE Transactions on Computational Social Systems},
  year={2025},
  publisher={IEEE}
}

@article{yang2023biot,
  title={Biot: Biosignal transformer for cross-data learning in the wild},
  author={Yang, Chaoqi and Westover, M and Sun, Jimeng},
  journal={Advances in Neural Information Processing Systems},
  volume={36},
  pages={78240--78260},
  year={2023}
}

@inproceedings{
jiang2024large,
title={Large Brain Model for Learning Generic Representations with Tremendous {EEG} Data in {BCI}},
author={Weibang Jiang and Liming Zhao and Bao-liang Lu},
booktitle={The Twelfth International Conference on Learning Representations},
year={2024},
url={https://openreview.net/forum?id=QzTpTRVtrP}
}

@inproceedings{
wang2025cbramod,
title={{CB}raMod: A Criss-Cross Brain Foundation Model for {EEG} Decoding},
author={Jiquan Wang and Sha Zhao and Zhiling Luo and Yangxuan Zhou and Haiteng Jiang and Shijian Li and Tao Li and Gang Pan},
booktitle={The Thirteenth International Conference on Learning Representations},
year={2025},
url={https://openreview.net/forum?id=NPNUHgHF2w}
}

@article{kostas2021bendr,
  title={BENDR: Using transformers and a contrastive self-supervised learning task to learn from massive amounts of EEG data},
  author={Kostas, Demetres and Aroca-Ouellette, Stephane and Rudzicz, Frank},
  journal={Frontiers in Human Neuroscience},
  volume={15},
  pages={653659},
  year={2021},
  publisher={Frontiers Media SA}
}

@inproceedings{cui2024neuro,
  title={Neuro-gpt: Towards a foundation model for eeg},
  author={Cui, Wenhui and Jeong, Woojae and Th{\"o}lke, Philipp and Medani, Takfarinas and Jerbi, Karim and Joshi, Anand A and Leahy, Richard M},
  booktitle={2024 IEEE International Symposium on Biomedical Imaging (ISBI)},
  pages={1--5},
  year={2024},
  organization={IEEE}
}

@inproceedings{dae,
author = {Vincent, Pascal and Larochelle, Hugo and Bengio, Yoshua and Manzagol, Pierre-Antoine},
title = {Extracting and composing robust features with denoising autoencoders},
year = {2008},
isbn = {9781605582054},
publisher = {Association for Computing Machinery},
address = {New York, NY, USA},
url = {https://doi.org/10.1145/1390156.1390294},
doi = {10.1145/1390156.1390294},
booktitle = {Proceedings of the 25th International Conference on Machine Learning},
pages = {1096–1103},
numpages = {8},
location = {Helsinki, Finland},
series = {ICML '08}
}

@article{eegnet,
  title={EEGNet: a compact convolutional neural network for EEG-based brain--computer interfaces},
  author={Lawhern, Vernon J and Solon, Amelia J and Waytowich, Nicholas R and Gordon, Stephen M and Hung, Chou P and Lance, Brent J},
  journal={Journal of neural engineering},
  volume={15},
  number={5},
  pages={056013},
  year={2018},
  publisher={iOP Publishing}
}

@article{mcinnes2018umap,
  title={Umap: Uniform manifold approximation and projection for dimension reduction},
  author={McInnes, Leland and Healy, John and Melville, James},
  journal={arXiv preprint arXiv:1802.03426},
  year={2018}
}

@article{eegconformer,
  title={EEG conformer: Convolutional transformer for EEG decoding and visualization},
  author={Song, Yonghao and Zheng, Qingqing and Liu, Bingchuan and Gao, Xiaorong},
  journal={IEEE Transactions on Neural Systems and Rehabilitation Engineering},
  volume={31},
  pages={710--719},
  year={2022},
  publisher={IEEE}
}

@article{vq-noise,
  title={Robustmq: benchmarking robustness of quantized models},
  author={Xiao, Yisong and Liu, Aishan and Zhang, Tianyuan and Qin, Haotong and Guo, Jinyang and Liu, Xianglong},
  journal={Visual Intelligence},
  volume={1},
  number={1},
  pages={30},
  year={2023},
  publisher={Springer}
}

@inproceedings{gradcam,
  title={Grad-cam: Visual explanations from deep networks via gradient-based localization},
  author={Selvaraju, Ramprasaath R and Cogswell, Michael and Das, Abhishek and Vedantam, Ramakrishna and Parikh, Devi and Batra, Dhruv},
  booktitle={Proceedings of the IEEE international conference on computer vision},
  pages={618--626},
  year={2017}
}

@article{dae-generalization,
  title={Stacked denoising autoencoders: Learning useful representations in a deep network with a local denoising criterion.},
  author={Vincent, Pascal and Larochelle, Hugo and Lajoie, Isabelle and Bengio, Yoshua and Manzagol, Pierre-Antoine and Bottou, L{\'e}on},
  journal={Journal of machine learning research},
  volume={11},
  number={12},
  year={2010}
}

@inproceedings{snr1,
  title={A curriculum learning method for improved noise robustness in automatic speech recognition},
  author={Braun, Stefan and Neil, Daniel and Liu, Shih-Chii},
  booktitle={2017 25th European Signal Processing Conference (EUSIPCO)},
  pages={548--552},
  year={2017},
  organization={IEEE}
}

@article{snr2,
  title={A method to extract realistic artifacts from electrocardiogram recordings for robust algorithm testing},
  author={Galeotti, Loriano and Scully, Christopher G},
  journal={Journal of electrocardiology},
  volume={51},
  number={6},
  pages={S56--S60},
  year={2018},
  publisher={Elsevier}
}

@article{linformer,
  title={Linformer: Self-attention with linear complexity},
  author={Wang, Sinong and Li, Belinda Z and Khabsa, Madian and Fang, Han and Ma, Hao},
  journal={arXiv preprint arXiv:2006.04768},
  year={2020}
}

@article{dae-scorematching,
  title={A connection between score matching and denoising autoencoders},
  author={Vincent, Pascal},
  journal={Neural computation},
  volume={23},
  number={7},
  pages={1661--1674},
  year={2011},
  publisher={MIT Press}
}

@INPROCEEDINGS{electrode-gnn,
  author={Demir, Andac and Koike-Akino, Toshiaki and Wang, Ye and Haruna, Masaki and Erdogmus, Deniz},
  booktitle={2021 43rd Annual International Conference of the IEEE Engineering in Medicine and Biology Society (EMBC)}, 
  title={EEG-GNN: Graph Neural Networks for Classification of Electroencephalogram (EEG) Signals}, 
  year={2021},
  volume={},
  number={},
  pages={1061-1067},
  doi={10.1109/EMBC46164.2021.9630194}}

@ARTICLE{discrete1,
  author={Tee, James and Taylor, Desmond P.},
  journal={IEEE Transactions on Molecular, Biological, and Multi-Scale Communications}, 
  title={Is Information in the Brain Represented in Continuous or Discrete Form?}, 
  year={2020},
  volume={6},
  number={3},
  pages={199-209},
  doi={10.1109/TMBMC.2020.3025249}}

@inproceedings{vq-vae,
 author = {van den Oord, Aaron and Vinyals, Oriol and kavukcuoglu, koray},
 booktitle = {Advances in Neural Information Processing Systems},
 editor = {I. Guyon and U. Von Luxburg and S. Bengio and H. Wallach and R. Fergus and S. Vishwanathan and R. Garnett},
 pages = {},
 publisher = {Curran Associates, Inc.},
 title = {Neural Discrete Representation Learning},
 url = {https://proceedings.neurips.cc/paper_files/paper/2017/file/7a98af17e63a0ac09ce2e96d03992fbc-Paper.pdf},
 volume = {30},
 year = {2017}
}

@article{vqvae-degeneration,
  title={Vector-quantized variational autoencoder for phase-aware speech enhancement},
  author={Ho, Tuan Vu and Nguyen, Quoc Huy and Akagi, Masato and Unoki, Masashi},
  year={2022},
  publisher={International Speech Communication Association}
}

@inproceedings{
jiang2025neurolm,
title={NeuroLM: A Universal Multi-task Foundation Model for Bridging the Gap between Language and EEG Signals},
author={Weibang Jiang and Yansen Wang and Bao-liang Lu and Dongsheng Li},
booktitle={The Thirteenth International Conference on Learning Representations},
year={2025},
}

@inproceedings{
wang2025fredf,
title={FreDF: Learning to Forecast in the Frequency Domain},
author={Hao Wang and Lichen Pan and Yuan Shen and Zhichao Chen and Degui Yang and Yifei Yang and Sen Zhang and Xinggao Liu and Haoxuan Li and Dacheng Tao},
booktitle={The Thirteenth International Conference on Learning Representations},
year={2025},
}

@inproceedings{alignment,
 author = {Zhang, Qi and Wang, Yifei and  Wang, Yisen},
 booktitle = {Advances in Neural Information Processing Systems},
 editor = {S. Koyejo and S. Mohamed and A. Agarwal and D. Belgrave and K. Cho and A. Oh},
 pages = {27127--27139},
 publisher = {Curran Associates, Inc.},
 title = {How Mask Matters: Towards Theoretical Understandings of Masked Autoencoders},
 volume = {35},
 year = {2022}
}

@inproceedings{
kozachenko,
title={Spreading vectors for similarity search},
author={Alexandre Sablayrolles and Matthijs Douze and Cordelia Schmid and Hervé Jégou},
booktitle={International Conference on Learning Representations},
year={2019},
}

@article{tanner2015inappropriate,
  title={How inappropriate high-pass filters can produce artifactual effects and incorrect conclusions in ERP studies of language and cognition},
  author={Tanner, Darren and Morgan-Short, Kara and Luck, Steven J},
  journal={Psychophysiology},
  volume={52},
  number={8},
  pages={997--1009},
  year={2015},
  publisher={Wiley Online Library}
}

@article{al2025emotion,
  title={Emotion recognition in EEG Signals: Deep and machine learning approaches, challenges, and future directions},
  author={Al-Hadithy, Samara S and Abdalkafor, Ahmed Subhi and Al-Khateeb, Belal},
  journal={Computers in Biology and Medicine},
  volume={196},
  pages={110713},
  year={2025},
  publisher={Elsevier}
}

@article{trujillo2017effect,
  title={The effect of electroencephalogram (EEG) reference choice on information-theoretic measures of the complexity and integration of EEG signals},
  author={Trujillo, Logan T and Stanfield, Candice T and Vela, Ruben D},
  journal={Frontiers in neuroscience},
  volume={11},
  pages={425},
  year={2017},
  publisher={Frontiers Media SA}
}

@article{obeid2016temple,
  title={The temple university hospital EEG data corpus},
  author={Obeid, Iyad and Picone, Joseph},
  journal={Frontiers in neuroscience},
  volume={10},
  pages={196},
  year={2016},
  publisher={Frontiers Media SA}
}

@article{stevenson2019dataset,
  title={A dataset of neonatal EEG recordings with seizure annotations},
  author={Stevenson, Nathan J and Tapani, Karoliina and Lauronen, Leena and Vanhatalo, Sampsa},
  journal={Scientific data},
  volume={6},
  number={1},
  pages={1--8},
  year={2019},
  publisher={Nature Publishing Group}
}

@article{detti2020siena,
  title={Siena scalp EEG database},
  author={Detti, Paolo},
  journal={physionet},
  volume={10},
  pages={493},
  year={2020}
}

@article{shah2018temple,
  title={The temple university hospital seizure detection corpus},
  author={Shah, Vinit and Von Weltin, Eva and Lopez, Silvia and McHugh, James Riley and Veloso, Lillian and Golmohammadi, Meysam and Obeid, Iyad and Picone, Joseph},
  journal={Frontiers in neuroinformatics},
  volume={12},
  pages={83},
  year={2018},
  publisher={Frontiers Media SA}
}

@article{zheng2015investigating,
  title={Investigating critical frequency bands and channels for EEG-based emotion recognition with deep neural networks},
  author={Zheng, Wei-Long and Lu, Bao-Liang},
  journal={IEEE Transactions on autonomous mental development},
  volume={7},
  number={3},
  pages={162--175},
  year={2015},
  publisher={IEEE}
}

@article{zheng2018emotionmeter,
  title={Emotionmeter: A multimodal framework for recognizing human emotions},
  author={Zheng, Wei-Long and Liu, Wei and Lu, Yifei and Lu, Bao-Liang and Cichocki, Andrzej},
  journal={IEEE transactions on cybernetics},
  volume={49},
  number={3},
  pages={1110--1122},
  year={2018},
  publisher={IEEE}
}

@article{katsigiannis2017dreamer,
  title={DREAMER: A database for emotion recognition through EEG and ECG signals from wireless low-cost off-the-shelf devices},
  author={Katsigiannis, Stamos and Ramzan, Naeem},
  journal={IEEE journal of biomedical and health informatics},
  volume={22},
  number={1},
  pages={98--107},
  year={2017},
  publisher={IEEE}
}

@article{savran12006emotiondetection,
  title={Emotiondetection in the loop from brain signals and facial images},
  author={Savran$^1$, Arman and Ciftci$^1$, Koray and Chanel, Guillame and Mota, Javier Cruz and Viet, Luong Hong and Sankur$^1$, B{\"u}lent and Akarun$^1$, Lale and Caplier, Alice and Rombaut, Michele},
  year={2006}
}

@article{torkamani2020prediction,
  title={Prediction of reaction time and vigilance variability from spatio-spectral features of resting-state EEG in a long sustained attention task},
  author={Torkamani-Azar, Mastaneh and Kanik, Sumeyra Demir and Aydin, Serap and Cetin, Mujdat},
  journal={IEEE journal of biomedical and health informatics},
  volume={24},
  number={9},
  pages={2550--2558},
  year={2020},
  publisher={IEEE}
}

@inproceedings{kalanadhabhatta2021fatigueset,
  title={FatigueSet: A multi-modal dataset for modeling mental fatigue and fatigability},
  author={Kalanadhabhatta, Manasa and Min, Chulhong and Montanari, Alessandro and Kawsar, Fahim},
  booktitle={International Conference on Pervasive Computing Technologies for Healthcare},
  pages={204--217},
  year={2021},
  organization={Springer}
}

@article{lim2018stew,
  title={STEW: Simultaneous task EEG workload data set},
  author={Lim, Wei Lun and Sourina, Olga and Wang, Lipo P},
  journal={IEEE Transactions on Neural Systems and Rehabilitation Engineering},
  volume={26},
  number={11},
  pages={2106--2114},
  year={2018},
  publisher={IEEE}
}

@data{T8/HAYF5H_2021,
author = {Trujillo, Logan},
publisher = {Texas Data Repository},
title = {{Raw EEG Data}},
year = {2021},
version = {V1},
doi = {10.18738/T8/HAYF5H},
url = {https://doi.org/10.18738/T8/HAYF5H}
}

@article{zyma2019electroencephalograms,
  title={Electroencephalograms during mental arithmetic task performance},
  author={Zyma, Igor and Tukaev, Sergii and Seleznov, Ivan and Kiyono, Ken and Popov, Anton and Chernykh, Mariia and Shpenkov, Oleksii},
  journal={Data},
  volume={4},
  number={1},
  pages={14},
  year={2019},
  publisher={MDPI}
}

@article{shin2018simultaneous,
  title={Simultaneous acquisition of EEG and NIRS during cognitive tasks for an open access dataset},
  author={Shin, Jaeyoung and Von L{\"u}hmann, Alexander and Kim, Do-Won and Mehnert, Jan and Hwang, Han-Jeong and M{\"u}ller, Klaus-Robert},
  journal={Scientific data},
  volume={5},
  number={1},
  pages={1--16},
  year={2018},
  publisher={Nature Publishing Group}
}

@article{mumtaz2016mdd,
  title={MDD patients and healthy controls EEG data (new)},
  author={Mumtaz, Wajid},
  journal={figshare, Dataset},
  year={2016}
}

@inproceedings{ghassemi2018you,
title={You snooze, you win: the physionet/computing in cardiology challenge 2018},
author={Ghassemi, Mohammad M. and Moody, Benjamin E. and Lehman, Li-Wei H. and Song, Chengyin and Li, Qiao and Sun, Hang and Mark, Roger G. and Westover, M. Brandon and Clifford, Gari D.},
booktitle={2018 Computing in Cardiology Conference (CinC)},
volume={45},
year={2018},
organization={IEEE}
}

@misc{brunner2008bci,
title        = {BCI Competition 2008 – Graz data set A},
author       = {Brunner, Clemens and Leeb, Robert and M{\"u}ller-Putz, Gernot R. and Schl{\"o}gl, Alois and Pfurtscheller, Gert},
year         = {2008},
howpublished = {Graz University of Technology, Austria}
}

@misc{leeb2008bci,
title        = {BCI Competition 2008 – Graz data set B},
author       = {Leeb, Robert and Brunner, Clemens and M{\"u}ller-Putz, Gernot R. and Schl{\"o}gl, Alois and Pfurtscheller, Gert},
year         = {2008},
howpublished = {Graz University of Technology, Austria}
}

@article{blankertz2007non,
title   = {The non-invasive Berlin Brain-Computer Interface: Fast acquisition of effective performance in untrained subjects},
author  = {Blankertz, Benjamin and Dornhege, Guido and Krauledat, Matthias and M{\"u}ller, Klaus-Robert and Curio, Gabriel},
journal = {NeuroImage},
volume  = {37},
number  = {2},
pages   = {539--550},
year    = {2007}
}

@misc{ma2022shu,
title        = {SHU Multi-session Dataset},
author       = {Ma, Jun and Yang, Banghua and Qiu, Wenzheng and Li, Yunzhe and Gao, Shouwei and Xia, XinXing},
year         = {2022},
howpublished = {\url{https://doi.org/10.6084/m9.figshare.19228725.v3}},
note         = {figshare. Software}
}

@article{margaux2012objective,
title   = {Objective and Subjective Evaluation of Online Error Correction during P300‐Based Spelling},
author  = {Margaux, Perrin and others},
journal = {Advances in Human‐Computer Interaction},
volume  = {2012},
number  = {1},
pages   = {578295},
year    = {2012}
}

@misc{korczowski2019brain,
title        = {Brain Invaders calibration-less P300-based BCI with modulation of flash duration Dataset (bi2015a)},
author       = {Korczowski, Louis and others},
year         = {2019},
howpublished = {GIPSA-lab, France. Dissertation}
}

@article{he2018mobile,
title   = {A mobile brain-body imaging dataset recorded during treadmill walking with a brain-computer interface},
author  = {He, Yongtian and others},
journal = {Scientific Data},
volume  = {5},
number  = {1},
pages   = {1--10},
year    = {2018}
}

@article{jeong2022international,
title   = {2020 International brain--computer interface competition: A review},
author  = {Jeong, Ji-Hoon and others},
journal = {Frontiers in Human Neuroscience},
volume  = {16},
pages   = {898300},
year    = {2022}
}

@article{luciw2014multi,
title   = {Multi-channel EEG recordings during 3,936 grasp and lift trials with varying weight and friction},
author  = {Luciw, Matthew D. and Jarocka, Ewa and Edin, Benoni B.},
journal = {Scientific Data},
volume  = {1},
number  = {1},
pages   = {1--11},
year    = {2014}
}

@inproceedings{von2017electroencephalographic,
  title={Electroencephalographic slowing: A primary source of error in automatic seizure detection},
  author={von Weltin, Eva and Ahsan, Tameem and Shah, Vinit and Jamshed, Dawer and Golmohammadi, Meysam and Obeid, Iyad and Picone, Joseph},
  booktitle={2017 IEEE signal processing in medicine and biology symposium (SPMB)},
  pages={1--5},
  year={2017},
  organization={IEEE}
}

@article{koelstra2011deap,
  title={Deap: A database for emotion analysis; using physiological signals},
  author={Koelstra, Sander and Muhl, Christian and Soleymani, Mohammad and Lee, Jong-Seok and Yazdani, Ashkan and Ebrahimi, Touradj and Pun, Thierry and Nijholt, Anton and Patras, Ioannis},
  journal={IEEE transactions on affective computing},
  volume={3},
  number={1},
  pages={18--31},
  year={2011},
  publisher={IEEE}
}

@article{soleymani2011multimodal,
  title={A multimodal database for affect recognition and implicit tagging},
  author={Soleymani, Mohammad and Lichtenauer, Jeroen and Pun, Thierry and Pantic, Maja},
  journal={IEEE transactions on affective computing},
  volume={3},
  number={1},
  pages={42--55},
  year={2011},
  publisher={IEEE}
}

@inproceedings{harati2015improved,
  title={Improved EEG event classification using differential energy},
  author={Harati, Amir and Golmohammadi, Meysam and Lopez, Silvia and Obeid, Iyad and Picone, Joseph},
  booktitle={2015 IEEE Signal Processing in Medicine and Biology Symposium (SPMB)},
  pages={1--4},
  year={2015},
  organization={IEEE}
}

@article{liu2021comparing,
  title={Comparing recognition performance and robustness of multimodal deep learning models for multimodal emotion recognition},
  author={Liu, Wei and Qiu, Jie-Lin and Zheng, Wei-Long and Lu, Bao-Liang},
  journal={IEEE Transactions on Cognitive and Developmental Systems},
  volume={14},
  number={2},
  pages={715--729},
  year={2021},
  publisher={IEEE}
}

@article{6cortical,
  title={The organization of the human cerebral cortex estimated by intrinsic functional connectivity},
  author={Yeo, BT Thomas and Krienen, Fenna M and Sepulcre, Jorge and Sabuncu, Mert R and Lashkari, Danial and Hollinshead, Marisa and Roffman, Joshua L and Smoller, Jordan W and Z{\"o}llei, Lilla and Polimeni, Jonathan R and others},
  journal={Journal of neurophysiology},
  year={2011},
  publisher={American Physiological Society Bethesda, MD}
}

@misc{mattout2014bci,
  title={Bci challenge@ ner 2015},
  author={Mattout, J and Maucle, M and Kan, W},
  year={2014},
  publisher={San Francisco, CA, USA: Kaggle}
}

@article{zheng2017multimodal,
  title={A multimodal approach to estimating vigilance using EEG and forehead EOG},
  author={Zheng, Wei-Long and Lu, Bao-Liang},
  journal={Journal of neural engineering},
  volume={14},
  number={2},
  pages={026017},
  year={2017},
  publisher={iOP Publishing}
}

@article{schirrmeister2017deep,
title   = {Deep learning with convolutional neural networks for EEG decoding and visualization},
author  = {Schirrmeister, Robin Tibor and others},
journal = {Human Brain Mapping},
volume  = {38},
number  = {11},
pages   = {5391--5420},
year    = {2017}
}

@article{kim2021influence,
  title={Influence of the number of channels and classification algorithm on the performance robustness to electrode shift in steady-state visual evoked potential-based brain-computer interfaces},
  author={Kim, Hodam and Im, Chang-Hwan},
  journal={Frontiers in neuroinformatics},
  volume={15},
  pages={750839},
  year={2021},
  publisher={Frontiers Media SA}
}

@article{tong2023learnable,
  title={A learnable EEG channel selection method for MI-BCI using efficient channel attention},
  author={Tong, Lina and Qian, Yihui and Peng, Liang and Wang, Chen and Hou, Zeng-Guang},
  journal={Frontiers in Neuroscience},
  volume={17},
  pages={1276067},
  year={2023},
  publisher={Frontiers Media SA}
}

@inproceedings{shan2012eeg,
  title={EEG-based motor imagery classification accuracy improves with gradually increased channel number},
  author={Shan, Haijun and Yuan, Han and Zhu, Shanan and He, Bin},
  booktitle={2012 Annual International Conference of the IEEE Engineering in Medicine and Biology Society},
  pages={1695--1698},
  year={2012},
  organization={IEEE}
}

@article{temko2011instantaneous,
  title={Instantaneous measure of EEG channel importance for improved patient-adaptive neonatal seizure detection},
  author={Temko, Andriy and Lightbody, Gordon and Thomas, Eoin M and Boylan, Geraldine B and Marnane, William},
  journal={IEEE transactions on biomedical engineering},
  volume={59},
  number={3},
  pages={717--727},
  year={2011},
  publisher={IEEE}
}

@article{apicella2023effects,
  title={On the effects of data normalization for domain adaptation on EEG data},
  author={Apicella, Andrea and Isgr{\`o}, Francesco and Pollastro, Andrea and Prevete, Roberto},
  journal={Engineering Applications of Artificial Intelligence},
  volume={123},
  pages={106205},
  year={2023},
  publisher={Elsevier}
}

@article{xiao2025brainomni,
  title={BrainOmni: A Brain Foundation Model for Unified EEG and MEG Signals},
  author={Xiao, Qinfan and Cui, Ziyun and Zhang, Chi and Chen, Siqi and Wu, Wen and Thwaites, Andrew and Woolgar, Alexandra and Zhou, Bowen and Zhang, Chao},
  journal={arXiv preprint arXiv:2505.18185},
  year={2025}
}

@article{gaussian_entropy,
  title={Information theoretic inequalities},
  author={Dembo, Amir and Cover, Thomas M and Thomas, Joy A},
  journal={IEEE Transactions on Information theory},
  volume={37},
  number={6},
  pages={1501--1518},
  year={2002},
  publisher={IEEE}
}

@article{ding2024eeg,
  title={EEG-Deformer: A dense convolutional transformer for brain-computer interfaces},
  author={Ding, Yi and Li, Yong and Sun, Hao and Liu, Rui and Tong, Chengxuan and Liu, Chenyu and Zhou, Xinliang and Guan, Cuntai},
  journal={IEEE Journal of Biomedical and Health Informatics},
  year={2024},
  publisher={IEEE}
}

@article{singh2023trends,
  title={Trends in EEG signal feature extraction applications},
  author={Singh, Anupreet Kaur and Krishnan, Sridhar},
  journal={Frontiers in artificial intelligence},
  volume={5},
  pages={1072801},
  year={2023},
  publisher={Frontiers Media SA}
}

@article{huang2022m3cv,
  title={M3CV: A multi-subject, multi-session, and multi-task database for EEG-based biometrics challenge},
  author={Huang, Gan and Hu, Zhenxing and Chen, Weize and Zhang, Shaorong and Liang, Zhen and Li, Linling and Zhang, Li and Zhang, Zhiguo},
  journal={NeuroImage},
  volume={264},
  pages={119666},
  year={2022},
  publisher={Elsevier}
}

@article{nentwich2020functional,
  title={Functional connectivity of EEG is subject-specific, associated with phenotype, and different from fMRI},
  author={Nentwich, Maximilian and Ai, Lei and Madsen, Jens and Telesford, Qawi K. and Haufe, Stefan and Milham, Michael P. and Parra, Lucas C.},
  journal={NeuroImage},
  volume={218},
  pages={117001},
  year={2020},
  doi={10.1016/j.neuroimage.2020.117001}
}

@inproceedings{
reve,
title={{REVE}: A Foundation Model for {EEG} - Adapting to Any Setup with Large-Scale Pretraining on 25,000 Subjects},
author={Yassine El Ouahidi and Jonathan Lys and Philipp Th{\"o}lke and Nicolas Farrugia and Bastien Pasdeloup and Vincent Gripon and Karim Jerbi and Giulia Lioi},
booktitle={The Thirty-ninth Annual Conference on Neural Information Processing Systems},
year={2025},
url={https://openreview.net/forum?id=ZeFMtRBy4Z}
}

@article{alljoined,
  title={Alljoined-1.6 M: A Million-Trial EEG-Image Dataset for Evaluating Affordable Brain-Computer Interfaces},
  author={Xu, Jonathan and Nunes, Ugo Bruzadin and Jiang, Wangshu and Ryther, Samuel and Pringle, Jordan and Scotti, Paul S and Delorme, Arnaud and Kneeland, Reese},
  journal={arXiv preprint arXiv:2508.18571},
  year={2025}
}
\bibliographystyle{plainnat}
\medskip

\newpage
\appendix

\startcontents[appendix]

\section*{Appendix Contents}
\printcontents[appendix]{}{1}{\setcounter{tocdepth}{2}}
\clearpage

\section{Related Work}
\subsection{Supervised EEG Models}

With the advancement of deep learning, supervised neural networks have shown significant improvements in decoding EEG signals. \cite{cnn} proposed a CNN-based seizure detection model that directly takes raw EEG inputs in both time and frequency domains. To capture sequential dependencies in EEG signals, \cite{rnn} introduced ChronoNet, a GRU-based recurrent neural network with multi-scale 1D convolutions and densely connected layers. \cite{transformer} introduced EEGformer, a Transformer-based model that applies separate temporal, regional, and synchronous transformer modules. EEGConformer \citep{cnntransformer} integrates CNN-based local feature extraction with self-attention to model global temporal dependencies in EEG signals. Additionally, ACM-GNN \citep{gnn} proposed a graph neural network designed to capture inter-electrode topological relationships and individual-specific brain network modularity through dynamic clustering and hierarchical graph reasoning. These supervised models, although effective for specific tasks, rely heavily on labeled data and often struggle to generalize across subjects, recording conditions, and electrode configurations. Obtaining high-quality EEG annotations is particularly challenging due to the need for expert labeling, long-duration recordings, and ethical or privacy constraints, which further complicates efforts to improve generalization in EEG decoding.

\subsection{EEG Foundation Models}
Foundation models in NLP and CV have demonstrated strong capability in learning from large-scale unlabeled data and transferring knowledge to a variety of downstream tasks. Building on these successes, foundation model approaches have recently been extended to EEG signals. BIOT \citep{yang2023biot} proposed a generic biosignal transformer that tokenizes heterogeneous biosignals of varying lengths and formats into unified sequential structures. EEGPT \citep{wang2024eegpt} combines spatio-temporal representation alignment with masked reconstruction. LaBraM \citep{jiang2024large} pre-trains a Transformer through masked EEG token prediction using a vector-quantized tokenizer trained with Fourier spectrum reconstruction. NeuroLM \citep{jiang2025neurolm} further aligns EEG signals with natural language through a vector-quantized tokenizer and instruction tuning. CBraMod \citep{wang2025cbramod} introduces criss-cross attention with patch-wise masked reconstruction to model temporal and channel-wise dependencies, while REVE \citep{reve} improves adaptation to heterogeneous EEG setups by injecting electrode geometry through coordinate-based positional encoding.

Despite these advances, existing EEG foundation models primarily focus on handling heterogeneous signal formats, such as varying channel configurations, electrode montages, and signal lengths. However, EEG signals are acquired through scalp-mounted sensor hardware, and their representations are inevitably affected by acquisition-related characteristics, including low signal-to-noise ratio, subject- and session-dependent variability, and electrode-cortical spatial dependencies. Recent models partially address these issues: CBraMod models channel dependencies through criss-cross attention, and REVE incorporates absolute electrode geometry through coordinate-based positional encoding. Nevertheless, these approaches do not explicitly model spatial dependencies as adaptive interactions between electrodes and latent cortical groups, nor do they jointly address noise and variability as core acquisition-induced challenges. Therefore, building practical and generalizable EEG foundation models requires explicitly modeling acquisition-specific characteristics, including noise robustness, variability robustness, and adaptive electrode-cortical spatial dependency.

\subsection{Noise and Variability in EEG}

EEG signals are inherently contaminated by noise from both external and physiological sources. EEG electrodes detect weak cortical potentials from the scalp surface, making them susceptible to electrical interference, contact instability, and environmental artifacts, while eye movements and muscle activity further distort the signals and hinder accurate decoding. Although EEG noise degrades task performance, noise-robust deep learning approaches have shown notable gains in downstream EEG tasks \citep{denoising-dualpathway, denoising-attention}. Simply applying existing denoising or artifact-removal methods before a foundation model may not be sufficient. Such preprocessing methods are often designed under fixed assumptions about artifact types, frequency ranges, or signal statistics, and may require dataset- or device-specific tuning. Moreover, since foundation models are pre-trained on data processed with particular preprocessing procedures and input distributions, external denoising can introduce a distribution mismatch between pre-training and downstream inference, potentially altering task-relevant neural patterns rather than only removing nuisance noise. 

Beyond noise, EEG signals also exhibit substantial variability across and within individuals, stemming from differences in anatomical and functional brain connectivity, head shape, electrode placement, cognitive states, and environmental conditions. Such variability is difficult to observe directly from EEG signals and poses a significant challenge to model generalization \citep{variability}. These findings suggest that EEG foundation models should not rely solely on external preprocessing, but instead need to learn noise- and variability-robust representations during pre-training. Motivated by this, NERVE incorporates robustness into both the neural tokenizer and the foundation model by training the tokenizer to recover informative temporal–spectral structures from corrupted inputs and by pre-training the foundation model to generalize across heterogeneous EEG conditions.

\subsection{Electrode-Cortical Spatial Dependency}

EEG recordings inherently contain channel dependencies that arise from the acquisition process. Because EEG captures localized cortical activity through scalp electrodes, the electrode topology defines the spatial dependencies present in EEG signals. Thus, recognizing the spatial pattern in EEG signals contributes to the understanding of the physiological basis of brain states. To exploit the spatial structure, several studies have proposed topology-aware neural architectures. Graph-based attention models, including EEG-GMACN \citep{eeg-gmacn} and STGATE \citep{li2023stgate}, leverage adjacency matrices within the attention mechanism to enhance performance on BCI tasks.

However, existing EEG foundation models do not explicitly incorporate the topological and region-level structures induced by EEG acquisition. Some models apply self-attention to flattened EEG patches, enabling global interactions but treating all patch dependencies in a topology-agnostic manner \citep{yang2023biot, jiang2024large, jiang2025neurolm}. Others factorize attention along temporal and channel dimensions \citep{wang2025cbramod}, but still do not directly model the relationships between electrodes and their associated cortical regions. Consequently, spatial dependencies are learned mostly from data rather than being guided by the electrode layout and its relation to cortical organization, which provide stable and physiologically meaningful priors across subjects, sessions, and recording conditions. To address this limitation, we introduce ECR attention, which explicitly models soft electrode-cortical interactions within the attention mechanism and guides electrode dependencies through latent cortical groups. The ECR Transformer serves as the encoder of the NERVE foundation model, enabling it to capture acquisition-induced spatial dependencies while improving the expressiveness and interpretability of EEG representations.

\section{Details for Experimental Setup for Pre-training} 
\label{appendix:pre-training}
\subsection{Hyperparameter Settings}
\label{appendix:pre-training hyperparameters}
Hyperparameters for noise-robust neural tokenizer training and variability-robust NERVE pre-training are presented in Table \ref{tab:vq-hyperparams} and \ref{tab:NERVE-hyperparams}.

\begin{table}[t]
\centering
\caption{Hyperparameters for noise-robust neural tokenizer training.}
\label{tab:vq-hyperparams}
\begin{tabular}{ccc}
\toprule
& \textbf{Hyperparameters} & \textbf{Values} \\
\midrule
\multirow{5}{*}{\shortstack{Patch encoder\\(3-layer 1D CNN)}} 
    & Input channels & \{1,8,8\} \\
    & Output channels & \{8,8,8\} \\
    & Kernel size & \{15,3,3\} \\
    & Stride & \{8,1,1\} \\
    & Padding & \{7,1,1\} \\
\midrule
\multirow{7}{*}{\shortstack{Backbone}} 
& ECR Transformer encoder layers & 9 \\
& ECR Transformer decoder layers & 3 \\
& Hidden size & 200 \\
& MLP size & 800 \\
& Attention head number & 10 \\
& Number of position router groups & 6\\
& Codebook size & $8192 \times 64$ \\
\midrule
\multirow{11}{*}{\shortstack{Training}}
&Batch size & 1024 \\
&Peak learning rate & $5\text{e}^{-5}$ \\
&Minimal learning rate & $1\text{e}^{-5}$ \\
&Learning rate scheduler & Cosine\\
&Optimizer & AdamW \\
&Adam $\beta$ & (0.9, 0.999) \\
&Weight decay & $1\text{e}^{-4}$ \\
&Dropout & 0.1 \\
&Total epochs & 20 \\
&Warmup epochs & 2 \\
&Data stride & 200 \\
\midrule
Noise augmentation & Standard deviation & 0.05 \\
\bottomrule
\end{tabular}
\end{table}

\begin{table}[t]
\centering
\caption{Hyperparameters for variability-robust NERVE pre-training.}
\label{tab:NERVE-hyperparams}
\begin{tabular}{ccc}
\toprule
& \textbf{Hyperparameters} & \textbf{Values} \\
\midrule
\multirow{5}{*}{\shortstack{Patch encoder\\(3-layer 1D CNN)}} 
    & Input channels & \{1,8,8\} \\
    & Output channels & \{8,8,8\} \\
    & Kernel size & \{15,3,3\} \\
    & Stride & \{8,1,1\} \\
    & Padding & \{7,1,1\} \\
\midrule
\multirow{5}{*}{\shortstack{Backbone}} 
& ECR Transformer encoder layers & 12 \\
& Hidden size & 200 \\
& MLP size & 800 \\
& Attention head number & 10 \\
& Number of position router groups & 6\\
\midrule
\multirow{14}{*}{\shortstack{Training}}
&Batch size & 512 \\
&Peak learning rate & $3\text{e}^{-4}$ \\
&Minimal learning rate & $1\text{e}^{-5}$ \\
&Learning rate scheduler & Cosine\\
&Optimizer & AdamW \\
&Adam $\beta$ & (0.9, 0.999) \\
&Weight decay & $5\text{e}^{-2}$ \\
&Dropout & 0.1 \\
&Total epochs & 10 \\
&Warmup epochs & 1 \\
&Gradient clipping & 3 \\
&Data stride & 800 \\
&Masking ratio & 0.5 \\
&$\alpha$ & 0.1 \\
\bottomrule
\end{tabular}
\end{table}

\subsection{Pretraining Datasets Description} \label{appendix_a1}

\begin{table}[ht]
    \centering
    \caption{Overview of Pre-training datasets}
    \resizebox{\textwidth}{!}{
    \begin{tabular}{cccccccc}
        \toprule
        \textbf{Tasks} & \textbf{Datasets} & \textbf{\# Channels} & \textbf{\# Recordings} & \textbf{\# Subjects} & \textbf{Sampling Rate} & \textbf{Duration} & \textbf{Total Time} \\
        \midrule
        \multirow{1}{*}{Raw Data} & Resting State EEG Data & 64 & 127,174 & 22 & 256 Hz & 4 & 3 hr \\
        \midrule
        \multirow{3}{*}{Seizure Detection} & Neonate & 19 & 802,048 & 79 & 256 Hz & 3.91 ms & 57 hr \\
                                           & Siena   & 28 & 37,667,840 & 14 & 512 Hz & 1.95 ms & 141 hr \\
                                           & TUSZ    & 20 & 7,936 & 675 & 256 Hz & 3.91 ms & 1,474 hr \\
        \midrule
        Sleep Stage Detection & 2018 PhysioNet Challenge & 6 & 5,551,404 & 1,985 & 200 Hz & 1800 ms & 14,611 hr \\
        \midrule
        \multirow{4}{*}{Emotion Recognition} & SEED     & 62 & 226,266 & 15 & 1000 Hz & 1 ms & 42 hr \\
                                             & SEED-IV  & 62 & 34,309 & 15 & 200 Hz & 5 ms & 42 hr \\
                                             & DREAMER  & 14 & 26,510 & 23 & 128 Hz & 7.81 ms & 24 hr \\
                                             & Emobrain & 64 & 1,147,238 & 5 & 1024 Hz & 1 ms & 3 hr \\
        \midrule
        \multirow{4}{*}{Motor Imagery Classification} & BCI IV-2a & 22 & 669,259 & 9 & 250 Hz & 90 ms & 13 hr \\
                                                      & BCI IV-2b & 3 & 525,501 & 9 & 250 Hz & 480 ms & 26 hr \\
                                                      & BCI IV-1  & 59 & 2,111,625 & 7 & 1000 Hz & 90–480 ms & 14 hr \\
                                                      & SHU-MI    & 32 & 1,000 & 25 & 250 Hz & 4 ms & 799 hr \\
        \midrule
        \multirow{4}{*}{Event Type Classification} & Inria BCI Challenge & 56 & 193,660 & 16 & 600 Hz & 1.7 ms & 14 hr \\
                                                  & Target vs Non-target & 32 & 166,663 & 43 & 512 Hz & 2 ms & 4 hr \\
                                                  & MoBI & 60 & 135,009 & 8 & 100 Hz & 10 ms & 9 hr \\
                                                  & BCIC2020-3 & 64 & 795 & 15 & 256 Hz & 3.91 ms & 272 hr \\
        \midrule
        \multirow{2}{*}{Vigilance Prediction} & SPIS Resting State & 64 & 38,401 & 10 & 256 Hz & 4 ms & 1 hr \\
                                              & FatigueSet         & 4 & 8,233 & 12 & 256 Hz & 3.91 ms & 11 hr \\
        \midrule
        \multirow{6}{*}{Workload Classification} & Stew        & 14 & 19,200 & 48 & 128 Hz & 7.81 ms & 4 hr \\
                                                & Raw EEG Data     & 64 & 413,568 & - & 256 Hz & 4 ms & 34 hr \\
                                                & Mental Arithmetic & 19 & 651,000 & 36 & 500 Hz & 2 ms & 2 hr \\
                                                & Berlin (dsr) & 28 & 432 & 26 & 200 Hz & 5 ms & 5 hr \\
                                                & Berlin (nback) & 28 & 432 & 26 & 200 Hz & 5 ms & 8 hr \\
                                                & Berlin (wg)   & 28 & 6,099 & 26 & 200 Hz & 5 ms & 13 hr \\
        \midrule
        Mental Disorder Diagnosis & Mumtaz2016 & 19 & 104,664 & 64 & 256 Hz & 3.91 ms & 10 hr \\
        \midrule
        GaL Recognition & Grasp and Lift EEG Challenge & 32 & 176,083 & 12 & 500 Hz & 2 ms & 9 hr \\
        \bottomrule
    \end{tabular}
    }
    \label{tab:pretraining_datasets_statistics}
\end{table}

\begin{itemize}
    \item \textbf{Resting State EEG Data \citep{trujillo2017effect}}: Resting State EEG Data dataset consists of EEG recordings collected at Texas State University from 22 healthy adult participants during an 8-minute resting-state protocol. Participants alternated between 1-minute blocks of eyes-open and eyes-closed conditions in a darkened room while seated comfortably. EEG was recorded using 64 channels, and the data were analyzed to examine how different reference electrode schemes affect measures of signal complexity and integration (used channels: 64).
    \item \textbf{Neonate \citep{stevenson2019dataset}}: Neonate dataset consists of EEG recordings collected from 79 neonates in the Neonatal Intensive Care Unit (NICU) under clinical suspicion of seizures. Each subject contributed one continuous EEG session, recorded using the standard 10–20 system with 19 channels. All data were annotated on a 1-second basis by three independent experts who visually inspected seizure activity (used channels: 19).
    \item \textbf{Siena \citep{detti2020siena}}: Siena dataset consists of scalp EEG recordings with 28 channels designed for seizure detection, collected at the University of Siena from 14 epilepsy patients. Each subject contributed between 1 to 5 EEG recording sessions conducted under identical experimental conditions while patients were lying in bed, either awake or asleep. Annotations for seizure intervals were provided by clinical experts (used channels: 28). 
    \item \textbf{TUSZ \citep{shah2018temple}}: TUSZ dataset consists of 1,643 EEG sessions collected from 675 patients with 20 channels as a subset of the Temple University Hospital (TUH) EEG Corpus. Developed by the Neural Engineering Data Consortium (NEDC), this dataset was created for seizure detection research. Of these sessions, 528 contain annotated seizure events, while the rest include only normal background activity, making it suitable for both training and false alarm evaluation (used channels: 20).
    
    \item \textbf{2018 PhysioNet Challenge \citep{ghassemi2018you}}: 2018 PhysioNet Challenge dataset comprises polysomnographic recordings collected from 1,985 subjects at the Massachusetts General Hospital (MGH) Sleep Laboratory for the purpose of sleep disorder diagnosis. The dataset includes multiple physiological signals such as EEG, EOG, and EMG. In this study, we exclusively utilize the EEG modality, which consists of 6 channels. Sleep stages were annotated every 30 seconds according to the AASM standard, covering wakefulness, stages 1–3, REM, and undefined states. Arousals and other sleep-related events were manually annotated by certified technicians (used channels: 6).

    \item \textbf{SEED \citep{zheng2015investigating}}: SEED dataset consist of EEG and eye movement recordings collected from 15 subjects at the BCMI Lab of Shanghai Jiao Tong University. EEG was recorded using 62 channels at 1000 Hz while participants watched movie clips designed to elicit positive, negative, and neutral emotions. Each subject completed three sessions, and each session contained 15 trials (used channels: 62).
    \item \textbf{SEED-IV \citep{zheng2018emotionmeter}}: SEED-IV dataset consists of EEG and eye movement recordings collected from 15 subjects at the BCMI Lab of Shanghai Jiao Tong University. 
    EEG was recorded using 62 channels at 200 Hz while participants watched movie clips designed to elicit happiness, sadness, fear, and neutral emotions. Each subject completed three sessions on separate days, and each session consisted of 24 trials (used channels: 62).
    \item \textbf{DREAMER \citep{katsigiannis2017dreamer}}: DREAMER dataset comprises EEG recordings collected from 23 subjects in a controlled laboratory setting at the University of the West of Scotland.
    EEG was recorded using 14 channels at 128 Hz while participants watched 18 emotion-eliciting video clips. After each clip, participants provided self-ratings of valence, arousal, and dominance. Each subject completed one session (used channels: 14).
    \item \textbf{Emobrain \citep{savran12006emotiondetection}}: Emobrain dataset consists of multimodal recordings collected during eNTERFACE’06 Workshop from 5 subjects. It includes EEG recorded with 64 channels at 1024 Hz, fNIRS, facial video, and peripheral physiological signals such as GSR, respiration, and blood pressure. Participants viewed IAPS images across three sessions, each consisting of 30 blocks for a total of 90 blocks and 450 images. Emotional stimuli were categorized into calm, positive-exciting, and negative-exciting conditions, and participants provided self-assessments of valence and arousal after each block (used channels: 64).

    \item \textbf{BCI IV-2a \citep{brunner2008bci}}: BCI IV-2a dataset was collected at Graz University of Technology from 9 subjects using 22 EEG channels. Subjects perform four motor imagery tasks: imagining movements of the left hand, right hand, both feet, and tongue. Each subject completed two sessions on different days, with each session consisting of six runs. Each run contained 48 trials, 12 per class, yielding a total of 288 trials per session (used channels: 22).
    \item \textbf{BCI IV-2b \citep{leeb2008bci}}: BCI IV-2b dataset contains EEG recordings with 3 channels collected at Graz University of Technology from 9 subjects performing motor imagery tasks involving the left and right hands. Each subject participated in five sessions: two screening sessions without feedback and three online feedback sessions. The sessions consisted of multiple runs guided by visual cues (arrows) and auditory signals to direct motor imagery (used channels: 3).
    \item \textbf{BCI IV-1 \citep{blankertz2007non}}: BCI IV-1 dataset comprises EEG recordings from 7 healthy subjects performing two types of motor imagery tasks: imagining movements of the left or right hand and feet, along with periods of intentional rest (no cue). Continuous EEG was recorded with 59 channels (0.05–200 Hz band, 1000 Hz sampling rate). The experiment included two calibration runs and four evaluation runs, designed for asynchronous BCI classification tasks (used channels: 59).
    \item \textbf{SHU-MI \citep{ma2022shu}}: SHU-MI dataset comprises 32-channel EEG signals  collected from 25 participants performing left- and right-hand motor imagery tasks over five days. It was designed to investigate cross-session variability and supports within-session classification, cross-session classification, and cross-session adaptation (CSA) experiments (used channels: 32). 
    \item \textbf{Inria BCI Challenge \citep{margaux2012objective}}: Inria BCI Challenge dataset contains 56-channel EEG recordings from 26 healthy participants engaged in a P300-speller task, where subjects spelled words based on visually flashed stimuli. The experiment included both fast (4 flashes) and slow (8 flashes) flashing conditions. The main objective was to predict error occurrence using only post-feedback EEG signals. 
    Each participant completed five copy-spelling sessions (used channels: 56).
    \item \textbf{Target Versus Non Target \citep{korczowski2019brain}}: Target Versus Non Target dataset was collected using 32 channels in 2015 at GIPSA-lab from 43 participants playing the P300-based BCI game, Brain Invaders. Stimuli consisted of 36 symbols, including one target and 35 non-targets. Three flash duration conditions were used: 50 ms, 80 ms, and 110 ms. EEG signals were recorded while participants interacted with the game under these varying stimulus timings (used channels: 32).
    \item \textbf{MoBI \citep{he2018mobile}}: MoBI dataset consists of EEG recordings collected from 8 healthy participants walking on a treadmill. Subjects completed repeated sessions under three conditions: standing still, walking, and walking with closed-loop BCI control. Synchronized data include EEG, EOG, and joint angles (hip, knee, ankle). The dataset supports research on neural activity during movement, BCI-mediated motor control, and decoder optimization. In this study, we exclusively utilize the EEG modality, which consists of 60 channels (used channels: 60).
    \item \textbf{BCI2020-3 \citep{jeong2022international}}: BCI2020-3 dataset contains EEG recordings from 15 participants for multi-class imagined speech classification, and is publicly available via the Open Science Framework. The participants imagined uttering five commonly used words or phrases (‘hello’, ‘help me’, ‘stop’, ‘thank you’, ‘yes’) across 70 trials per class, with 60 used for training and 10 for validation, totaling 350 trials. Each trial consisted of a 0.8–1.2 second fixation cue followed by a 2 second imagination period, repeated four times, and concluded with a 3 second rest. EEG was recorded with a 64-channel BrainAmp system under the international 10–20 layout, with electrode impendance maintained below 15 k$\Omega$ (used channels: 64).

    \item \textbf{SPIS Resting State Dataset \citep{torkamani2020prediction}}: SPIS dataset is a resting-state EEG dataset recorded from 10 healthy adult participants at Sabanci University. It includes simultaneous EEG and forehead EOG signals collected while participants performed the Sustained Attention to Response Task (SART), a repetitive stimulus–response paradigm requiring continuous attention. In this study, we exclusively utilize the EEG modality, which consists of 64 channels. Each session lasted over 100 minutes and consisted of 12 blocks with more than 2,700 stimuli in total. Prior to the task, participants completed a mental arithmetic task to normalize attention levels, followed by 2.5 minutes of eyes-open and 2.5 minutes of eyes-closed baseline EEG recordings (used channels: 64).
    \item \textbf{Fatigueset \citep{kalanadhabhatta2021fatigueset}}: FatigueSet dataset is a multimodal dataset collected by the University of Massachusetts Amherst and Nokia Bell Labs to study the interaction between mental fatigue, physical exertion, and physiological responses. EEG was recorded from 12 participants using 4 channels across three sessions involving different levels of physical activity (low, moderate, high) and cognitive tasks. Each session consisted of rest, physical activity, and cognitive phases, during which subjective fatigue ratings and task performance were used to quantify fatigue levels (used channels: 4).
    \item \textbf{Stew \citep{lim2018stew}}: Stew dataset includes EEG recordings with 14 channels from 48 healthy adult male participants performing a multitasking paradigm designed to induce varying levels of mental workload. The experiment consisted of a 3-minute resting state phase and an 18-minute multitasking session, with 2.5 minutes of EEG data from each condition used for analysis. EEG was recorded using a Emotiv EPOC wireless headset. After the task, participants reported subjective workload scores on a 9-point scale to categorize workload levels (used channels: 14).
    \item \textbf{Raw EEG Data \citep{T8/HAYF5H_2021}}: Raw EEG Data dataset contains 64-channel EEG recordings collected at Texas State University and is publicly available via the Texas Data Repository. Subjects performed two categorization tasks: an information-integration task and a multidimensional rule-based task. The dataset is used for the analysis of brain activity during categorization and the understanding of cognitive processing mechanisms (used channels: 64).

    \item \textbf{Mental Arithmetic \citep{zyma2019electroencephalograms}}: Mental Arithmetic dataset was collected by Igor Sikorsky Kyiv Polytechnic Institute. It includes 19-channel EEG recorded at 500 Hz from 36 subjects. Participants performed repeated subtraction tasks, subtracting two-digit numbers from four-digit numbers, and EEG was recorded for 60 seconds during rest and 60 seconds during task states for each participant (used channels: 19).
    \item \textbf{Berlin\_dsr \citep{shin2018simultaneous}}: Berlin\_dsr dataset was collected at Technische Universität Berlin. It includes 28-channel EEG recorded at 200 Hz from 26 subjects performing discrimination and selection response tasks. Participants responded to O or X stimuli displayed on screen by pressing buttons. Each session was repeated three times, and a total of 180 trials were performed (used channels: 26).
    \item \textbf{Berlin\_nback \citep{shin2018simultaneous}}: Berlin\_nback dataset was collected at Technische Universität Berlin. It includes 28-channel EEG recorded at 200 Hz from 26 subjects performing n-back tasks to measure working memory load. Participants completed 0-back, 2-back, and 3-back conditions, with each condition repeated across three sessions (used channels: 26).
    \item \textbf{Berlin\_wg \citep{shin2018simultaneous}}: Berlin\_wg dataset was collected at Technische Universität Berlin. It includes 28-channel EEG recorded at 200 Hz from 26 subjects performing word generation tasks. Participants were asked to generate as many words as possible starting with given letters, alternating with baseline conditions. Each session included 10 word generation and 10 baseline blocks, for a total of 60 trials (used channels: 26).
    \item \textbf{Mumtaz2016 \citep{mumtaz2016mdd}}: Mumtaz2016 dataset was collected at Universiti Teknologi PETRONAS to study treatment response in patients with major depressive disorder. It includes EEG recorded using 19 channels at 256 Hz from 34 patients and 30 healthy controls. EEG was recorded for five minutes each in eyes-open and eyes-closed resting-state conditions. Some sessions also included visual oddball tasks to collect P300 ERP data. (used channels: 19).

    \item \textbf{Grasp and Lift Challenge \citep{luciw2014multi}}: Grasp and Lift Challenge dataset includes EEG, EMG, kinematic, and force data from 12 participants performing object grasping and lifting tasks. Recordings comprise 32-channel EEG, 5-channel EMG, 3D hand and object positions, and measurements of grip force and torque. Across 3,936 trials, object weight and friction conditions varied randomly. Each trial includes annotations for 16 event timings and 18 behavioral markers, supporting research in sensorimotor decoding and action prediction (used channels: 32).

\end{itemize}

\section{Details of Experimental Setup for Downstream BCI Tasks} 
\subsection{Hyperparameter Settings for NERVE Fine-tuning}
We load the pre-trained weights of NERVE encoder and attach the task-specific head which is composed of multi-layer perceptrons. NERVE is finetuned to downstream datasets using binary cross-entropy loss for binary classification, cross-entropy loss for multi-class classification, and mean squared error loss for regression. We use a single NVIDIA A100-80G GPU for fine-tuning. Detailed hyperparameters for NERVE fine-tuning are presented in Table \ref{tab:finetuning-hyperparams}.

\begin{table}[h]
\centering
\caption{Hyperparameters for NERVE fine-tuning.}
\label{tab:finetuning-hyperparams}
 
\begin{tabular}{cc}
\toprule
\textbf{Hyperparameters} & \textbf{Values} \\
\midrule
Epochs & 20 \\
Batch size & 128 / 256 \\
Dropout & 0.1 \\
Optimizer & AdamW \\
Adam $\beta$ & (0.9, 0.999) \\
Peak learning rate & $1\text{e}^{-4}$ \\
Minimal learning rate & $1\textbf{e}^{-5}$ \\
Weight decay & $1\text{e}^{-4}$ \\
Learning rate scheduler & Cosine \\
Warmup epochs & 2 \\
Label smoothing (multi-class) & 0.1 \\

\bottomrule
\end{tabular}

\end{table}

\subsection{Fine-tuning Datasets Description} \label{appendix_a2}
\begin{itemize}
    \item \textbf{TUSL \citep{von2017electroencephalographic}}: TUSL dataset is a subset of the Temple University Hospital (TUH) EEG Corpus, developed by the Neural Engineering Data Consortium (NEDC) at Temple University. It was specifically designed to support machine learning research for differentiating seizure and slowing events in EEG recordings. The dataset includes 75 EEG sessions with 23 channels from 38 patients, with 10-second segment-based annotations for seizure, slowing, and complex background activity (used channels: 20).
    \item \textbf{SEED-V \citep{liu2021comparing}}: SEED-V dataset consists of EEG and eye movement recordings collected from 16 subjects at the BCMI Lab of Shanghai Jiao Tong University. EEG was recorded using 62 channels at 1000 Hz while participants watched video clips designed to elicit five emotions: happiness, sadness, fear, disgust, and neutral. Each subject completed three sessions, and each session consisted of 15 trials (used channels: 62).
    \item \textbf{DEAP \citep{koelstra2011deap}}: DEAP dataset was collected at the University of Twente and at Queen Mary University. It includes EEG recorded using 32 channels at 512 Hz and peripheral physiological signals from 32 participants watching 40 one-minute music videos. After each video, participants rated their emotional responses in terms of valence, arousal, dominance, and like/dislike. (used channels: 32)
    \item \textbf{HCI-Tagging Emotion \citep{soleymani2011multimodal}}: HCI-Tagging Emotion dataset was collected at the Idiap Research Institute. EEG was recorded using 32 channels at 256 Hz along with ECG, GSR, respiration, skin temperature, eye tracking, and facial videos from 27 subjects. During the experiment, participants watched 20 emotional video clips and annotated with high-arousal and low-arousal labels (used channels: 32).
    \item \textbf{High Gamma \citep{schirrmeister2017deep}}: High Gamma dataset contains EEG recordings from 14 healthy participants performing hand and foot movement tasks, as well as rest, using a 73-channel setup. Each participant completed 13 runs consisting of 4-second trials across four classes: left hand, right hand, both feet, and rest. Visual cues in the form of arrows guided the tasks, and recordings were conducted using the BCI2000 system to capture high gamma activity (used channels: 73).
    \item \textbf{TUEV \citep{harati2015improved}}: TUEV dataset was collected using 23 channels at Temple University Hospital by the Neural Engineering Data Consortium (NEDC), this dataset is a subset of the TUH EEG Corpus and includes EEG sessions labeled with a diverse range of events. These include spike and/or sharp wave discharges (SPSW), periodic lateralized epileptiform discharges (PLED), generalized periodic epileptiform discharges (GPED), eye movements (EYEM), artifacts (ARTF), and background activity (BCKG). The dataset was designed to support event-based EEG classification, noise detection, and clinical signal analysis using machine learning techniques (used channels: 23).
    \item \textbf{BCI-NER Challenge \citep{mattout2014bci}}: BCI-NER Challenge dataset was released as part of the IEEE Neural Engineering Conference (NER2015) BCI Challenge. EEG was recorded using 56 channels at 200 Hz from 26 participants performing copy-spelling tasks under fast and slow flashing conditions to detect error-related potentials (ErrP) (used channels: 55).
    \item \textbf{SEED-VIG \citep{zheng2017multimodal}}: SEED-VIG dataset consists of EEG recordings collected from 23 participants at the BCMI Lab of Shanghai Jiao Tong University using a virtual driving system. EEG was recorded using 17 channels at 200 Hz from participants driving in a simulated driving environment. Vigilance levels were annotated using the PERCLOS metric measured with SMI eye-tracking glasses (used channels: 17).
    \item \textbf{Alljoined-1.6M \citep{alljoined}}: Alljoined-1.6M dataset is a large-scale EEG visual perception dataset collected as part of the THINGS initiative to evaluate semantic decoding and EEG-to-image reconstruction using affordable consumer-grade EEG hardware. EEG was recorded from 20 participants across four sessions using a 32-channel Emotiv Flex 2 system at 256 Hz while participants viewed images from the THINGS database in a rapid serial visual presentation paradigm. The full dataset contains over 1.6 million visual stimulus trials across 16,740 unique images. For semantic decoding, trials are grouped into seven broad meta-categories: animals, foods/plants, vehicles, tools, furniture/household items, body parts/clothing, and toys/games/musical instruments. In our experiments, we used the EEG signals and semantic meta-category labels for the semantic decoding task, rather than the full EEG-to-image reconstruction setting. In addition, we sampled one session per participant to construct the evaluation subset while preserving the overall dataset-level distribution. Notably, this dataset exhibits severe class imbalance, with foods/plants, tools, and furniture/household items accounting for the largest number of samples. Therefore, we further retained samples from these three classes and formulated the task as a 3-class classification problem (used channels: 32).
\end{itemize}
    
\subsection{Data Preprocessing and Splitting Strategies} \label{appendix_dataprep_and_split_method}

\paragraph{Preprocessing.} 
Channel selection was designed to maximize spatial resolution and enhance robustness to noise by including as many electrodes as possible. Prior studies have shown that multi-channel configurations are more resilient when some electrodes are corrupted or subject to shifts, thereby providing improved stability under noisy recording conditions \citep{kim2021influence, temko2011instantaneous}. Moreover, empirical evidence consistently indicates that models trained with a larger number of channels outperform those restricted to fewer electrodes \citep{kim2021influence, tong2023learnable, shan2012eeg, temko2011instantaneous}. Following this evidence, we adopt a comprehensive strategy and include most electrodes available in the pretraining data to achieve broad channel coverage, resulting in a 128-channel configuration.
Subsequently, in the presence of missing values, we replace them with zeros, allowing the model to treat such regions as non-signal or to leverage them as an explicit missing-value mask \citep{kostas2021bendr}.
For filtering, we applied a band-pass filter of 0.3 and 75 Hz, following \cite{wang2025cbramod}. The lower cutoff removes slow drifts caused by electrode movement or perspiration, while the upper cutoff suppresses high-frequency muscle and equipment noise, retaining the physiologically relevant EEG spectrum. We adopted a notch filtering of 50 Hz to eliminate power-line interference \citep{jiang2024large, ding2024eeg}.
The signals were resampled to 200 Hz to reduce computational cost while retaining physiologically relevant frequency components \citep{singh2023trends, huang2022m3cv}.
Finally, we adopted z-score normalization to mitigate inter- and intra-subject variability \citep{cui2024neuro, apicella2023effects, xiao2025brainomni}.

\paragraph{Splitting.}
To ensure comparability with prior work, we adopted a subject-wise split with a ratio of 0.8, 0.1, and 0.1 for training, validation, and test sets, respectively. For SEED-V, we applied a trial-based split of 5 trials per subject \citep{jiang2024large, wang2025cbramod}. For datasets that already provide an official split, we directly followed the provided configuration. Specifically, for Alljoined-1.6M, the official split corresponds to a 15:4 split per subject between the training and test sets. In cases where the dataset only offered training and test sets without a validation set, we further divided the training set into training and validation subsets using a ratio of 0.8 and 0.2.

\begin{table}[h!]
    \centering
    \small
    \caption{Downstream datasets splitting method.}
    \begin{tabular}{lcccc}
        \toprule
        \textbf{Datasets} & \textbf{\# Subjects} & \textbf{Train} & \textbf{Validation} & \textbf{Test} \\
        \midrule
    TUSL & 38 & 1-30 & 31-34 & 35-38 \\
    SEED-V & 16 & \multicolumn{3}{c}{5 trials per subject} \\
    DEAP & 32 & 1-25 & 26-29 & 30-32 \\
    HCI-Tagging Emotion & 27 & 1-22 & 23-24 & 25-27 \\
    High-Gamma & 14 & 1-11 & 12 & 13-14 \\
    TUEV & 38 & official split & - & official split \\
    BCI-NER Challenge & 26 & official split & - & official split \\
    SEED-VIG & 23 & 1-15 & 16-19 & 20-23 \\
    Alljoined-1.6M & 20 & official split & - & official split

    \\
    \hline
    \end{tabular}
    \label{table_evaluation_datasets_split}
\end{table}


\subsection{Baselines}
We introduce the baselines for performance evaluation, which consist of non-foundation model and foundation model baselines.

\paragraph{Non-foundation Model Baselines:}

\begin{itemize}
    \item \textbf{EEGNet} \citep{eegnet} employs a lightweight convolutional architecture that leverages depthwise and separable convolutions to efficiently model EEG signals.
    \item \textbf{EEGConformer} \citep{eegconformer} integrates convolutional layers for capturing localized temporal patterns and self-attention modules to model long-range temporal dependencies within EEG data.
    \item \textbf{ContraWR} \citep{contrawr} processes biosignals by converting them into multi-channel spectrograms, which are then analyzed using a ResNet-based 2D CNN to extract discriminative features.
    \item \textbf{CNN-Transformer} \citep{cnntransformer} combines convolutional operations to extract local representations with transformer blocks to capture global contextual relationships.
    \item \textbf{FFCL} \citep{ffcl} employs a parallel architecture where convolutional layers extract spatial features and LSTM modules model temporal dynamics. 
    \item \textbf{ST-Transformer} \citep{sttransformer} utilizes a transformer-based design that simultaneously learns spatial and temporal dependencies within EEG signals through attention mechanisms.
\end{itemize}

\paragraph{Foundation Model Baselines:}

\begin{itemize}
    \item \textbf{BIOT} \citep{yang2023biot} introduces a unified Transformer-based architecture for diverse biosignals with mismatched channels and variable lengths that tokenizes different biosignals into unified sentence structure. Since BIOT supports up to 18 predefined channel embeddings, we omit channel embeddings when processing EEG signals with more than 18 channels or unmatched channel configurations.
    \item \textbf{LaBraM} \citep{jiang2024large} is a large EEG foundation model, which learns EEG representations by predicting discrete EEG codes of neural tokenizer from masked EEG signal.
    \item \textbf{CBraMod} \citep{wang2025cbramod} is a foundation model for EEG that captures diverse spatial dependencies using assymmetric positional encoding and a criss-cross attention mechanism within a transformer architecture.
    \item  \textbf{NeuroLM} \citep{jiang2025neurolm} is a multi-task foundation model that combines text-aligned EEG tokenizer and large language model. NeuroLM can perform diverse EEG tasks within a single model through instruction tuning.
    \item \textbf{REVE} \citep{reve} is an EEG foundation model designed to generalize across heterogeneous recording setups. It introduces 4D positional embeddings to handle arbitrary signal lengths and electrode configurations, and is pre-trained with a masked autoencoding objective on large-scale EEG data from diverse datasets and subjects.
\end{itemize}

\begin{table}[t]
    \centering
    \tiny
    \caption{The evaluation results on HCI-Tagging Emotion and SEED-V}
    \begin{tabular}{lcccccc} 
        \toprule
        &\multicolumn{3}{c}{\textbf{HCI-Tagging Emotion, 2-class}}&\multicolumn{3}{c}{\textbf{SEED-V, 5-class}}\\
        \cmidrule(lr){2-4}\cmidrule(lr){5-7}
        \textbf{Methods}&\textbf{Balanced Accuracy}&\textbf{AUC-PR}&\textbf{AUROC}&\textbf{Balanced Accuracy}&\textbf{Cohen's Kappa}&\textbf{Weighted F1}\\
        \midrule
        EEGNet&0.5518 $\pm$ 0.0052 &0.4065 $\pm$ 0.0299 &0.5746 $\pm$ 0.0140 &0.3046 $\pm$ 0.0083 &0.1282 $\pm$ 0.0096 &0.3064 $\pm$ 0.0079 \\
        EEGConformer&0.5289 $\pm$ 0.0489 &0.4566 $\pm$ 0.0293 &0.5567 $\pm$ 0.0348 &0.3370 $\pm$ 0.0098 &0.1758 $\pm$ 0.0136 &0.3481 $\pm$ 0.0105 \\
        ContraWR&0.5793 $\pm$ 0.0343 &0.4999 $\pm$ 0.0701 &0.6282 $\pm$ 0.0553 &0.3685 $\pm$ 0.0121 &0.2115 $\pm$ 0.0178 &0.3723 $\pm$ 0.0179 \\
        CNN-Transformer&0.5808 $\pm$ 0.0133 &0.4714 $\pm$ 0.0374 &0.5940 $\pm$ 0.0240 &0.3491 $\pm$ 0.0351 &0.1912 $\pm$ 0.0417 &0.3538 $\pm$ 0.0412 \\
        FFCL&0.5782 $\pm$ 0.0480 &\textbf{0.5200} $\pm$ 0.0616 &0.6099 $\pm$ 0.0542 &0.3731 $\pm$ 0.0137 &0.2185 $\pm$ 0.0180 &0.3771 $\pm$ 0.0190 \\
        ST-Transformer&0.5050 $\pm$ 0.0111 &0.3482 $\pm$ 0.0184 &0.4981 $\pm$ 0.0173 &0.2994 $\pm$ 0.0237 &0.1205 $\pm$ 0.0307 &0.2886 $\pm$ 0.0362 \\
        \midrule
        BIOT&0.5667 $\pm$ 0.0253 &0.4455 $\pm$ 0.0310 &0.6130 $\pm$ 0.0244 &0.3201 $\pm$ 0.0073 &0.1541 $\pm$ 0.0093 &0.3283 $\pm$ 0.0073 \\
        LaBraM &\underline{0.5813} $\pm$ 0.0185 &0.4299 $\pm$ 0.0230 &0.6202 $\pm$ 0.0231 &\textbf{0.4009} $\pm$ 0.0087 &\textbf{0.2518} $\pm$ 0.0094 &\textbf{0.4055} $\pm$ 0.0071 \\
        CBraMod&0.5675 $\pm$ 0.0403 &0.4802 $\pm$ 0.0530 &\underline{0.6325} $\pm$ 0.0601 &0.3642 $\pm$ 0.0054 &0.2123 $\pm$ 0.0066 &0.3756 $\pm$ 0.0052 \\
        NeuroLM&0.5000 $\pm$ 0.0000 &0.3549 $\pm$ 0.0000 &0.5000 $\pm$ 0.0000 &0.3494 $\pm$ 0.0031 &0.1915 $\pm$ 0.0039 &0.3579 $\pm$ 0.0043 \\
        REVE&0.5552 $\pm$ 0.0257 &0.4205 $\pm$ 0.0716 &0.5738 $\pm$ 0.0483 &- &- &- \\
        \midrule
        NERVE&\textbf{0.5943} $\pm$ 0.0177 &\underline{0.5103} $\pm$ 0.0381 &\textbf{0.6691} $\pm$ 0.0238 &\underline{0.3788} $\pm$ 0.0031 &\underline{0.2305} $\pm$ 0.0034 &\underline{0.3908} $\pm$ 0.0028 \\
        \bottomrule
    \end{tabular}
    \label{tab:hci and seedv}
\end{table}

\begin{table}[t]
    \centering
    \tiny
    \caption{The evaluation results on TUEV and SEED-VIG}
    \begin{tabular}{lcccccc} 
        \toprule
        &\multicolumn{3}{c}{\textbf{TUEV, 6-class}}&\multicolumn{3}{c}{\textbf{SEED-VIG, regression}}\\
        \cmidrule(lr){2-4}\cmidrule(lr){5-7}
        \textbf{Methods}&\textbf{Balanced Accuracy}&\textbf{Cohen's Kappa}&\textbf{Weighted F1}&\textbf{Pearson's Correlation}&\textbf{R2 Score} & \textbf{RMSE$\downarrow$}\\
        \midrule
        EEGNet  &0.4534 $\pm$ 0.0135 &0.3315 $\pm$ 0.0367 &0.6492 $\pm$ 0.0217 &0.2397 $\pm$ 0.0633 &-0.2193 $\pm$ 0.1778 &0.3440 $\pm$ 0.0253 \\
        EEGConformer  &0.3607 $\pm$ 0.0168 &0.2678 $\pm$ 0.0449 &0.6347 $\pm$ 0.0228 &0.3001 $\pm$ 0.1186 &-0.3539 $\pm$ 0.1765 &0.3627 $\pm$ 0.0236 \\
        ContraWR  &0.4178 $\pm$ 0.0412 &0.3814 $\pm$ 0.0856 &0.6859 $\pm$ 0.0419 &0.4291 $\pm$ 0.1471 &0.1156 $\pm$ 0.1181 &0.2931 $\pm$ 0.0197 \\
        CNN-Transformer&0.3670 $\pm$ 0.0138 &0.3150 $\pm$ 0.0383 &0.6535 $\pm$ 0.0212 &0.1805 $\pm$ 0.1399 &-0.0803 $\pm$ 0.0656 &0.3245 $\pm$ 0.0098 \\
        FFCL &0.4012 $\pm$ 0.0247 &0.3255 $\pm$ 0.0263 &0.6555 $\pm$ 0.0138 &0.3836 $\pm$ 0.0954 &0.1228 $\pm$ 0.0832 &0.2923 $\pm$ 0.0136 \\
        ST-Transformer  &0.4432 $\pm$ 0.0295 &0.4356 $\pm$ 0.0313 &0.7130 $\pm$ 0.0156 &0.0761 $\pm$ 0.1890 &-0.3170 $\pm$ 0.3244 &0.3560 $\pm$ 0.0422 \\
        \midrule
        BIOT&0.4792 $\pm$ 0.0130 &0.4529 $\pm$ 0.0214 &0.7195 $\pm$ 0.0111 &0.4195 $\pm$ 0.0324 &-0.2334 $\pm$ 0.1261 &0.3465 $\pm$ 0.0176 \\
        LaBraM &\underline{0.5519} $\pm$ 0.0206 &\underline{0.5311} $\pm$ 0.0295 &\underline{0.7605} $\pm$ 0.0144 &\textbf{0.5498} $\pm$ 0.0099 &\underline{0.1515} $\pm$ 0.0289 &\underline{0.2875} $\pm$ 0.0048 \\
        CBraMod &0.5098 $\pm$ 0.0130 &0.4208 $\pm$ 0.0233 &0.7013 $\pm$ 0.0134 &\underline{0.5089} $\pm$ 0.0335 &0.0113 $\pm$ 0.1657 &0.3096 $\pm$ 0.0260 \\
        NeuroLM &0.4653 $\pm$ 0.0091 &0.3940 $\pm$ 0.0179 &0.6867 $\pm$ 0.0116 &- &- &-  \\
        REVE &0.5337 $\pm$ 0.0175 &\textbf{0.5742} $\pm$ 0.0216 &\textbf{0.7857} $\pm$ 0.0114 &0.4681 $\pm$ 0.0518 &0.1474 $\pm$ 0.0652 &0.2883 $\pm$ 0.0111 \\
        \midrule
        NERVE & \textbf{0.5595} $\pm$ 0.0106 &0.4810 $\pm$ 0.0146 &0.7249 $\pm$ 0.0095 &0.4158 $\pm$ 0.0177 &\textbf{0.1591} $\pm$ 0.0142 &\textbf{0.2865} $\pm$ 0.0024 \\
        \bottomrule
    \end{tabular}
    \label{tab:tuev and seedvig}
\end{table}

\section{More Experimental Results on Other Datasets}
\label{more experimental results}
In this section, we provide experimental results on four datasets omitted from the main text due to space constraints. Table \ref{tab:hci and seedv} presents the performance on HCI-Tagging Emotion and SEED-V for emotion recognition. On HCI-Tagging Emotion, NERVE outperforms all foundation model baselines, although non-foundation models such as FFCL and ContraWR exhibit competitive performance on this dataset. NERVE shows the second best performance on SEED-V, following LaBraM, while outperforming all non-foundation model baselines. Table \ref{tab:tuev and seedvig} presents the evaluation results on TUEV and SEED-VIG, corresponding to event type classification and vigilance prediction tasks, respectively. As SEED-VIG is a regression task, NeuroLM is not evaluated because its instruction tuning framework does not support regression tasks. On TUEV, NERVE achieves the highest accuracy and ranks second in Cohen’s Kappa and weighted F1, following LaBraM, while outperforming all non-foundation model baselines. On SEED-VIG, NERVE exhibited strong performance in terms of R2 score and RMSE, while showing a relatively lower correlation compared to other models.

\section{Visualization of Noise-robust Neural Tokenizer Training}

\begin{figure}[h]
    \centering
    \includegraphics[width=\textwidth]{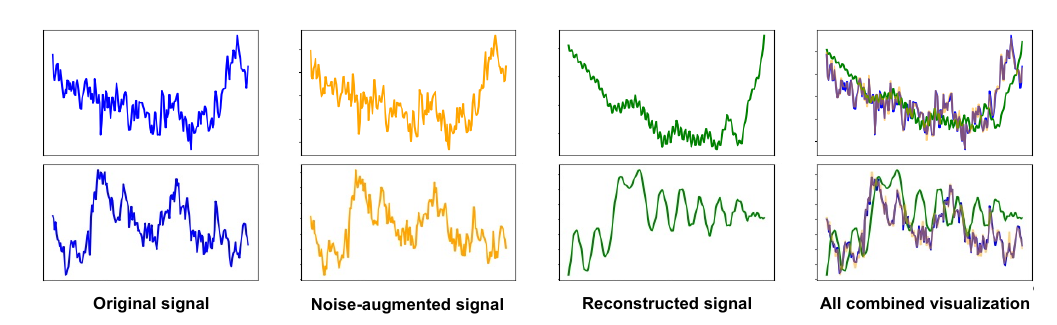}
    \caption{Visualization of noise-robust neural quantizer pre-training results}
    \label{fig:vqvisualization}
\end{figure}

\begin{figure}[h]
    \centering
    \includegraphics[width=0.5\textwidth]{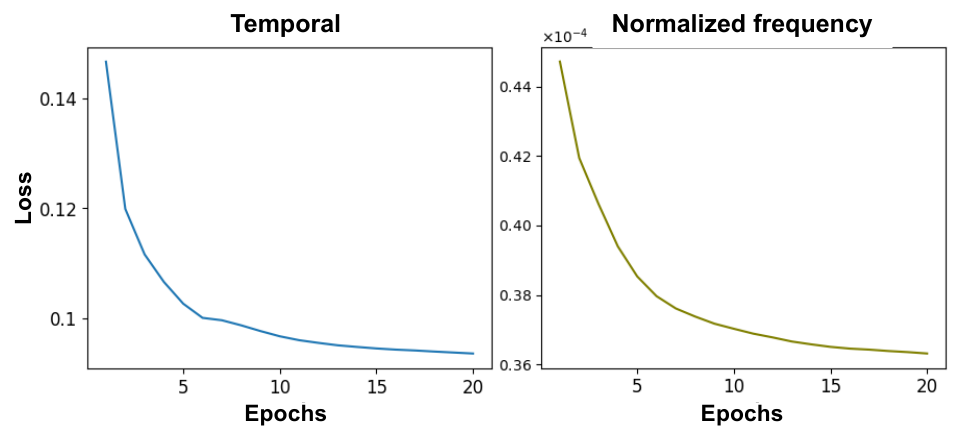}
    \caption{Temporal reconstruction and normalized frequency prediction loss curves}
    \label{fig:vqloss}
\end{figure}

We visualize training results of noise-robust neural tokenizer. As depicted in Figure \ref{fig:vqvisualization}, given a noise-augmented signal, tokenizer could successfully capture the trend in the original EEG signal. Although Gaussian noise has a marginal visual effect on the signal, it leads to significant performance degradation due to its influence across all frequency bands (see Sections \ref{analysis and ablation} and \ref{robustness analysis appendix}). As observed in Figure \ref{fig:vqloss}, the steady decrease in both temporal reconstruction loss and normalized frequency loss may contribute to NERVE's robustness against Gaussian noise as well as other frequency-specific noises.

\section{Connection between ECR Attention and Existing Studies}
\label{appendix_ECR_attention}
In this section, we analyze the formulation of the ECR attention and investigate the connection between the ECR attention and attention algorithms proposed in previous studies. The ECR transformer is composed of two sequential sub-blocks, the temporal and channel blocks, where temporal attention and ECR attention mechanisms are applied. ECR attention defines a latent cortical router $P\in\mathbb{R}^{R \times N \times d}$ as a learnable parameter, representing latent cortical groups that mediate channel-wise interactions through soft electrode-cortical interactions. Then, ECR attention calculates attention score by multiplying query and key projections of EEG channel embeddings with query and key projections of the latent cortical router, as formulated in Equation \ref{eq:ECR-attention-formulation}.

\paragraph{Connection to CBraMod.} ECR transformer constitutes as a sequential formulation of generalized criss-cross transformer proposed in CBraMod \citep{wang2025cbramod}. Criss-cross attention is defined as parallel-head formulation of standard temporal and spatial attentions. To derive the connection between ours and criss-cross attention, we denote $S_j=(Q_H M_j K_H^T)/\sqrt{d}$ and $M_j=Q_P^T K_P=(PW_Q)^T(PW_K)\in\mathbb{R}^{d\times d}$. If $M_j\equiv I$, ECR attention reduces to the canonical spatial attention, which is the spatial attention found in the criss-cross attention block. Thus, the ECR transformer represents a sequential conversion of the generalized criss-cross transformer with arbitrary $M_j$, and criss-cross transformer can be regarded as a special case of ECR transformer. Furthermore, given that $PW_Q \in \mathbb{R}^{d\times R}$ with smaller $R$ than the number of EEG channels (in our work $R=6$), the rank of $M_j$ is inherently bounded by $R$. Since $rank(M_j)\leq R$, so ECR attention constrains the channel-wise score matrix $S_j$ to lie in a low-dimensional, router-defined subspace. This low-rank and topology-aligned regularization encourages robust electrode–cortical–electrode dependencies while suppressing spurious correlations among channels. When deriving the gradient of the loss function $L$ with respect to the attention score $S_j$ (see the Equation \ref{eq:ECR attention gradient}), $M_j^T$ acts as a multiplier to the gradient of the standard channel attention. Given that $rank(M_j)\leq R$, this operation constrains the gradient flow, imposing an implicit regularization effect on the learned parameters.

\begin{equation}
    \frac{\partial L}{\partial S_j} = \frac{\partial L}{\partial Q_H} \left(\frac{\partial S_j}{\partial Q_H}\right)^{-1}=\frac{\partial L}{\partial Q_H}(M_jK_H^T)^{-1}=\frac{\partial L}{\partial Q_H}(K_H^T)^{-1} (M_j^T)^{-1}
\label{eq:ECR attention gradient}
\end{equation}

\paragraph{Connection to Linformer.} Since the latent cortical router and projection layers are basically linear layers, this formulation shares similarities with Linformer \citep{linformer} in utilizing linear layers. However, their objectives and detailed mechanisms are fundamentally distinct. The primary objective of Linformer is to utilize linear layers to reduce the computational complexity of the self-attention mechanism. In contrast, ECR attention defines the latent cortical router as a set of learnable parameters to explicitly model interactions among EEG channels mediated by latent cortical groups. As a result, although ECR attention structurally resembles an attention operation with linear layers, its fundamental purpose is spatial modeling rather than complexity reduction. In Linformer attention, linear layers are applied to the key and value embeddings to reduce dimensionality. In contrast, ECR attention applies linear transformations (via the latent cortical router) to the query and key embeddings. Due to this structural difference, Linformer operates with $O(C)$ complexity, whereas ECR attention maintains an $O(C^2)$ complexity.

\section{Robustness Analysis}
\subsection{Robustness to Noise}
\label{robustness analysis appendix}
We assessed the robustness of existing foundation models against various types of noise inherent in EEG signal acquisition. To this end, we designed six distinct noise scenarios: Electromyogram (EMG), Electrooculogram (EOG), Gaussian noise, low-SNR inputs at 10 $\text{dB}$, and two types of colored noise, namely pink and brown noise. These conditions were chosen to reflect real-world EEG acquisition artifacts, as scalp electrodes are highly sensitive to muscular and ocular activity as well as broader signal degradations. Furthermore, since SNR is a standard measure of signal quality \citep{snr1, snr2}, evaluating robustness under low-SNR conditions is essential for assessing practical applicability. Together, these noise sources degrade signal quality and downstream performance in realistic EEG acquisition settings.

\begin{figure}[t]
    \centering
    \includegraphics[width=\textwidth]{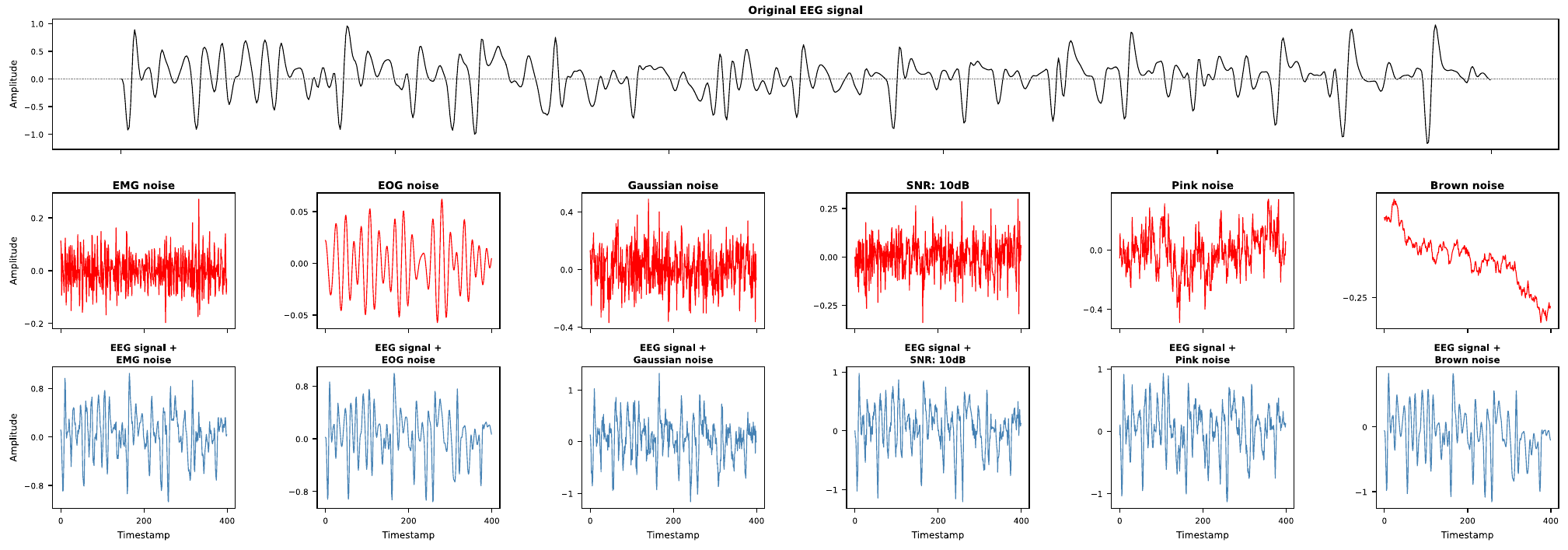}
    \caption{Case visualization of noise scenarios in noise robustness analysis}
    \label{fig:noise_example}
\end{figure}

\begin{figure}[t!]
    \centering
    \includegraphics[width=\textwidth]{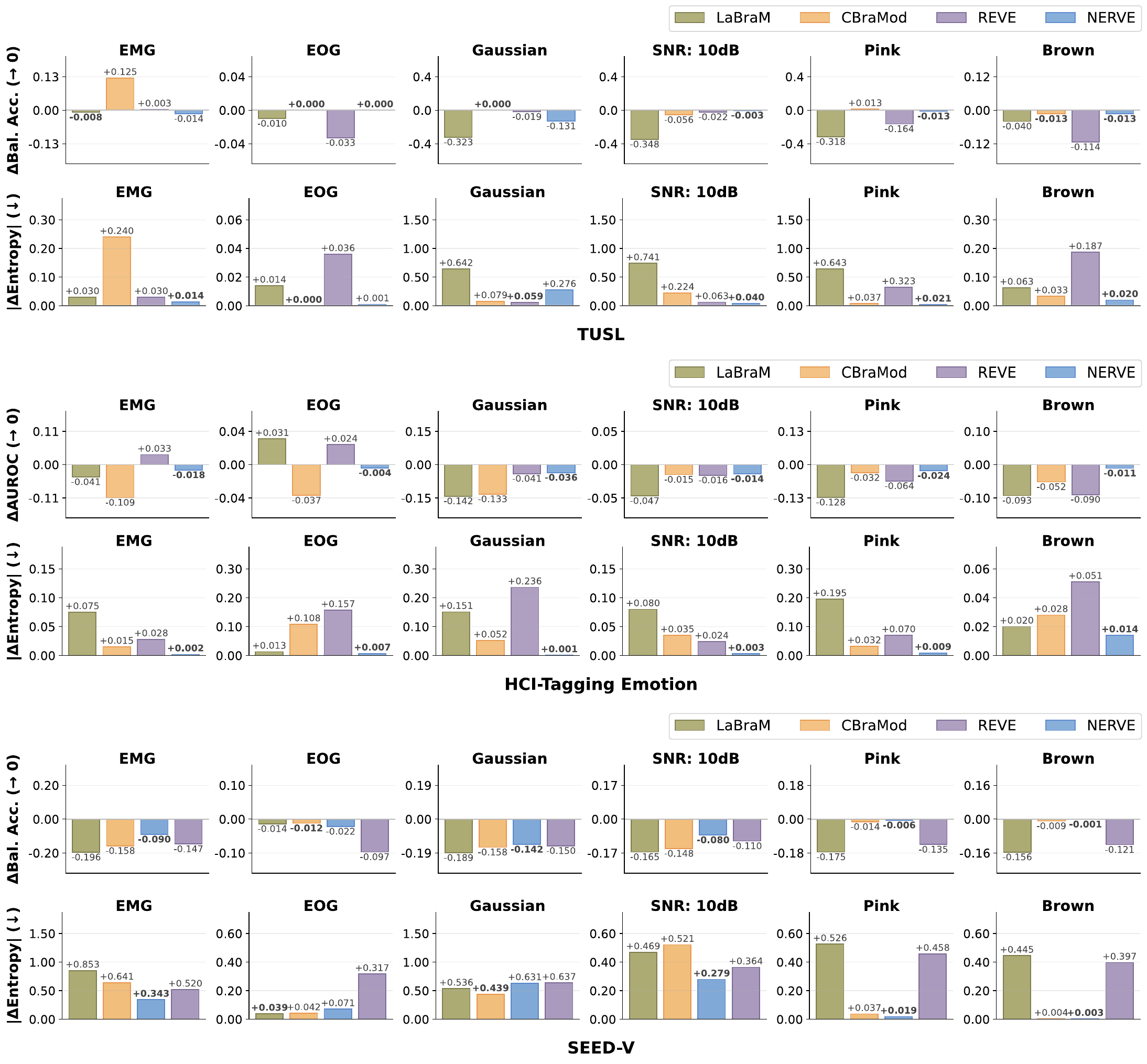}
    \caption{Noise robustness analysis results}
    \label{fig:noise robustness analysis appendix}
\end{figure}

Muscle activity generates EMG noise, which is prominent in the beta (13--30 Hz) and gamma ($>30$ Hz) bands. EOG artifacts are commonly observed in low-frequency bands, mainly between 0.5 and 12 Hz. To simulate these artifacts, we applied the Discrete Fourier Transform (DFT) to the EEG signals and injected Gaussian noise with a standard deviation of 10 into specific frequency bands: EOG (5--12 Hz) and EMG (50--70 Hz). Gaussian noise was simulated by adding zero-mean Gaussian noise with a standard deviation of 0.5 to the raw EEG signals in the time domain. In the SNR scenario, we controlled the signal-to-noise ratio of the input signal to 10 $\text{dB}$, defined as $SNR_{DB}=10\log_{10}\left(\frac{P_{signal}}{P_{noise}}\right)$, where the power is given by $P=\lim_{T\rightarrow \infty}\frac{1}{T}\int_{-T/2}^{T/2}x^2(t)dt$. In addition, we considered pink and brown noise to evaluate robustness under frequency-dependent structured perturbations. Pink noise has a power spectral density inversely proportional to frequency, while brown noise exhibits an even stronger low-frequency emphasis. The example of corrupted signals with synthetic noises is presented in Figure \ref{fig:noise_example}.

Figure \ref{fig:noise robustness analysis appendix} presents the noise robustness analysis on TUSL, HCI-Tagging Emotion, and SEED-V. We use AUROC as the primary performance metric for HCI-Tagging Emotion, as it better captures performance under class imbalance, and balanced accuracy for TUSL and SEED-V. For predictive entropy, we report the absolute change from clean inputs to measure the stability of predictive distributions under noise-injected inputs. Overall, NERVE shows the smallest or comparable performance degradation and the most stable entropy changes across most noise scenarios. On HCI-Tagging Emotion, NERVE consistently exhibits the lowest AUROC degradation and the smallest entropy change across all six noise types. On TUSL, NERVE is particularly robust under low-SNR and colored-noise perturbations, while also maintaining lower entropy changes than other foundation models in most cases. On SEED-V, NERVE achieves the smallest balanced accuracy degradation under most noise conditions and shows especially stable predictions under SNR, pink, and brown noise. We also observe that some baselines occasionally show apparent performance improvements after noise injection, particularly on TUSL. However, these improvements are often accompanied by larger entropy shifts and are not consistent across datasets, suggesting noise-dependent prediction instability rather than reliable robustness. In contrast, NERVE maintains both small performance changes and stable predictive entropy, indicating stronger robustness to diverse acquisition-related noise conditions.

\subsection{Per-subject Performance Variability.}
To further validate robustness to subject variability, we analyze per-subject performance variability across EEG foundation models. Unlike the embedding-based analysis, this evaluation directly measures whether model performance remains stable across individual subjects. Specifically, we compute the standard deviation of subject-wise balanced accuracy, where lower values indicate that the model is less sensitive to subject-specific differences and yields more consistent predictions across subjects.

\begin{figure}[t!]
    \centering
    \includegraphics[width=\textwidth]{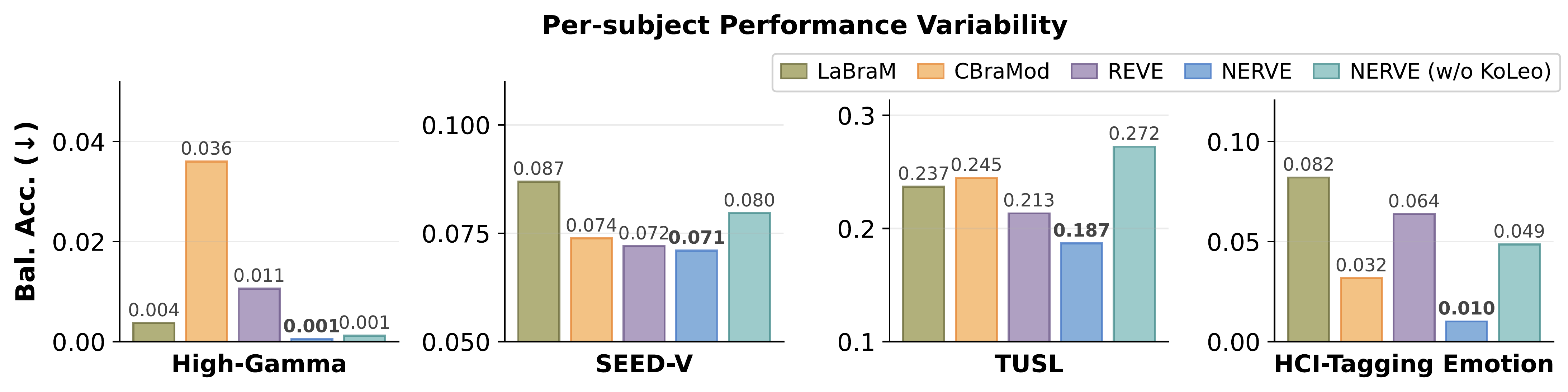}
    \caption{Per-subject performance variability.}
    \label{fig:per-subject-variability}
\end{figure}

As shown in Figure \ref{fig:per-subject-variability}, NERVE achieves the lowest per-subject variability on all evaluated datasets. The reduction is particularly clear on TUSL and HCI-Tagging Emotion, where NERVE shows substantially lower variability than LaBraM, CBraMod, and REVE, indicating more stable performance under inter-subject differences. On High-Gamma and SEED-V, NERVE also achieves the lowest or comparable variability, suggesting that its predictions remain consistent even when overall subject-wise variation is relatively small. Moreover, NERVE without KoLeo exhibits larger variability on SEED-V, TUSL, and HCI-Tagging Emotion, supporting the role of variability-robust regularization in stabilizing subject-wise performance. These results complement the embedding dispersion analysis and provide direct evidence that NERVE improves robustness to subject variability rather than merely separating subject-specific representations.

\subsection{Robustness to Variability.} 

\begin{wrapfigure}{r}{0.48\textwidth}  
    \centering
    \includegraphics[width=0.48\textwidth]{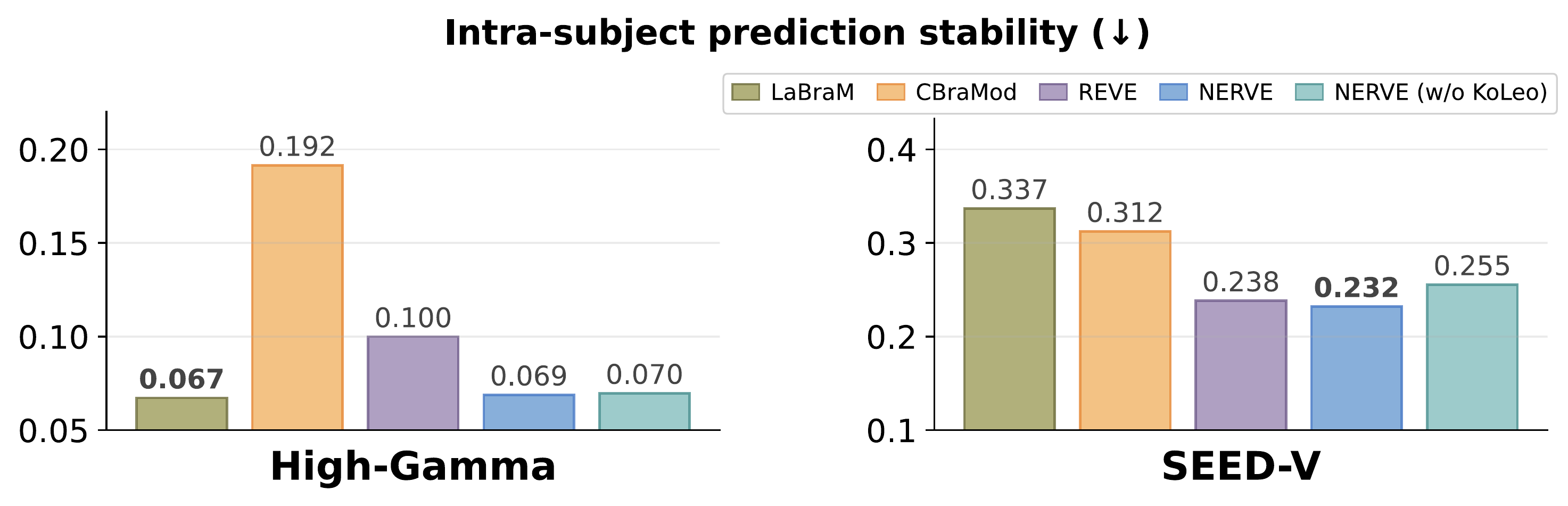} 
    \caption{Prediction stability analysis under intra-subject variability.}
    \label{fig:intra-subject_appx}
\end{wrapfigure}

The analysis on robustness to variability was conducted on HCI-Tagging Emotion, TUSL, High-Gamma, and SEED-V. The remaining four datasets were unsuitable for this evaluation for the following reasons: TUEV lacks subject identifiers; SEED-VIG is a regression dataset, making it impossible to calculate the logits; and on DEAP and BCI-NER-Challenge, the LaBraM baseline exhibited degenerate predictions across certain seeds, which made reliable variability measurement impossible.

Figure \ref{fig:intra-subject_appx} presents the analysis of intra-subject prediction stability on the High-Gamma and SEED-V datasets. For each fine-tuned foundation model, we measure the standard deviation of predicted logits across samples of the same class within each subject. Lower values indicate more consistent predictions under within-subject variations, suggesting stronger robustness to intra-subject variability. NERVE achieves the second-lowest intra-subject logit dispersion on High-Gamma and the lowest dispersion on SEED-V, demonstrating more stable predictions under subject-specific physiological and environmental variations. Compared with NERVE without the KoLeo loss, the full model yields lower intra-subject dispersion, supporting the role of variability-robust regularization in improving prediction stability. On High-Gamma, LaBraM shows a comparable value to NERVE, which may be partly due to the small number of test subjects in this dataset. However, NERVE shows clearer robustness gains on datasets with more test subjects, suggesting that its variability-robust regularization becomes more effective under broader subject heterogeneity.

\begin{figure}[h!]
    \centering
    \includegraphics[width=\textwidth]{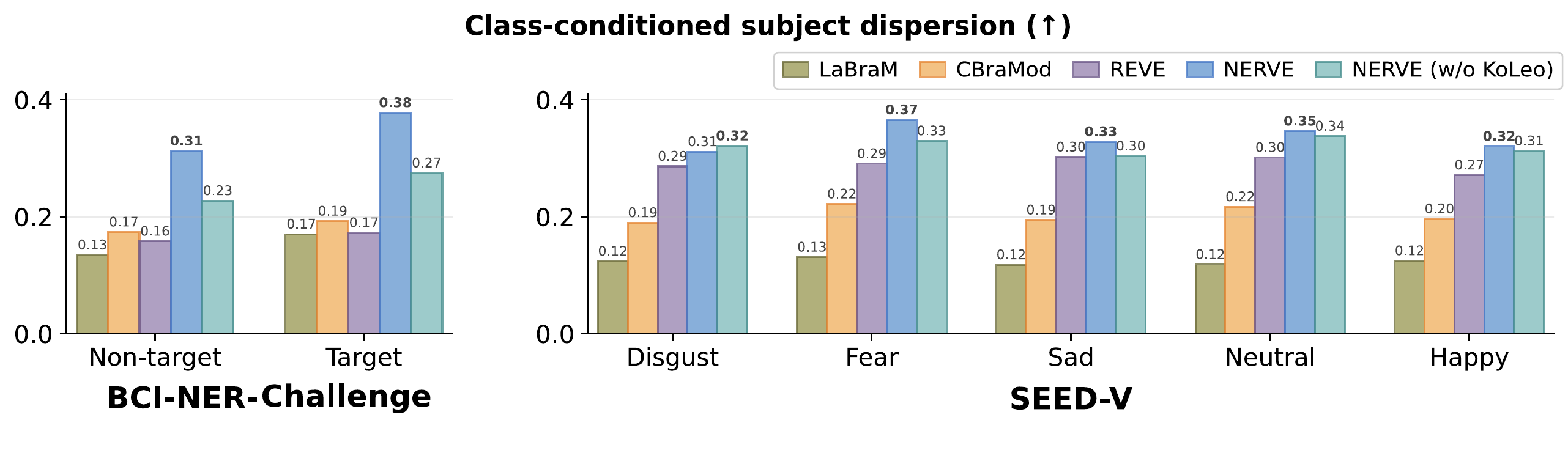}
    \caption{Analysis of class-conditioned subject dispersion for inter-subject variability.}
    \label{fig:inter-subject_appx}
\end{figure}

Figure \ref{fig:inter-subject_appx} shows the class-conditioned subject dispersion on the BCI-NER Challenge and SEED-V datasets. We compute the average pairwise distance between $\ell_2$-normalized subject embeddings within each class using the pre-trained foundation models without fine-tuning. A larger value indicates that subject-specific patterns within the same class are better preserved rather than collapsed in the embedding space. NERVE consistently exhibits the largest class-conditioned subject dispersion across all classes on both datasets, suggesting that its representations maintain subject-dependent heterogeneity while preserving class-relevant structure. The variant without KoLeo shows reduced dispersion, further confirming that the uniformity induced by variability-robust regularization helps prevent representation collapse and improves robustness to inter-subject variability, even without using subject-identifiable supervision.

\section{Interpretability Analysis}

\subsection{Channel Embedding Visualization}

We visualized the inter-channel cosine similarity heatmap of pre-trained NERVE embeddings using the BCIC2020-3 dataset from our pre-training corpus. To compute these channel embeddings, the output of the final ECR transformer layer was extracted, and the embedding for each channel was defined by taking the mean of these output representations across the patch dimension. As shown in Figure \ref{fig:channel embedding heatmap}, We observe high similarity among specific groups of electrodes, forming a distinct group-wise similarity structure. This observation underscores the necessity of latent group-level channel modeling for EEG signals and supports the validity of ECR attention.

\subsection{Class Topography Visualization}
\label{class topography visualiztion}
\begin{figure}[t!]
  \centering
  \begin{minipage}[b]{0.41\textwidth}
    \centering
    \includegraphics[width=0.95\textwidth]{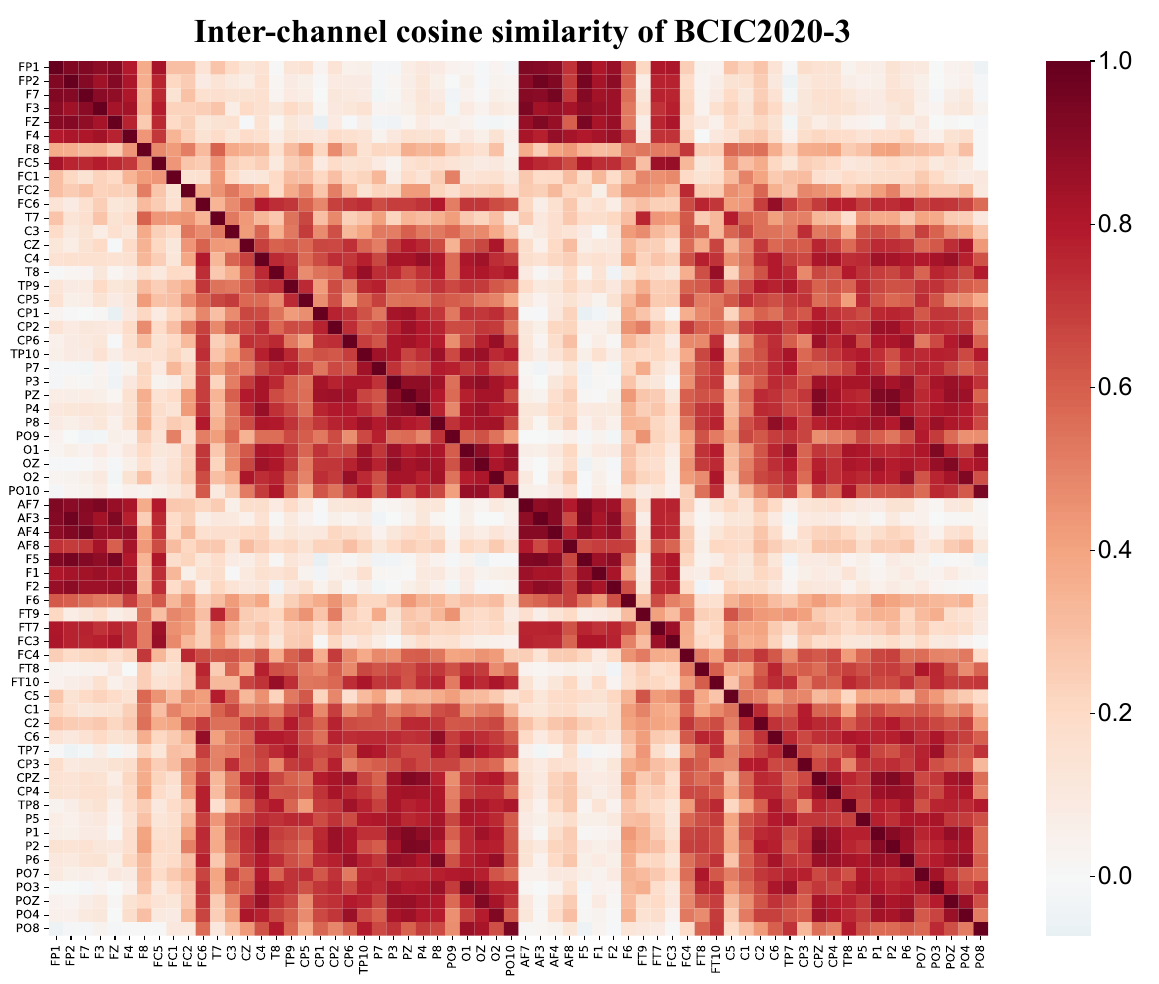}
    \caption{Inter-channel cosine similarity heatmap on BCIC2020-3}
    \label{fig:channel embedding heatmap}
  \end{minipage}
  \hfill
  \begin{minipage}[b]{0.56\textwidth}
    \centering
    \includegraphics[width=\textwidth]{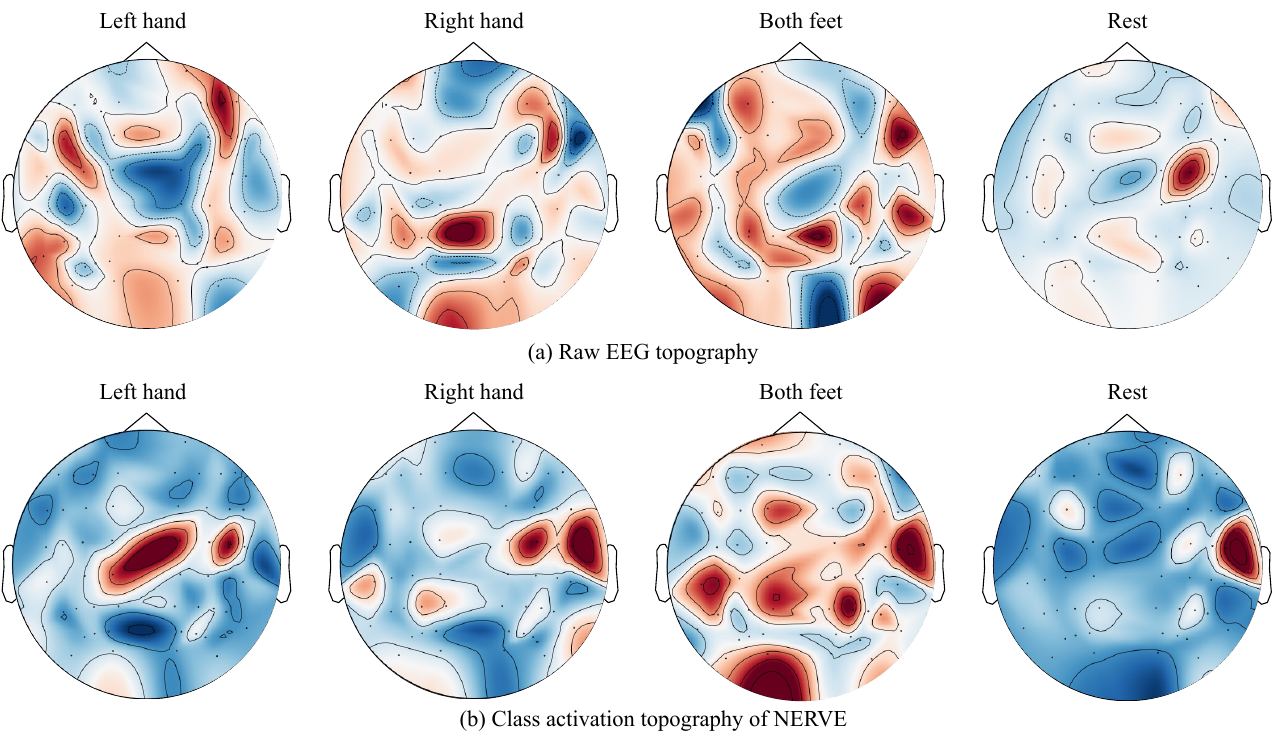}
    \caption{Topography visualization on High-Gamma (motor imagery classification)}
    \label{fig:class activation topography}
  \end{minipage}
\end{figure}

We conducted a visualization analysis to compare the topography of the raw sample with class activation topography of NERVE on the High-Gamma dataset. To visualize raw EEG topography, we computed the maximum on the signal for each channel and drew the results on a topographic map. To visualize the class activation topography of NERVE, Grad-CAM was utilized to compute the contribution of each channel to the resulting prediction, which was then formulated as a class activation topographic map \citep{gradcam}. Figure \ref{fig:class activation topography} displays the class-wise topographies of raw EEG signals and NERVE embeddings. We observed that electrodes associated with the left hand exhibit patterns relatively symmetric to those of the right hand, while both cortical regions are activated for the 'both feet' class. In contrast, minimal activation is observed during the resting state. Although NERVE's class activation topography is not identical to the raw EEG signals, its representations capture broadly similar spatial patterns, demonstrating distinct differences across classes.

\section{More Ablation Studies}

\subsection{Ablation Study on Noise Augmentation Strategy}

We evaluated the effect of noise augmentation strategy in noise-robust neural tokenizer training. To isolate the role of noise augmentation itself and the choice of augmentation distribution, we compare three variants: NERVE trained without noise augmentation, NERVE trained with colored noise augmentation, and the original NERVE trained with Gaussian noise augmentation. The variant without noise augmentation directly feeds the original EEG signals into the tokenizer and reconstructs them in the temporal and spectral domains. The colored-noise variant replaces Gaussian noise with pink and brown noise during tokenizer training, providing spectrally structured perturbations.

\begin{table}[b!]
    \centering
    \tiny
    \caption{The ablation results on the noise augmentation strategy}
    \resizebox{\textwidth}{!}{
    \begin{tabular}{lcccccc} 
        \toprule
        &\multicolumn{3}{c}{\textbf{TUEV, 6-class}}&\multicolumn{3}{c}{\textbf{TUSL, 3-class}}\\
        \cmidrule(lr){2-4}\cmidrule(lr){5-7}
        \textbf{Methods}&\textbf{Balanced Accuracy}&\textbf{Cohen's Kappa}&\textbf{Weighted F1}&\textbf{Balanced Accuracy}&\textbf{Cohen's Kappa}&\textbf{Weighted F1}\\
        \midrule
        NERVE (Gaussian)&\textbf{0.5595} $\pm$ 0.0106 &\underline{0.4810} $\pm$ 0.0146 &\underline{0.7249} $\pm$ 0.0095 &\textbf{0.7000} $\pm$ 0.0282 &\textbf{0.5327} $\pm$ 0.0411 &\textbf{0.6507} $\pm$ 0.0329 \\
        NERVE (colored)&0.5227 $\pm$ 0.0110 &\textbf{0.4831} $\pm$ 0.0095 &\textbf{0.7333} $\pm$ 0.0042 &\underline{0.6611} $\pm$ 0.0157 &\underline{0.4782} $\pm$ 0.0250 &\underline{0.6331} $\pm$ 0.0118 \\
        NERVE (w/o noise)&\underline{0.5512} $\pm$ 0.0212 &0.4740 $\pm$ 0.0277 &0.7225 $\pm$ 0.0161 &0.6050 $\pm$ 0.0452 &0.3748 $\pm$ 0.0736 &0.5742 $\pm$ 0.0320 \\
        \midrule
        &\multicolumn{3}{c}{\textbf{BCI-NER Challenge, 2-class}}&\multicolumn{3}{c}{\textbf{HCI-Tagging Emotion, 2-class}}\\
        \cmidrule(lr){2-4}\cmidrule(lr){5-7}
        \textbf{Methods}&\textbf{Balanced Accuracy}&\textbf{AUC-PR}&\textbf{AUROC}&\textbf{Balanced Accuracy}&\textbf{AUC-PR}&\textbf{AUROC}\\
        \midrule
        NERVE (Gaussian)&\textbf{0.5245} $\pm$ 0.0189 &\textbf{0.3181} $\pm$ 0.0159 &\textbf{0.5504} $\pm$ 0.0181 &\textbf{0.5943} $\pm$ 0.0177 &\textbf{0.5103} $\pm$ 0.0381 &\textbf{0.6691} $\pm$ 0.0238 \\
        NERVE (colored)&0.5008 $\pm$ 0.0038 &0.2843 $\pm$ 0.0071 &0.5198 $\pm$ 0.0068 &0.5780 $\pm$ 0.0034 &\underline{0.4667} $\pm$ 0.0408 &0.6317 $\pm$ 0.0514 \\
        NERVE (w/o noise)&\underline{0.5076} $\pm$ 0.0068 &\underline{0.3074} $\pm$ 0.0105 &\underline{0.5396} $\pm$ 0.0111 &\underline{0.5912} $\pm$ 0.0298 &0.4641 $\pm$ 0.0519 &\underline{0.6491} $\pm$ 0.0377 \\
        \bottomrule
    \end{tabular}
    }
    \label{tab:ablation neural tokenizer}
\end{table}

Table \ref{tab:ablation neural tokenizer} presents the downstream performance of these variants. Compared with NERVE without noise augmentation, Gaussian noise augmentation consistently improves performance across most datasets and metrics, indicating that exposing the tokenizer to corrupted inputs helps learn more robust EEG codebooks. This supports the importance of denoising-based tokenizer training, where the model learns to recover useful semantic information from noisy observations \citep{dae, dae-generalization}. In particular, when Gaussian noise is used, the denoising objective is related to score matching, suggesting that the model can learn representations that better approximate the data manifold \citep{dae-scorematching}.

Colored noise augmentation also improves several metrics over the without-noise variant, especially on TUSL and some TUEV metrics, but its effect is less consistent across datasets. While colored noise reflects frequency-dependent spectral distortions, it introduces structured perturbations concentrated in specific frequency patterns. In contrast, Gaussian noise provides unstructured broadband perturbations over the entire frequency spectrum, encouraging the tokenizer to learn EEG codes that are less biased toward a particular artifact type. The stronger and more consistent performance of Gaussian noise augmentation suggests that it serves as a more general-purpose regularization strategy for learning noise-robust and transferable EEG representations.

\begin{figure}[t!]
    \centering
    \includegraphics[width=\textwidth]{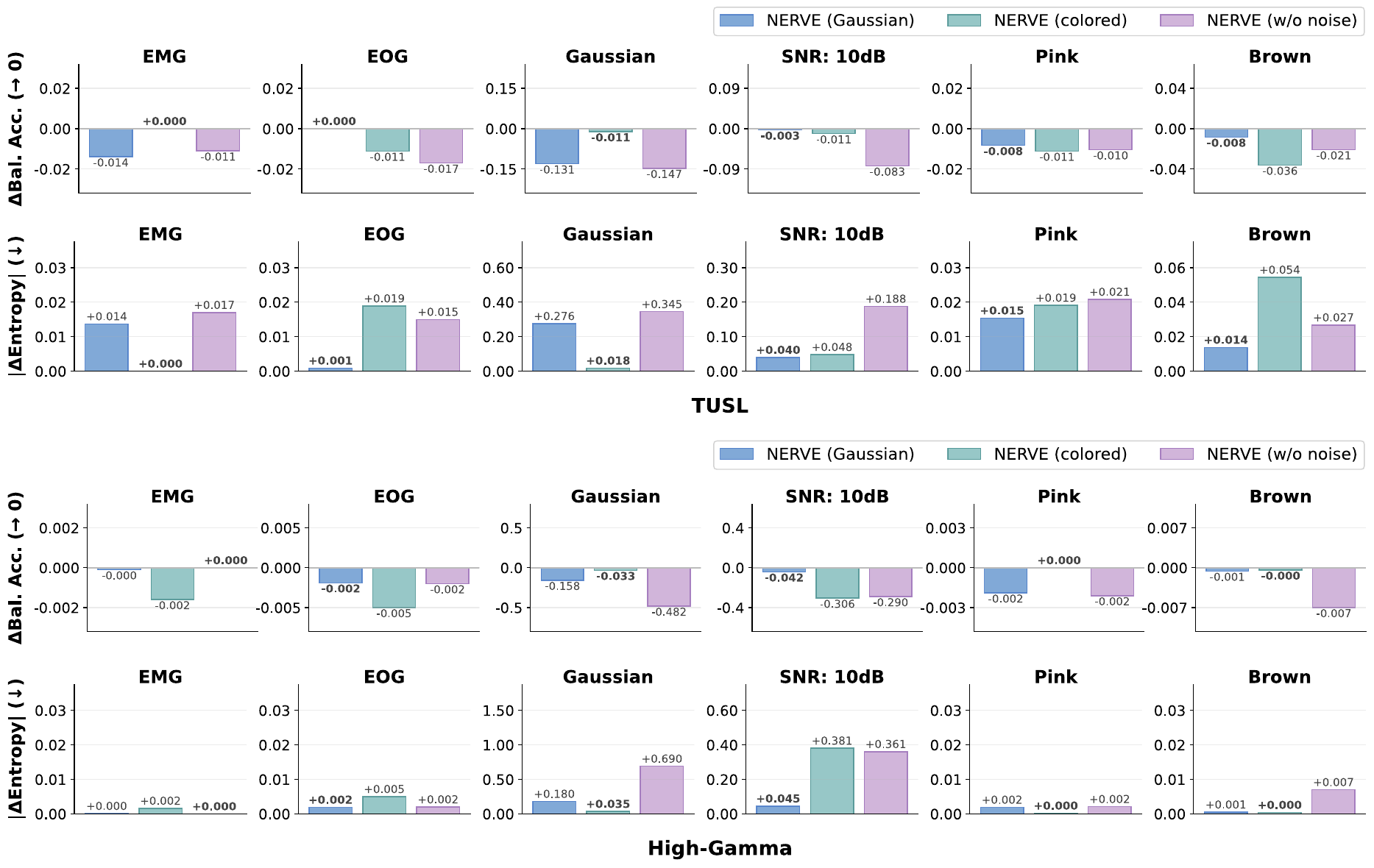}
    \caption{Noise robustness analysis of NERVE variants with different noise augmentation strategies}
    \label{fig:noise_tokenizer_ablation}
\end{figure}

Figure \ref{fig:noise_tokenizer_ablation} further analyzes the noise robustness of the tokenizer variants under synthetic noise injection. Overall, NERVE variants trained with noise augmentation exhibit more stable predictions than the variant without noise augmentation, showing smaller performance degradation and lower predictive entropy changes in most scenarios. The colored-noise tokenizer shows strong robustness on High-Gamma, particularly under Gaussian and low-SNR perturbations, suggesting that spectrally structured augmentation can improve robustness in certain datasets. However, the original NERVE trained with Gaussian noise achieves more consistent robustness across diverse noise types and datasets, including EMG, EOG, low-SNR, pink, and brown noise. These results indicate that Gaussian noise augmentation provides a more broadly effective denoising signal for learning transferable and noise-robust EEG tokens.

\subsection{Ablation Study on Variability-robust Regularization}
\label{ablation-variability-robust-pretraining}
We evaluated the impact of variability-robust regularization in NERVE pre-training on downstream BCI tasks. KoLeo loss encourages each sample embedding to move away from its nearest neighbor in the normalized representation space, thereby preventing local collapse and promoting a well-spread embedding distribution. When combined with masked EEG modeling, which learns context-consistent representations, this uniformity regularization helps preserve separable decision regions under intra- and inter-subject variability. We therefore compare NERVE with a variant pre-trained without KoLeo loss, denoted as NERVE (w/o KoLeo). 

As shown in Table \ref{tab:ablation koleo effective cases}, NERVE consistently outperforms NERVE (w/o KoLeo) on SEED-V, TUSL, DEAP, and HCI-Tagging Emotion, suggesting that KoLeo is particularly beneficial for classification tasks where robust class separation is important. In contrast, its effect is marginal on High-Gamma, where performance is already saturated and the number of test subjects is limited. For SEED-VIG, a regression task, NERVE (w/o KoLeo) outperforms the full model, indicating that enforcing a uniformly distributed embedding space does not necessarily benefit continuous prediction tasks, where preserving smooth target-dependent variations may be more important than maximizing separability (see Table \ref{tab:ablation koleo ineffective cases}).

\begin{table}[t!]
    \centering
    \tiny
    \caption{The ablation results on variability-robust regularization (effective cases)}
    \resizebox{\textwidth}{!}{
    \begin{tabular}{lcccccc} 
        \toprule
        &\multicolumn{3}{c}{\textbf{SEED-V, 5-class}}&\multicolumn{3}{c}{\textbf{TUSL, 3-class}}\\
        \cmidrule(lr){2-4}\cmidrule(lr){5-7}
        \textbf{Methods}&\textbf{Balanced Accuracy}&\textbf{Cohen's Kappa}&\textbf{Weighted F1}&\textbf{Balanced Accuracy}&\textbf{Cohen's Kappa}&\textbf{Weighted F1}\\
        \midrule
        NERVE&\textbf{0.3788} $\pm$ 0.0031 &\textbf{0.2305} $\pm$ 0.0034 &\textbf{0.3908} $\pm$ 0.0028 &\textbf{0.7000} $\pm$ 0.0282 &\textbf{0.5327} $\pm$ 0.0411 &\textbf{0.6507} $\pm$ 0.0329 \\
        NERVE (w/o KoLeo)& 0.3764 $\pm$ 0.0011& 0.2280 $\pm$ 0.0021 & 0.3894 $\pm$ 0.0020 & 0.6717 $\pm$ 0.0625&0.4936 $\pm$ 0.0952 &0.6378 $\pm$ 0.0794 \\
        \midrule
        &\multicolumn{3}{c}{\textbf{DEAP, 2-class}}&\multicolumn{3}{c}{\textbf{HCI-Tagging Emotion, 2-class}}\\
        \cmidrule(lr){2-4}\cmidrule(lr){5-7}
        \textbf{Methods}&\textbf{Balanced Accuracy}&\textbf{AUC-PR}&\textbf{AUROC}&\textbf{Balanced Accuracy}&\textbf{AUC-PR}&\textbf{AUROC}\\
        \midrule
        NERVE&\textbf{0.5167} $\pm$ 0.0131 &\textbf{0.6533} $\pm$ 0.0156 &\textbf{0.5406} $\pm$ 0.0267 &\textbf{0.5943} $\pm$ 0.0177 &\textbf{0.5103} $\pm$ 0.0381 &\textbf{0.6691} $\pm$ 0.0238 \\
        NERVE (w/o KoLeo)& 0.5001 $\pm$ 0.0075 & 0.6340 $\pm$ 0.0142 & 0.5121 $\pm$ 0.0217 &0.5664 $\pm$ 0.0414 & 0.4202 $\pm$ 0.0033 & 0.6041 $\pm$ 0.0343 \\
        \bottomrule
    \end{tabular}
    }
    \label{tab:ablation koleo effective cases}
\end{table}

\begin{table}[t!]
    \centering
    \tiny
    \caption{The ablation results on variability-robust regularization (ineffective cases)}
    \resizebox{\textwidth}{!}{
    \begin{tabular}{lcccccc} 
        \toprule
        &\multicolumn{3}{c}{\textbf{High-Gamma, 4-class}}&\multicolumn{3}{c}{\textbf{SEED-VIG, regression}}\\
        \cmidrule(lr){2-4}\cmidrule(lr){5-7}
        \textbf{Methods}&\textbf{Balanced Accuracy}&\textbf{Cohen's Kappa}&\textbf{Weighted F1}&\textbf{Pearson's Correlation}&\textbf{R2 Score}&\textbf{RMSE$\downarrow$}\\
        \midrule
        NERVE&\textbf{0.9906} $\pm$ 0.0011 &\textbf{0.9875} $\pm$ 0.0015 &\textbf{0.9906} $\pm$ 0.0011 &0.4158 $\pm$ 0.0177 &0.1591 $\pm$ 0.0142 &0.2865 $\pm$ 0.0024 \\
        NERVE (w/o KoLeo)& 0.9904 $\pm$ 0.0013& 0.9871 $\pm$ 0.0017 & 0.9904 $\pm$ 0.0013 & \textbf{0.4427} $\pm$ 0.0198 & \textbf{0.1694} $\pm$ 0.0251 &\textbf{0.2847} $\pm$ 0.0044 \\
        \bottomrule
    \end{tabular}
    }
    \label{tab:ablation koleo ineffective cases}
\end{table}

\subsection{Effect of Pre-training Corpus Size}

We evaluated the effect of pre-training corpus size to verify whether the performance improvement of NERVE mainly comes from the proposed architecture and training objectives, rather than the large-scale pre-training corpus. To this end, we pre-trained a reduced-scale NERVE using approximately 2,500 hours of EEG recordings, which is comparable to the pre-training scale of LaBraM, and evaluated it on downstream BCI tasks.

Table \ref{tab:pretraining_size_ablation} presents the comparison between LaBraM, NERVE pre-trained with the reduced corpus, and the original NERVE. Even with the reduced pre-training corpus, NERVE consistently outperforms LaBraM on HCI-Tagging Emotion and TUSL. This result indicates that the performance gain of NERVE is not solely attributable to the larger pre-training corpus, but also stems from the proposed noise-robust tokenizer, variability-robust learning, and ECR transformer. Meanwhile, the original NERVE generally maintains stronger performance than the reduced-scale variant, suggesting that increased corpus size and diversity further improve robustness and generalization.

\begin{table*}[h!]
    \centering
    \tiny
    \caption{The ablation results on pre-training corpus size}
    \vspace{-2pt}
    \begin{tabular}{lcccccc} 
        \toprule
        &\multicolumn{3}{c}{\textbf{High-Gamma, 4-class}}&\multicolumn{3}{c}{\textbf{TUSL, 3-class}}\\
        \cmidrule(lr){2-4}\cmidrule(lr){5-7}
        \textbf{Methods}&\textbf{Balanced Accuracy}&\textbf{Cohen's Kappa}&\textbf{Weighted F1}&\textbf{Balanced Accuracy}&\textbf{Cohen's Kappa}&\textbf{Weighted F1}\\
        \midrule
        NERVE (2500 hrs)&\underline{0.9885} $\pm$ 0.0017 &\underline{0.9846} $\pm$ 0.0023 &\underline{0.9885} $\pm$ 0.0017 &\underline{0.6945} $\pm$ 0.0746 &\underline{0.5167} $\pm$ 0.1156 &\textbf{0.6507} $\pm$ 0.0623 \\
        NERVE (original)&\textbf{0.9906} $\pm$ 0.0011 &\textbf{0.9875} $\pm$ 0.0015 &\textbf{0.9906} $\pm$ 0.0011 &\textbf{0.7000} $\pm$ 0.0282 &\textbf{0.5327} $\pm$ 0.0411 &\textbf{0.6507} $\pm$ 0.0329 \\
        LaBraM&0.9855 $\pm$ 0.0037 &0.9807 $\pm$ 0.0049 &0.9856 $\pm$ 0.0037 &0.6806 $\pm$ 0.0515 &0.5020 $\pm$ 0.0800 &\underline{0.6386} $\pm$ 0.0490 \\
        \midrule
        &\multicolumn{3}{c}{\textbf{BCI-NER Challenge, 2-class}}&\multicolumn{3}{c}{\textbf{HCI-Tagging Emotion, 2-class}}\\
        \cmidrule(lr){2-4}\cmidrule(lr){5-7}
        \textbf{Methods}&\textbf{Balanced Accuracy}&\textbf{AUC-PR}&\textbf{AUROC}&\textbf{Balanced Accuracy}&\textbf{AUC-PR}&\textbf{AUROC}\\
        \midrule
        NERVE (2500 hrs)&\underline{0.5006} $\pm$ 0.0005 &\underline{0.2994} $\pm$ 0.0107 &\underline{0.5433} $\pm$ 0.0123 &\textbf{0.6149} $\pm$ 0.0263 &\underline{0.4585} $\pm$ 0.0235 &\underline{0.6382} $\pm$ 0.0230 \\
        NERVE (original)&\textbf{0.5167} $\pm$ 0.0189 &\textbf{0.3187} $\pm$ 0.0159 &\textbf{0.5481} $\pm$ 0.0181 &\underline{0.5943} $\pm$ 0.0177 &\textbf{0.5103} $\pm$ 0.0381 &\textbf{0.6691} $\pm$ 0.0238 \\
        LaBraM&0.5000 $\pm$ 0.0001 &0.2671 $\pm$ 0.0149 &0.4883 $\pm$ 0.0306 &0.5813 $\pm$ 0.0185 &0.4299 $\pm$ 0.0230 &0.6202 $\pm$ 0.0231 \\
        \bottomrule
    \end{tabular}
    \label{tab:pretraining_size_ablation}
\end{table*}

\subsection{Ablation Study on Attention Mechanism}
\label{ablation attention}
We conducted an ablation study to directly assess ECR attention's effectiveness. Specifically, we evaluated alternative attention mechanisms: (1) Temporal transformer, which applies self-attention along the temporal axis for each EEG channel; (2) Temporal-channel transformer, which sequentially applies self-attention along the temporal and channel axes; (3) Criss-cross transformer, which adopts the criss-cross attention proposed in CBraMod \citep{wang2025cbramod}; and (4) ECR transformer, which employs our proposed ECR mechanism. 

These attention mechanisms were evaluated in two configurations: a task-specific supervised model and a foundation model. First, we constructed transformer-based prediction models for downstream BCI tasks using four types of attention mechanisms: For a fair comparison, all models utilized a uniform 3-layer transformer architecture with a hidden dimension of 200 and were trained for 20 epochs. Table \ref{tab:ablation attention task-specific model} presents the evaluation results of different transformer-based models across the SEED-V, TUSL, DEAP and HCI-Tagging Emotion datasets. The ECR transformer outperforms other attention mechanisms on TUSL and HCI-Tagging Emotion, and achieves second-best performance on SEED-V and DEAP. The superior results of both the temporal-channel and ECR transformers over the temporal transformer suggest that modeling spatial dependencies between electrodes enhances downstream BCI task performance. The ECR transformer demonstrated best or second-best performance in all datasets across the task-specific supervised evaluations, confirming its strong efficacy for BCI applications.

\begin{table}[h!]
    \centering
    \tiny
    \caption{The ablation results on attention mechanisms across task-specific supervised evaluations.}
    \resizebox{\textwidth}{!}{
    \begin{tabular}{lcccccc} 
        \toprule
        &\multicolumn{3}{c}{\textbf{SEED-V, 5-class}}&\multicolumn{3}{c}{\textbf{TUSL, 3-class}}\\
        \cmidrule(lr){2-4}\cmidrule(lr){5-7}
        \textbf{Methods}&\textbf{Balanced Accuracy}&\textbf{Cohen’s Kappa}&\textbf{Weighted F1}&\textbf{Balanced Accuracy}&\textbf{Cohen’s Kappa}&\textbf{Weighted F1}\\
        \midrule
        Temporal&0.2905 $\pm$ 0.0003&0.3008 $\pm$ 0.0006&0.1193 $\pm$ 0.0009&0.5350 $\pm$ 0.1025 &0.2828 $\pm$ 0.1547 &0.4697 $\pm$ 0.1125 \\
        Temporal-channel&\textbf{0.3660} $\pm$ 0.0004&\textbf{0.3749} $\pm$ 0.0012&\textbf{0.2122} $\pm$ 0.0008&\underline{0.6217} $\pm$ 0.0272 &\underline{0.4284} $\pm$ 0.0427 &\underline{0.6145} $\pm$ 0.0342 \\
        Criss-cross&0.3355 $\pm$ 0.0058&0.3473 $\pm$ 0.0062&0.1753 $\pm$ 0.0076&0.5700 $\pm$ 0.0455 &0.3374 $\pm$ 0.0637 &0.4907 $\pm$ 0.0483 \\
        \midrule
        ECR&\underline{0.3626} $\pm$ 0.0033&\underline{0.3724} $\pm$ 0.0035&\underline{0.2086} $\pm$ 0.0040&\textbf{0.6317} $\pm$ 0.1123 &\textbf{0.4388} $\pm$ 0.1732 &\textbf{0.6220} $\pm$ 0.1113 \\
        \midrule
        &\multicolumn{3}{c}{\textbf{DEAP, 2-class}}&\multicolumn{3}{c}{\textbf{HCI-Tagging Emotion, 2-class}}\\
        \cmidrule(lr){2-4}\cmidrule(lr){5-7}
        \textbf{Methods}&\textbf{Balanced Accuracy}&\textbf{AUC-PR}&\textbf{AUROC}&\textbf{Balanced Accuracy}&\textbf{AUC-PR}&\textbf{AUROC}\\
        \midrule
        Temporal&0.4921 $\pm$ 0.0085 &0.5828 $\pm$ 0.0337 &0.4520 $\pm$ 0.0361 &\underline{0.5699} $\pm$ 0.0338 &0.4481 $\pm$ 0.0337 &0.6248 $\pm$ 0.0344 \\
        Temporal-channel&\textbf{0.4955} $\pm$ 0.0129 &\underline{0.6223} $\pm$ 0.0181 &\textbf{0.4878} $\pm$ 0.0214 &0.5619 $\pm$ 0.0366 &\underline{0.4620} $\pm$ 0.0293 &\underline{0.6303} $\pm$ 0.0350 \\
        Criss-cross&0.4928 $\pm$ 0.0057 &0.5643 $\pm$ 0.0484 &0.4221 $\pm$ 0.0555 &0.5480 $\pm$ 0.0140 &0.4421 $\pm$ 0.0280 &0.6146 $\pm$ 0.0427 \\
        \midrule
        ECR&\underline{0.4943} $\pm$ 0.0092 &\textbf{0.6256} $\pm$ 0.0172 &\underline{0.4864} $\pm$ 0.0217 &\textbf{0.5933} $\pm$ 0.0421 &\textbf{0.4775} $\pm$ 0.0459 &\textbf{0.6462} $\pm$ 0.0423 \\
        \bottomrule
    \end{tabular}
    }
    \label{tab:ablation attention task-specific model}
\end{table}

We also replaced the ECR transformer with alternative attention mechanisms and pre-trained these NERVE variants on our corpus, following the same pre-training configurations. The resulting NERVE models were then fine-tuned on the downstream BCI datasets. Table \ref{tab:ablation attention nerve backbone} presents the evaluation results on the four listed datasets. As a NERVE encoder, ECR attention consistently outperforms the other variants on all datasets. This superiority stems from the latent cortical router's ability to robustly learn electrode dependencies across large-scale and diverse pre-training data, strengthening its efficacy as a foundational encoder.
\begin{table}[h!]
    \centering
    \tiny
    \caption{The ablation results on attention mechanisms for NERVE encoder.}
    \resizebox{\textwidth}{!}{
    \begin{tabular}{lcccccc} 
        \toprule
        &\multicolumn{3}{c}{\textbf{SEED-V, 5-class}}&\multicolumn{3}{c}{\textbf{TUSL, 3-class}}\\
        \cmidrule(lr){2-4}\cmidrule(lr){5-7}
        \textbf{Methods}&\textbf{Balanced Accuracy}&\textbf{Cohen's Kappa}&\textbf{Weighted F1}&\textbf{Balanced Accuracy}&\textbf{Cohen's Kappa}&\textbf{Weighted F1}\\
        \midrule
        Temporal&0.3563 $\pm$ 0.0020&0.2020 $\pm$ 0.0031&0.3671 $\pm$ 0.0029&\underline{0.6722} $\pm$ 0.0483 &\underline{0.4965} $\pm$ 0.0698 &\underline{0.6266} $\pm$ 0.0480 \\
        Temporal-channel&\underline{0.3746} $\pm$ 0.0008&\underline{0.2263} $\pm$ 0.0021&\underline{0.3870} $\pm$ 0.0018&0.6139 $\pm$ 0.0307 &0.4030 $\pm$ 0.0454 &0.5791 $\pm$ 0.0252 \\
        Criss-cross&0.3581 $\pm$ 0.0066&0.2050 $\pm$ 0.0065&0.3695 $\pm$ 0.0047&0.6028 $\pm$ 0.0142 &0.3850 $\pm$ 0.0257 &0.5732 $\pm$ 0.0064 \\
        \midrule
        ECR&\textbf{0.3788} $\pm$ 0.0031&\textbf{0.2305} $\pm$ 0.0034&\textbf{0.3908} $\pm$ 0.0028&\textbf{0.7000} $\pm$ 0.0282 &\textbf{0.5327} $\pm$ 0.0411 &\textbf{0.6507} $\pm$ 0.0329 \\
        \midrule
        &\multicolumn{3}{c}{\textbf{DEAP, 2-class}}&\multicolumn{3}{c}{\textbf{HCI-Tagging Emotion, 2-class}}\\
        \cmidrule(lr){2-4}\cmidrule(lr){5-7}
        \textbf{Methods}&\textbf{Balanced Accuracy}&\textbf{AUC-PR}&\textbf{AUROC}&\textbf{Balanced Accuracy}&\textbf{AUC-PR}&\textbf{AUROC}\\
        \midrule
        Temporal&0.4939 $\pm$ 0.0188 &0.6223 $\pm$ 0.0088 &0.4971 $\pm$ 0.0214 &0.5451 $\pm$ 0.0034 &0.4079 $\pm$ 0.0653 &0.5685 $\pm$ 0.0719 \\
        Temporal-channel&\underline{0.5086} $\pm$ 0.0075 &\underline{0.6314} $\pm$ 0.0216 &\underline{0.5044} $\pm$ 0.0277 &0.5671 $\pm$ 0.0407 &\underline{0.4960} $\pm$ 0.0256 &0.6201 $\pm$ 0.0549 \\
        Criss-cross&0.4967 $\pm$ 0.0081 &0.6267 $\pm$ 0.0145 &0.4982 $\pm$ 0.0217 &\underline{0.5866} $\pm$ 0.0106 &0.4436 $\pm$ 0.0212 &\underline{0.6305} $\pm$ 0.0180 \\
        \midrule
        ECR&\textbf{0.5167} $\pm$ 0.0131 &\textbf{0.6533} $\pm$ 0.0156 &\textbf{0.5406} $\pm$ 0.0267 &\textbf{0.5943} $\pm$ 0.0177 &\textbf{0.5103} $\pm$ 0.0381 &\textbf{0.6691} $\pm$ 0.0238 \\
        \bottomrule
    \end{tabular}
    }
    \label{tab:ablation attention nerve backbone}
\end{table}

\subsection{Ablation on Latent Cortical Router}

We conducted ablation studies to validate two key design choices of the latent cortical router in ECR attention: its temporal dimension and the number of latent cortical groups. The latent cortical router is defined as $P \in \mathbb{R}^{R \times N \times d}$, where $R$ denotes the number of latent cortical groups and $N$ denotes the number of temporal patches. By incorporating this router into attention score calculation, ECR attention models channel interactions through soft electrode-cortical associations instead of unconstrained channel-wise attention.

We first ablated the temporal dimension by using a shared router across all temporal patches. This axis does not imply that anatomical cortical regions are time-dependent, but allows electrode-cortical associations to vary across temporal contexts. As shown in Table \ref{tab:router_temporal_axis_ablation}, NERVE with the temporal dimension consistently improves or matches the variant without it on SEED-V, TUSL, DEAP, and BCI-NER Challenge, suggesting the benefit of temporally adaptive spatial modeling.

\begin{table}[h!]
    \centering
    \tiny
    \caption{The ablation results on the temporal dimension of the latent cortical router}
    \resizebox{\textwidth}{!}{
    \begin{tabular}{lcccccc} 
        \toprule
        &\multicolumn{3}{c}{\textbf{SEED-V, 5-class}}&\multicolumn{3}{c}{\textbf{TUSL, 3-class}}\\
        \cmidrule(lr){2-4}\cmidrule(lr){5-7}
        \textbf{Methods}&\textbf{Balanced Accuracy}&\textbf{Cohen's Kappa}&\textbf{Weighted F1}&\textbf{Balanced Accuracy}&\textbf{Cohen's Kappa}&\textbf{Weighted F1}\\
        \midrule
        NERVE (w/o temporal axis)&0.3770 $\pm$ 0.0029 &0.2292 $\pm$ 0.0030 &0.3904 $\pm$ 0.0037 &0.6584 $\pm$ 0.0773 &0.4621 $\pm$ 0.1166 &0.6186 $\pm$ 0.0799 \\
        NERVE&\textbf{0.3788} $\pm$ 0.0031 &\textbf{0.2305} $\pm$ 0.0034 &\textbf{0.3908} $\pm$ 0.0028 &\textbf{0.7000} $\pm$ 0.0282 &\textbf{0.5327} $\pm$ 0.0411 &\textbf{0.6507} $\pm$ 0.0329 \\
        \midrule
        &\multicolumn{3}{c}{\textbf{DEAP, 2-class}}&\multicolumn{3}{c}{\textbf{BCI-NER Challenge, 2-class}}\\
        \cmidrule(lr){2-4}\cmidrule(lr){5-7}
        \textbf{Methods}&\textbf{Balanced Accuracy}&\textbf{AUC-PR}&\textbf{AUROC}&\textbf{Balanced Accuracy}&\textbf{AUC-PR}&\textbf{AUROC}\\
        \midrule
        NERVE (w/o temporal axis)&\textbf{0.5167} $\pm$ 0.0175 &0.6488 $\pm$ 0.0063 &0.5334 $\pm$ 0.0017 &0.5055 $\pm$ 0.0078 &0.2889 $\pm$ 0.0161 &0.5244 $\pm$ 0.0103 \\
        NERVE&\textbf{0.5167} $\pm$ 0.0131 &\textbf{0.6533} $\pm$ 0.0156 &\textbf{0.5406} $\pm$ 0.0267 &\textbf{0.5167} $\pm$ 0.0189 &\textbf{0.3187} $\pm$ 0.0159 &\textbf{0.5481} $\pm$ 0.0181 \\
        \bottomrule
    \end{tabular}
    }
    \label{tab:router_temporal_axis_ablation}
\end{table}

We further varied the number of latent cortical groups with $R \in \{2,4,6\}$. A smaller $R$ imposes stronger low-rank regularization but may under-represent spatial dependencies, whereas a larger $R$ increases flexibility but may capture fine-grained noise. As shown in Table \ref{tab:router_group_ablation}, $R=6$ achieves the best performance on most datasets and metrics, including SEED-V, DEAP, and BCI-NER Challenge, while remaining competitive on TUSL. These results indicate that the default setting provides a favorable balance between expressiveness and regularization. Interestingly, $R=6$ is also consistent with the coarse scale of functional cortical organization commonly considered in neuroscience, such as broad frontal, temporal, parietal, occipital, sensorimotor/central, and limbic groupings, as well as large-scale cortical parcellations \citep{6cortical}. While we do not impose a fixed anatomical partition, this suggests that the latent cortical router can learn an interpretable level of soft cortical grouping.

\begin{table}[h!]
    \centering
    \tiny
    \caption{The ablation results on $R$ in the latent group router}
    \resizebox{\textwidth}{!}{
    \begin{tabular}{lcccccc} 
        \toprule
        &\multicolumn{3}{c}{\textbf{SEED-V, 5-class}}&\multicolumn{3}{c}{\textbf{TUSL, 3-class}}\\
        \cmidrule(lr){2-4}\cmidrule(lr){5-7}
        \textbf{Methods}&\textbf{Balanced Accuracy}&\textbf{Cohen's Kappa}&\textbf{Weighted F1}&\textbf{Balanced Accuracy}&\textbf{Cohen's Kappa}&\textbf{Weighted F1}\\
        \midrule
        NERVE (2)&\underline{0.3681} $\pm$ 0.0054 &\underline{0.2173} $\pm$ 0.0058 &\underline{0.3794} $\pm$ 0.0048 &0.6847 $\pm$ 0.0250 &0.5060 $\pm$ 0.0335 &0.6188 $\pm$ 0.0179 \\
        NERVE (4)&0.3640 $\pm$ 0.0040 &0.2143 $\pm$ 0.0056 &0.3766 $\pm$ 0.0048 &\underline{0.6958} $\pm$ 0.0193 &\underline{0.5274} $\pm$ 0.0273 &\textbf{0.6520} $\pm$ 0.0208 \\
        NERVE (6)&\textbf{0.3788} $\pm$ 0.0031 &\textbf{0.2305} $\pm$ 0.0034 &\textbf{0.3908} $\pm$ 0.0028 &\textbf{0.7000} $\pm$ 0.0282 &\textbf{0.5327} $\pm$ 0.0411 &\underline{0.6507} $\pm$ 0.0329 \\
        \midrule
        &\multicolumn{3}{c}{\textbf{DEAP, 2-class}}&\multicolumn{3}{c}{\textbf{BCI-NER Challenge, 2-class}}\\
        \cmidrule(lr){2-4}\cmidrule(lr){5-7}
        \textbf{Methods}&\textbf{Balanced Accuracy}&\textbf{AUC-PR}&\textbf{AUROC}&\textbf{Balanced Accuracy}&\textbf{AUC-PR}&\textbf{AUROC}\\
        \midrule
        NERVE (2)&0.4961 $\pm$ 0.0160 &\underline{0.6320} $\pm$ 0.0135 &0.4985 $\pm$ 0.0218 &\underline{0.5062} $\pm$ 0.0056 &0.3010 $\pm$ 0.0165 &\underline{0.5300} $\pm$ 0.0180 \\
        NERVE (4)&\underline{0.5012} $\pm$ 0.0081 &0.6197 $\pm$ 0.0149 &0.4949 $\pm$ 0.0210 &0.5047 $\pm$ 0.0046 &\underline{0.3030} $\pm$ 0.0105 &0.5296 $\pm$ 0.0138 \\
        NERVE (6)&\textbf{0.5167} $\pm$ 0.0131 &\textbf{0.6533} $\pm$ 0.0156 &\textbf{0.5406} $\pm$ 0.0267 &\textbf{0.5167} $\pm$ 0.0189 &\textbf{0.3187} $\pm$ 0.0159 &\textbf{0.5481} $\pm$ 0.0181 \\
        \bottomrule
    \end{tabular}
    }
    \label{tab:router_group_ablation}
\end{table}

\subsection{Topography Comparison Between Different Attention Mechanisms}
\label{appendix_channel_embedding_topography}

\begin{figure}[t!]
    \centering
    \includegraphics[width=\textwidth]{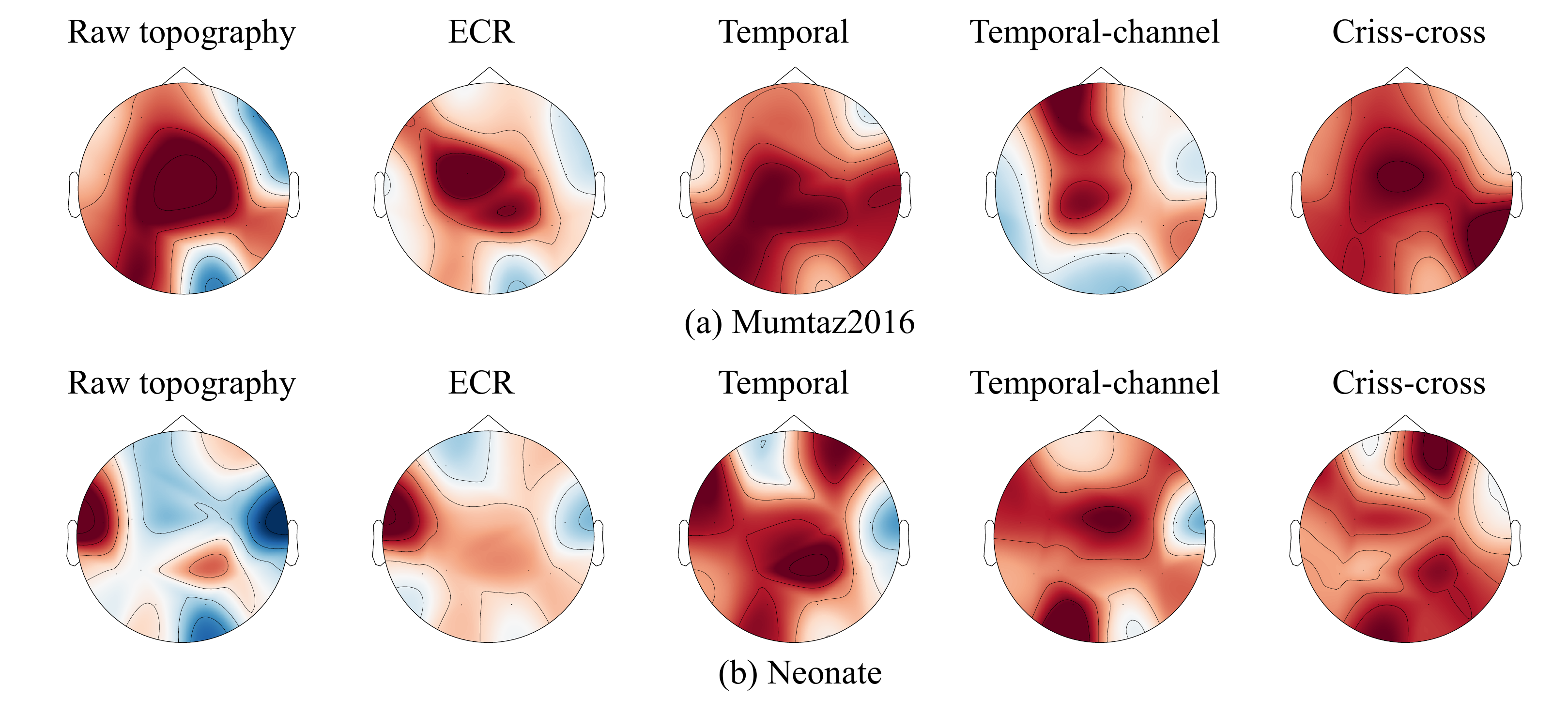}
    \caption{Topography comparison between EEG signals and channel embeddings of different attention mechanisms.}
    \label{fig:channel embedding topography}
\end{figure}

We conducted a comparative analysis between the topography of raw EEG samples obtained from our pre-training datasets and the topography of pre-trained channel embeddings learned by various attention architectures. To visualize the raw EEG signals, we computed the maximum on the signal for each channel and represented the results on a topographic map. Similarly, for the channel embeddings, we visualized the topography after extracting the output of the final encoder layer and taking the maximum value along the patch dimension for each respective channel. For this comparison, we compared our proposed NERVE (using ECR attention) against three variants equipped with different attention mechanisms as in Section \ref{ablation attention} and Table \ref{tab:ablation attention nerve backbone}. These NERVE variants are pre-trained on our corpus, following the same pre-training configurations. Figure \ref{fig:channel embedding topography} depicts the topographic maps on Mumtaz2016 and Neonate in the pre-training corpus. We observed that the channel embedding topography of NERVE with ECR attention resembles the raw signal topography more closely than those of other architectures. This indicates that ECR attention effectively captures the latent topological structure of the electrodes.

\subsection{Ablation study on Fine-tuning}
We conduct an ablation study on fine-tuning method to evaluate the impact of fine-tuning. We compare the downstream performance of foundation models using linear probing, which freezes the pre-trained backbone parameters and trains only the task-specific head. For NERVE, we additionally evaluate partial fine-tuning, where the final few layers and the task head are trained while the remaining layers are kept frozen. In this experiment, we perform partial fine-tuning on NERVE with training only 3, 6, and 9 layers, respectively. Table \ref{tab:ablation fine-tuning} presents the various fine-tuning results on the TUSL and DEAP datasets. Compared to foundation models trained with linear probing, NERVE shows superior performance on both datasets; however, linear probing generally yields lower results than end-to-end fine-tuning. However, as shown in the performance of NERVE with partial fine-tuning on TUSL, the model’s performance improves significantly when the last few layers are fine-tuned along with the task head. This suggests that while a uniformly distributed embedding space in the frozen state may not be an optimal representation for downstream BCI tasks, it serves as an effective initialization for fine-tuning-based transfer learning.

\begin{table}[t!]
    \centering
    \tiny
    \caption{The ablation results on fine-tuning methods.}
    \resizebox{\textwidth}{!}{
    \begin{tabular}{lcccccc} 
        \toprule
        &\multicolumn{3}{c}{\textbf{TUSL, 3-class}}&\multicolumn{3}{c}{\textbf{DEAP, 2-class}}\\
        \cmidrule(lr){2-4}\cmidrule(lr){5-7}
        \textbf{Methods}&\textbf{Balanced Accuracy}&\textbf{Cohen’s Kappa}&\textbf{Weighted F1}&\textbf{Balanced Accuracy}&\textbf{AUC-PR}&\textbf{AUROC}\\
        \midrule
        BIOT (LP)&\underline{0.4111} $\pm$ 0.0956 &\underline{0.1040} $\pm$ 0.1539 &\underline{0.3720} $\pm$ 0.0703 &0.4972 $\pm$ 0.0052 &\underline{0.6014} $\pm$ 0.0306 &\underline{0.4379} $\pm$ 0.0234 \\
        LaBraM (LP)&0.4026 $\pm$ 0.0674 &0.0232 $\pm$ 0.0629 &0.3160 $\pm$ 0.0932 &\underline{0.5000} $\pm$ 0.0000 &0.5778 $\pm$ 0.0001 &0.4236 $\pm$ 0.0001 \\
        CBraMod (LP)&0.4028 $\pm$ 0.0336 &0.0726 $\pm$ 0.0512 &0.3631 $\pm$ 0.0246 &0.4627 $\pm$ 0.0200 &0.5564 $\pm$ 0.0181 &0.3896 $\pm$ 0.0233 \\
        NERVE (LP)&\textbf{0.4584} $\pm$ 0.0312 &\textbf{0.1775} $\pm$ 0.0252 &\textbf{0.4050} $\pm$ 0.0420 &\textbf{0.5000} $\pm$ 0.0000 &\textbf{0.6420} $\pm$ 0.0126 &\textbf{0.5059} $\pm$ 0.0128 \\
        \midrule
        NERVE (PT3)&\underline{0.6445} $\pm$ 0.0336 &\underline{0.5857} $\pm$ 0.0272 &\underline{0.4436} $\pm$ 0.0508 &0.4958 $\pm$ 0.0062 &0.6285 $\pm$ 0.0159 &0.4974 $\pm$ 0.0176 \\
        NERVE (PT6)&0.6305 $\pm$ 0.0336 &0.5759 $\pm$ 0.0284 &0.4249 $\pm$ 0.0503 &\underline{0.5103} $\pm$ 0.0086 &\underline{0.6332} $\pm$ 0.0067 &\underline{0.5157} $\pm$ 0.0082 \\
        NERVE (PT9)&\textbf{0.6528} $\pm$ 0.0039 &\textbf{0.5953} $\pm$ 0.0019 &\textbf{0.4602} $\pm$ 0.0009 &\textbf{0.5122} $\pm$ 0.0159 &\textbf{0.6412} $\pm$ 0.0042 &\textbf{0.5266} $\pm$ 0.0168 \\
        \bottomrule
    \end{tabular}
    }
    \label{tab:ablation fine-tuning}
\end{table}

\subsection{Pre-trained Embedding Visualization}
\label{appendix_pretrained_embedding}
\begin{figure}[h]
    \centering
    \includegraphics[width=\textwidth]{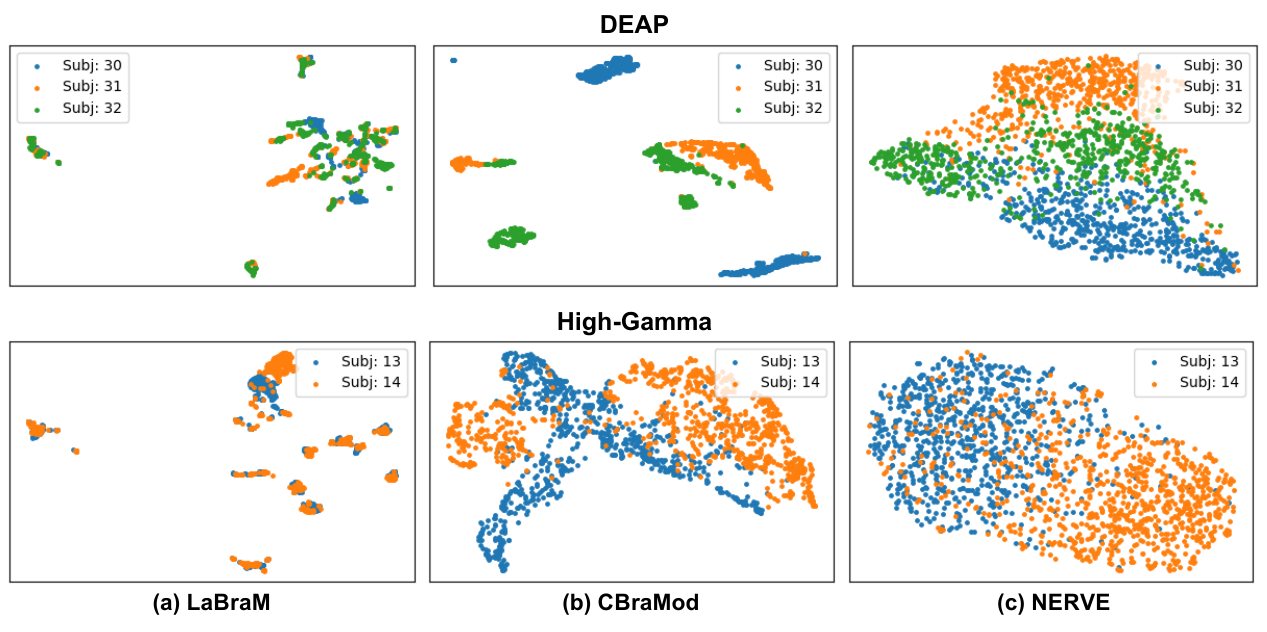}
    \caption{Pre-trained embedding visualization}
    \label{fig:pretrainedembedding}
\end{figure}

In this section, we visualize the pre-trained EEG embeddings of downstream datasets across different foundation models. Using the pre-trained weights, we extract embeddings of test-set samples by average pooling over EEG patches, normalize them to unit norm, and project the embedding space with UMAP \citep{mcinnes2018umap}. Figure \ref{fig:pretrainedembedding} depicts the UMAP visualization plots on the DEAP and High-Gamma datasets. Each color represents a subject ID in the test set. NERVE produces an embedding space that is evenly distributed, with distinct inter-subject separation and cohesive intra-subject grouping. Such embedding structure enhances robustness to inter- and intra-subject variability without utilizing subject identifiable information.

\section{Limitations and Future Works}

Our work also opens several directions for future improvement. Although Alljoined-1.6M presents a highly challenging consumer-grade EEG benchmark, NERVE achieves measurable gains over existing EEG foundation models, suggesting that acquisition-aware pre-training provides positive transfer under noisy real-world conditions. Although synthetic perturbations cannot fully capture real EEG artifact distributions, our robustness analysis spans physiological, low-SNR, broadband, and colored-noise conditions, providing systematic evidence that NERVE improves robustness beyond a single noise type. To further address these limitations, we plan to expand the pre-training corpus with large-scale clinical EEG data such as TUEG \citep{obeid2016temple}, investigate scaling behavior with more diverse recordings, and validate NERVE on in-the-wild clinical EEG under patient-specific pathology, clinical noise, and protocol variability.

\section{Broader Impacts}
\label{broader impacts}
NERVE may support EEG research and BCI applications by improving robustness under noisy and variable acquisition conditions, potentially reducing the need for extensive task-specific model development. However, EEG data can contain sensitive information about individuals, and inappropriate deployment may raise privacy, fairness, and reliability concerns, particularly in clinical or consumer-grade BCI settings. We therefore emphasize that NERVE should be used with appropriate consent, data protection, and validation procedures, and should not be deployed for clinical decision-making without rigorous prospective evaluation.

\section{Licenses of Existing Assets}
\label{license}
All datasets and baseline models used in this work are publicly available for research purposes. We cite the original sources for each dataset and baseline model. The corresponding licenses and terms of use are summarized in Table~\ref{tab:asset_licenses}. We use these assets only for non-commercial research and follow their stated usage conditions.

\begin{table}[h]
\centering
\small
\caption{Licenses and terms of use for existing assets used in this work.}
\label{tab:asset_licenses}
\begin{tabular}{lll}
\toprule
Asset & Usage & License / Terms \\
\midrule
Public EEG datasets & Pre-training / evaluation & Public research use; see original sources \\
BIOT & Baseline model & MIT \\
LaBraM & Baseline model / pre-trained weights & MIT \\
CBraMod & Baseline model / pre-trained weights & MIT \\
NeuroLM & Baseline model / pre-trained weights & MIT \\
REVE & Baseline model / pre-trained weights & MIT \\
\bottomrule
\end{tabular}
\end{table}

\end{document}